\PassOptionsToPackage{dvipsnames,table}{xcolor}

\ifdefined\pdfminorversion
\fi

\documentclass[10pt,twocolumn,letterpaper]{article}

\usepackage[pagenumbers]{cvpr} %

\usepackage{xcolor}%
\definecolor{HSGcolorBlue}{HTML}{469ED7}
\definecolor{HSGcolorBlueDark}{HTML}{132A3A}
\definecolor{HSGcolorBlueMid}{HTML}{25648D}
\definecolor{HSGcolorBlueLight}{HTML}{90BAD5}
\definecolor{HSGcolorPastelBlue}{HTML}{CCDBE5}

\definecolor{HSGcolorMagenta}{HTML}{C746D7}
\definecolor{HSGcolorMagentaDark}{HTML}{36133A}
\definecolor{HSGcolorMagentaMid}{HTML}{82258D}
\definecolor{HSGcolorMagentaLight}{HTML}{CD90D5}
\definecolor{HSGcolorPastelMagenta}{HTML}{E2CCE5}
\definecolor{HSGcolorOrange}{HTML}{D77F46}
\definecolor{HSGcolorGreen}{HTML}{1F8C47}
\definecolor{HSGcolorPurple}{HTML}{6E39BD}

\colorlet{HSGcolorPositive}{HSGcolorGreen}
\colorlet{HSGcolorTableHighlight}{HSGcolorPastelBlue!25}

\definecolor{cvprblue}{rgb}{0.21,0.49,0.74}
\usepackage[pagebackref,breaklinks,colorlinks,allcolors=cvprblue]{hyperref}

\usepackage{graphicx}%
\usepackage{multirow}%
\usepackage{amsmath,amssymb,amsfonts}%
\usepackage{amsthm}%
\usepackage{mathrsfs}%
\usepackage[title]{appendix}%
\usepackage{textcomp}%
\usepackage{manyfoot}%
\usepackage{booktabs}%
\usepackage{algorithm}%
\usepackage{algorithmicx}%
\usepackage{algpseudocode}%
\usepackage{listings}%
\usepackage{calc}

\usepackage{tikz}
\usetikzlibrary{arrows.meta,positioning,shapes.geometric,calc,decorations.text,fadings}
\usepackage{pgfplots}
\usepackage{pgffor}
\usepackage{tabularx}
\usepgfplotslibrary{groupplots,fillbetween}
\pgfplotsset{compat=1.18}
\DeclareMathSizes{6.5}{6}{5}{5}
\DeclareMathSizes{8.5}{8}{6}{5}
\DeclareMathSizes{5.5}{5}{5}{5}
\DeclareMathSizes{9.5}{9}{7}{5}
\usepackage{xparse}

\usepackage{orcidlink}

\usepackage{enumitem}
\usepackage{fancyhdr}
\usepackage{balance}

\usepackage{pifont}%
\usepackage{colortbl}
\usepackage{caption}
\usepackage{subcaption}
\DeclareCaptionLabelFormat{hsgpanel}{#2)}
\usepackage{tablefootnote}
\usepackage{relsize}
\ifdefined\XeTeXversion
\else
\usepackage[accsupp]{axessibility} %
\fi
\usepackage{etoolbox}

\usepackage[normalem]{ulem}
\usepackage[leftcaption]{sidecap} %

\usepackage[capitalize]{cleveref}
\crefname{section}{Sec.}{Secs.}
\Crefname{section}{Section}{Sections}
\Crefname{table}{Table}{Tables}
\crefname{table}{Tab.}{Tabs.}
\crefname{algorithm}{Alg.}{Algs.}
\Crefname{algorithm}{Algorithm}{Algorithms}
\crefname{appendix}{Sec.}{Secs.}
\Crefname{appendix}{Section}{Sections}
\crefname{subappendix}{Sec.}{Secs.}
\Crefname{subappendix}{Section}{Sections}
\crefname{subsubappendix}{Sec.}{Secs.}
\Crefname{subsubappendix}{Section}{Sections}

\newcommand{\cmark}{\ding{51}}%
\newcommand{\xmark}{\ding{55}}%
\newcommand{\pmark}{$\triangle$}%

\newcommand{\ProjectWebsite}{\href{https://mirapurkrabek.github.io/human-scene-graph/}{project website}}%

\newcommand{\ProjectWebsiteNatural}{\href{https://mirapurkrabek.github.io/human-scene-graph/}{MiraPurkrabek.github.io/human-scene-graph/}}%

\definecolor{DarkGray}{RGB}{120, 120, 120}

\definecolor{cvprblue}{rgb}{0.21,0.49,0.74}
\usepackage[pagebackref,breaklinks,colorlinks,allcolors=cvprblue]{hyperref}

\def\confName{CVPR}
\def\confYear{2027}

\title{Human-Scene Graph:
Agentic Body-Aware Spatial Reasoning}

\author{
Miroslav Purkrabek\textsuperscript{1,2}\quad\quad
Shihao Wu\textsuperscript{1}\quad\quad
Xuepeng Shi\textsuperscript{1}\quad\quad %
Marco Manfredi\textsuperscript{1}
\vspace{2em}\\
\begin{tabular}[t]{@{}c@{\hspace{5em}}c@{}}
\textsuperscript{1}Qualcomm XR Labs & \textsuperscript{2}Visual Recognition Group\\
  & Czech Technical University in Prague
\end{tabular}
}

\begin{document}

\maketitle
\begin{abstract}
AI-glasses assistants and robots must understand how articulated bodies relate to their surroundings over time.
Existing work studies scene geometry and human motion largely in isolation.
Their joint metric relationships over time remain insufficiently evaluated.
We introduce Human-Scene QA 5K, the first benchmark for body-aware metric spatial reasoning from real long-term videos.
It covers static geometry, dynamic body--scene relations, and specified geometric edits of people and objects.
Reference answers come from ground-truth annotations, and predictions are scored deterministically with numerical tolerances rather than by an LLM judge.
We propose Human-Scene Graph (HSG), a persistent metric memory of objects and articulated bodies that a frozen vision-language model (VLM) queries through geometric tools.
HSG substantially improves every evaluated VLM without fine-tuning or adaptation, raising accuracy for GPT-5.6 Luna from 20.2\% with frame retrieval to 30.0\%.
Compression keeps HSG compact as recording duration grows, while preserving most of its reasoning accuracy.
Ground-truth ablations identify perception and object grounding as major performance bottlenecks.
The benchmark establishes a testbed for metric human--scene reasoning, and HSG strengthens frozen VLMs' performance on it.
The benchmark is available on the \ProjectWebsite\footnote{\ProjectWebsiteNatural}. %

\end{abstract}

\begin{figure}
    \centering
    \input{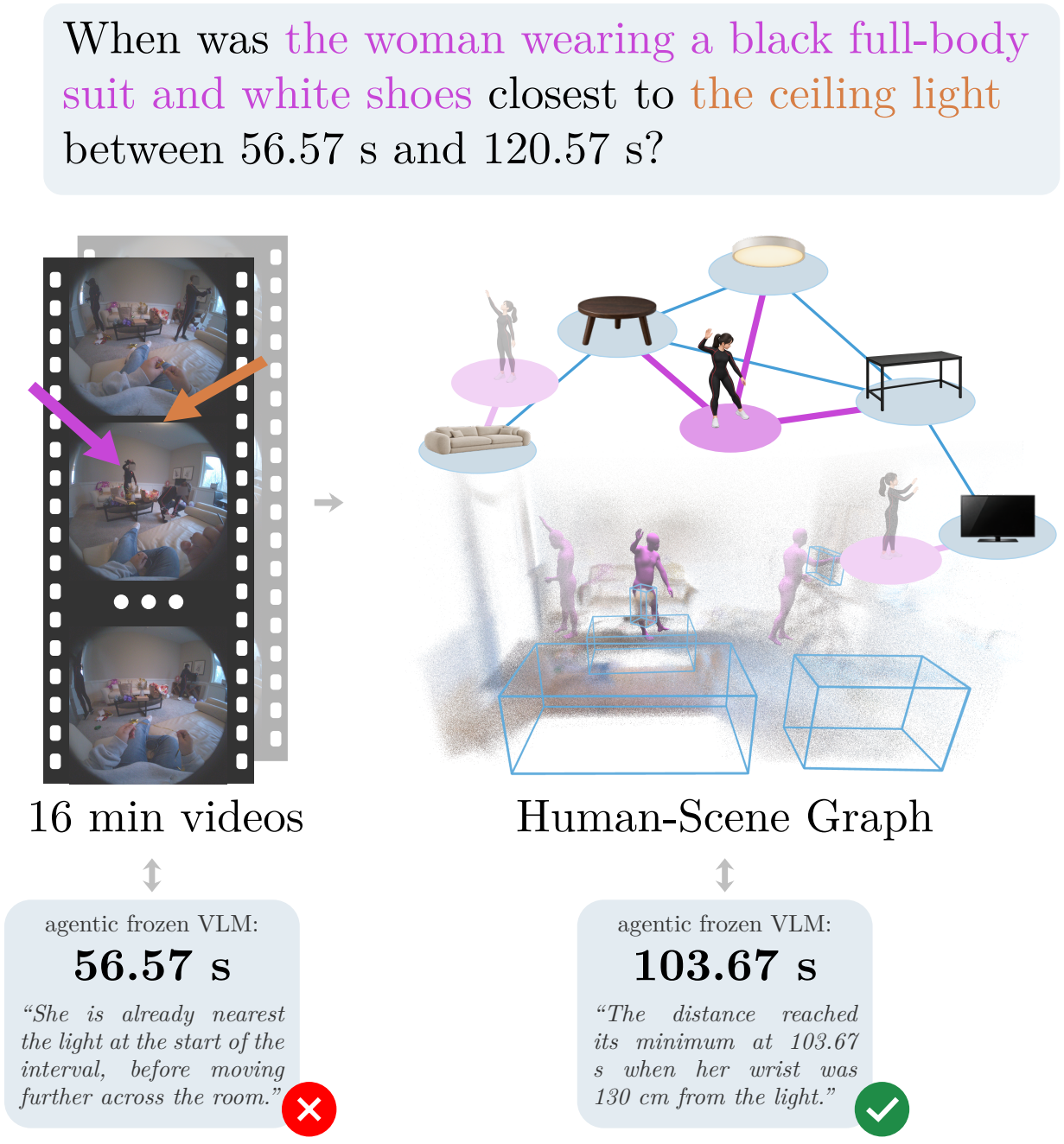}
    \caption{
    \textbf{Human-Scene Graph (HSG) for body-aware spatial reasoning.}
    Off-the-shelf perception builds HSG from videos and SLAM-estimated camera poses.
    HSG retains objects' geometry and semantics even when out of view.
    A frozen VLM queries HSG without images and identifies the correct answer, while the video-based agent incorrectly selects the interval's start.
    }
    \label{fig:intro}
\end{figure}

\begin{table*}[t]
\centering
\footnotesize
\setlength{\tabcolsep}{1.5pt}
\begin{tabularx}{\textwidth}{@{}l*{8}{>{\centering\arraybackslash}X}r@{}}
{\footnotesize benchmark} &
{\footnotesize RGB} &
{\footnotesize\shortstack{ego-\\centric}} &
{\footnotesize\shortstack{articulated\\body}} &
{\footnotesize 3D scene} &
{\footnotesize\shortstack{metric\\answers}} &
{\footnotesize\shortstack{temporal\\queries}} &
{\footnotesize\shortstack{body\\what-if}} &
{\footnotesize\shortstack{no LLM-\\written GT}} &
{\footnotesize\shortstack{max.\\length}} \\
\midrule
\addlinespace[2pt]
\rowcolor{black!10}[0pt][0pt]
\multicolumn{10}{@{}l@{}}{\hspace{0.7em}\footnotesize\itshape Spatial QA}\\
ScanQA~\cite{ScanQA}            & \xmark & \xmark & \xmark & \cmark & \xmark & \xmark & \xmark & \cmark & scan \\
Metric-Bench~\cite{metricbench2026} & \xmark & \pmark & \xmark & \cmark & \cmark & \xmark & \xmark & \cmark & image \\
MindEdit-Bench~\cite{MindEditBench} & \xmark & \pmark & \xmark & \cmark & \pmark & \xmark & \xmark & \cmark & image \\
VSI-Bench~\cite{VSIBench}       & \cmark & \pmark & \xmark & \cmark & \cmark & \xmark & \xmark & \cmark & --- \\
EgoDynamic4D~\cite{EgoDynamic4D} & \pmark & \cmark & \xmark & \cmark & \cmark & \pmark & \xmark & \xmark & 150\,s \\
\addlinespace[4pt]
\rowcolor{black!10}[0pt][0pt]
\multicolumn{10}{@{}l@{}}{\hspace{0.7em}\footnotesize\itshape Human-centric QA}\\
HumanMoveVQA~\cite{humanmovevqa}   & \cmark & \xmark & \pmark & \xmark & \pmark & \pmark & \xmark & \cmark & 60\,s \\
EgoPointVQA~\cite{EgoPointVQA}     & \pmark & \cmark & \pmark & \xmark & \xmark & \pmark & \xmark & \xmark & 8\,s \\
HIS-Bench~\cite{hisgpt}  & \xmark & \xmark & \cmark & \cmark & \xmark & \cmark & \xmark & \xmark & clip \\
\addlinespace[4pt]
\rowcolor{black!10}[0pt][0pt]
\multicolumn{10}{@{}l@{}}{\hspace{0.7em}\footnotesize\itshape Long egocentric QA}\\
HourVideo~\cite{HourVideo}         & \cmark & \cmark & \xmark & \xmark & \xmark & \cmark & \xmark & \pmark & 120\,min \\
SuperMemory-VQA~\cite{SuperMemoryVQA} & \cmark & \cmark & \xmark & \cmark & \xmark & \cmark & \xmark & \xmark & 2\,weeks \\
EgoProbe~\cite{egoprobe2026}       & \cmark & \cmark & \xmark & \xmark & \xmark & \cmark & \xmark & \xmark & 7\,days \\
\midrule
\rowcolor{HSGcolorTableHighlight}[3pt][3pt]
\textbf{Human-Scene QA 5K} (ours)                      & \cmark & \cmark & \cmark & \cmark & \cmark & \cmark & \cmark & \cmark & 22\,min \\
\end{tabularx}
\caption{
\textbf{Human-Scene QA 5K versus related benchmarks.}
\pmark: partial support; ---: unreported; length: clip duration or multi-session span.
Only ours combines real egocentric video, articulated bodies, and 3D scenes with metric temporal and body counterfactual questions.
}
\label{tab:benchmark-comparison}
\end{table*}

\section{Introduction}

Personal assistants on AI glasses and robots working alongside people need to understand how humans interact with their surroundings.
Recognizing an activity alone is insufficient.
An assistant should also know how far a person reached, how much room they left when passing an object, or how a different posture would change the available space.
These questions require treating the body as part of the scene's geometry, not merely as a subject to describe.
Its shape and pose determine how a person occupies space, and its motion changes these relationships over time.

Vision-language models (VLMs) provide a natural interface for such questions, but struggle with metric spatial reasoning from videos~\cite{spatialvlm,VSIBench}.
Camera motion and occlusions separate observations of the body and its surroundings.
Answering reliably therefore requires combining evidence across time.
Fine-tuning can help~\cite{hisgpt}, but many proprietary models do not expose their weights.
An external geometric memory enables metric spatial reasoning with these models without retraining.

Existing benchmarks test video events and recall~\cite{HourVideo}, spatial geometry~\cite{VSIBench}, or human motion~\cite{humanmovevqa}.
For embodied assistance, these abilities must be evaluated together, yet their intersection remains largely untested.
We therefore directly test whether models can measure distances and clearances between a moving body and the scene.

We introduce \emph{Human-Scene QA 5K}, a benchmark of 5,000 questions from 30 real NymeriaPlus sequences~\cite{nymeriaplus} with synchronized egocentric videos.
Questions test spatial relationships at individual moments and throughout motion.
They also ask how specified geometric edits to people and objects affect distances and clearances.

We instantiate questions from human-designed schemas using ground-truth entities and measurements, rather than generating them with an LLM.
This provides consistent wording and explicit control over the spatial relationships covered.
Reference answers are calculated from ground-truth geometry.
Together, the schemas and geometric answers provide a controlled, scalable benchmark for body-aware spatial reasoning without relying on an LLM judge.

Answering these questions from video requires recovering body--scene geometry and retaining it over time.
We propose \emph{Human-Scene Graph} (HSG; \cref{fig:intro}), the first persistent RGB-based 3D memory integrating articulated humans into scene graphs for frozen VLMs.
HSG extends a static scene graph with articulated bodies and their changing relationships to objects. 
This makes geometry explicit instead of asking the VLM to estimate it repeatedly from images.

We build HSG using off-the-shelf models for 3D object detection and human pose estimation.
HSG integrates observations from multiple cameras.
At query time, the VLM decides which people, objects, and times matter for a question.
Geometric tools then perform the measurements over the stored history.
For counterfactual questions, HSG creates virtual human or object states and measures their geometric relations to the scene.

Using the same frozen GPT-5.6 Luna model, HSG achieves 30.0\% accuracy, compared with 20.2\% for frame retrieval.
The improvement is especially pronounced on dynamic questions, where accuracy rises from 25.4\% to 41.2\%.
Separate cross-model experiments show that HSG more than doubles frame-retrieval accuracy with Gemini 3.8 Flash.
Ground-truth ablations identify perception and object grounding as major bottlenecks.

Given the storage limits of edge devices, we measure how HSG size grows with recording duration.
Compression reduces the median HSG storage for 15-minute recordings from 58.0\,MB to 9.9\,MB, a $5.9\times$ reduction.
The compression ablation shows an accuracy drop of only 1.3 percentage points.
We further compare agents using open-source and proprietary models and examine evaluation stability across question counts and sequence diversity.

\noindent
In summary, our main contributions are: 
\begin{enumerate}[leftmargin=*,noitemsep,topsep=2pt]
  \item \textbf{Human-Scene QA 5K}, a new benchmark filling the human--scene reasoning gap, with 5,000 questions from 30 real videos, geometry-derived reference answers, and deterministic scoring without an LLM judge.
  \item \textbf{Human-Scene Graph}, the first persistent RGB-based 3D memory integrating dynamic articulated humans into scene graphs, enabling reasoning with frozen VLMs without adaptation and substantially outperforming video baselines.
  \item \textbf{An extensive diagnostic evaluation} that, among other findings, exposes the limitations of current VLMs in human--scene reasoning, identifies 3D perception as a major bottleneck, and shows that some VLMs are better at perception while others are better at tool use.
\end{enumerate}

\begin{figure*}[t]
    \centering
    \begin{tikzpicture}
      \node[
        draw=HSGcolorBlueLight!55,
        fill=HSGcolorTableHighlight,
        text=black,
        rounded corners=4pt,
        line width=.6pt,
        inner xsep=7pt,
        inner ysep=5pt,
        text width=\dimexpr\textwidth-16pt\relax,
        align=left
      ] {\small %
        \hspace*{0em}At \textcolor{HSGcolorBlueMid}{$\langle$timestamp$\rangle$}, where was
        \textcolor{HSGcolorBlue}{$\langle$object$\rangle$} relative to
        \textcolor{HSGcolorMagenta}{$\langle$person$\rangle$}'s head direction?\\[1pt]
        \hspace*{0em}Which of these candidates would be within
        \textcolor{HSGcolorBlueMid}{$\langle$distance$\rangle$} of \textcolor{HSGcolorMagenta}{$\langle$person$\rangle$} at
        \textcolor{HSGcolorBlueMid}{$\langle$timestamp$\rangle$} if they moved
        \textcolor{HSGcolorBlueMid}{$\langle$direction$\rangle$} \textcolor{HSGcolorBlue}{$\langle$object$\rangle$}?
      };
    \end{tikzpicture}
    \caption{
    \textbf{Example question schemas for Human-Scene QA 5K.}
    Colored placeholders specify entities, times, and measurements.
    Questions and answers are instantiated deterministically from human-designed schemas rather than written by an LLM.
    }
    \label{fig:question-schemas}
\end{figure*}

\section{Related Work}

\noindent
\textbf{Benchmarks for human--scene reasoning.}
Video benchmarks test event understanding and recall~\cite{VideoMMEv2,NExTQA,MLVU,HourVideo,SuperMemoryVQA,egoprobe2026}, while spatial benchmarks probe scene geometry and metric relations~\cite{ScanQA,SQA3D,VSIBench,metricbench2026,EgoDynamic4D}.
Human-centered benchmarks examine appearance, actions, motion, and hand grounding~\cite{HumanVideoMME,HumanVBench,humanmovevqa,soma2026,EgoPointVQA}; HumanCLAW instead evaluates simulated embodied control~\cite{HumanCLAW}.
HIS-Bench combines scene geometry and human motion, with geometry-derived annotations and manually verified questions; GPT-4 judges its open-ended answers~\cite{hisgpt}.
Our focus is metric body--scene relations over time and after specified body edits, with solver-computed answers and deterministic scoring (\cref{tab:benchmark-comparison}).

\noindent
\textbf{Scene and video memory.}
Video memories retain latent features~\cite{MALMM,FlashVStream} or semantic events, entities, and tracks~\cite{RAVU,Vgent,VideoRAG,VideoEM,MAGICVideo,SemanticEventGraphs}; AMEGO stores egocentric object interactions and locations~\cite{amego2024}.
Scene graphs support spatial reasoning and embodied QA~\cite{ConceptGraphs,graft2026,SceneGPT,SGNav,HiDynaGraph,GraphEQA}, while temporal graphs track changing state and interactions~\cite{rosinol2020dsg,SpatioTemporalSG,STEP,CLanG,sgego2026,ledger2026,EgoSelf}.
GraFT exposes geometric tools~\cite{graft2026}, GESTO organizes interaction events~\cite{gesto2026}, and R4DSG maintains object-centered temporal state~\cite{r4dsg}.
HSG retains articulated human trajectories alongside objects for joint-level metric queries over time.

\noindent
\textbf{Articulated humans and geometric edits.}
Body-language methods represent or generate poses and motion~\cite{PoseScript,PoseEmbroider,ChatPose,UniPose,MotionGPT,MotionLLM,MotionScript}; related datasets and models study motion QA, descriptions, and actions~\cite{HumanMotionQA,nextmotionqa,HumanML3D,KITMotionLanguage,BABEL,VideoSTAR,Grounding3DPoseAction}.
Human--scene models generate scene-conditioned motion or answer questions about people in scenes~\cite{HUMANISE,FunHSI,HSIGPT,hisgpt}.
MindEdit-Bench and SpaC-MEM study object edits and counterfactual spatial queries~\cite{MindEditBench,spacmem2026}.
Unlike physical counterfactual prediction~\cite{clevrer,cophy,physmind2026}, our virtual queries measure scene relations after specified human location, orientation, pose, or shape edits.

\noindent
\textbf{Agentic geometric reasoning.}
Visual agents use perception tools, generated programs, and geometric operators~\cite{VADAR,ViperGPT,VisProg,pySpatial,Skill3D,RieMind,SpatialClaw,think3d2026}.
VideoAgent combines tools with video memory~\cite{VideoAgent}; ChatHuman provides pose, shape, and contact tools~\cite{ChatHuman}; CROSS exposes typed geometry under a common coordinate contract~\cite{cross2026}.
HSG uses this tool-based approach to query persistent body--scene state and joint-level temporal measurements with a frozen VLM, without task-specific fine-tuning.

\section{Human-Scene QA 5K Benchmark}
\label{sec:benchmark}

Human-Scene QA 5K probes the relatively underexplored task of reasoning about articulated bodies in 3D scenes, using NymeriaPlus recordings and reference measurements~\cite{nymeriaplus}.
We describe the evaluated capabilities and construction process, then summarize the dataset statistics.

\subsection{Evaluated capabilities}

The benchmark tests whether models can combine observations over time to reason about articulated humans and their spatial relationships with the 3D scene.

\noindent
\textbf{Persistent scene modeling.}
Models must use previously observed object geometry to answer metric questions when objects are out of view.

\noindent
\textbf{Human pose and motion.}
Models must reason about 3D body motion as articulation, rather than the movement of a point or rigid object.

\noindent
\textbf{Human--scene representation.}
Models must relate the articulated body to the persistent scene, including head direction and clearance from objects.

\subsection{Task definition and evaluation}
\label{sec:task}
\label{sec:benchmark-scoring}

The task is to answer human--scene questions using synchronized RGB videos from two egocentric cameras.
The two views provide complementary observations of the articulated body and surrounding scene, particularly when the wearer's body is only partially visible in the egocentric view.
The inputs available to each evaluated method are specified in \cref{sec:experiment-protocol}.

LLM-based judgments depend on the chosen model, and reproducing them requires continued access to that model.
We therefore score measurement answers and closed-set selections deterministically.
Numerical answers are evaluated with explicit tolerances to allow small measurement differences.

Except for timestamps, a prediction $\hat y$ is accepted when
\begin{equation}
  |\hat y-y|\leq\tau(y), \qquad \tau(y)=\max(a,0.05|y|),
  \label{eq:answer-tolerance}
\end{equation}
where $y$ is the reference value and $a$ is $0.05\,\mathrm{m}$ for lengths, $0.5\,\mathrm{s}$ for durations, and $12^\circ$ for angles.
Circular angles use the shortest angular distance.
Interval endpoints each allow an error of $\max(0.5\,\mathrm{s},0.05T)$, where $T$ is the reference duration.
Absolute timestamps must lie within $0.5\,\mathrm{s}$ of a reference time; all tied extremum times are valid references.

\subsection{Dataset construction}
\label{sec:benchmark-construction}

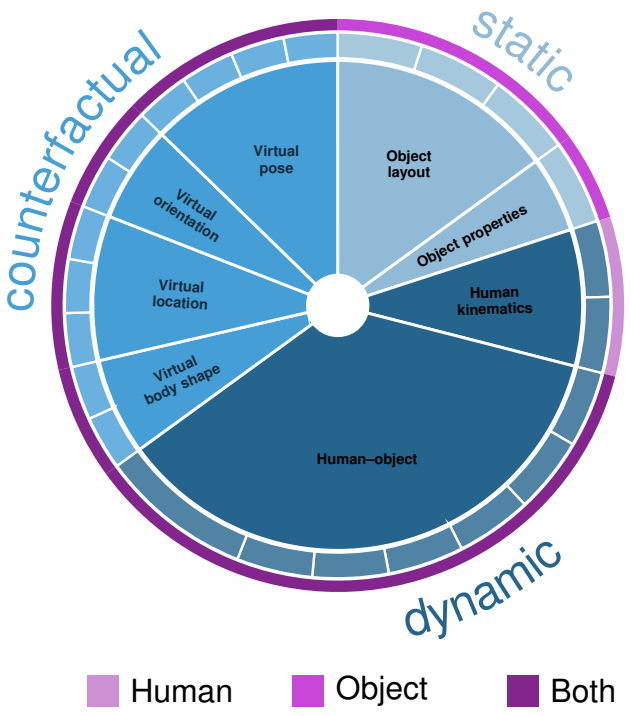
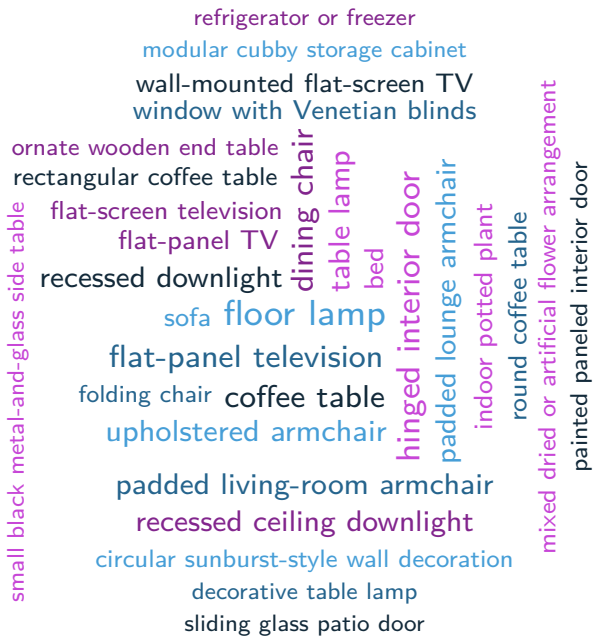
\begin{figure}[t]
  \centering
  \begin{subfigure}[t]{0.49\linewidth}
    \vspace{0pt}
    \centering
    \begin{minipage}[t][4.8cm][t]{\linewidth}
      \vspace{0pt}
      \centering
      \begingroup
\colorlet{qaVirtual}{HSGcolorBlue}
\colorlet{qaDynamic}{HSGcolorBlueMid}
\colorlet{qaStatic}{HSGcolorBlueLight}
\colorlet{qaHuman}{HSGcolorMagentaLight}
\colorlet{qaObject}{HSGcolorMagenta}
\colorlet{qaBoth}{HSGcolorMagentaMid}
\colorlet{qaWhite}{white}
\colorlet{qaLabel}{black}
\colorlet{qaLegendText}{black}
\begin{tikzpicture}[font=\sffamily, baseline=(current bounding box.north)]
  \foreach \questioncount/\category/\entity/\qaText [remember=\endangle as \startangle (initially 90)] in {
    750/qaStatic/qaObject/{Object\\layout},
    250/qaStatic/qaObject/{Object\\properties},
    450/qaDynamic/qaHuman/{Human\\kinematics},
    1800/qaDynamic/qaBoth/{Human--object},
    319/qaVirtual/qaBoth/{Virtual\\body shape},
    477/qaVirtual/qaBoth/{Virtual\\location},
    318/qaVirtual/qaBoth/{Virtual\\orientation},
    636/qaVirtual/qaBoth/{Virtual\\pose}
  } {
    \pgfmathsetmacro{\endangle}{\startangle-360*(\questioncount/5000)}
    \pgfmathsetmacro{\midangle}{(\startangle+\endangle)/2}
    \path[fill=\category,draw=qaWhite,line width=0.55pt]
      (\startangle:0.20) -- (\startangle:1.62)
      arc[start angle=\startangle,end angle=\endangle,radius=1.62]
      -- (\endangle:0.20)
      arc[start angle=\endangle,end angle=\startangle,radius=0.20] -- cycle;
    \path[fill=\entity]
      (\startangle:1.82) -- (\startangle:1.895)
      arc[start angle=\startangle,end angle=\endangle,radius=1.895]
      -- (\endangle:1.82)
      arc[start angle=\endangle,end angle=\startangle,radius=1.82] -- cycle;
    \pgfmathsetmacro{\labelangle}{\midangle}
    \ifdim\midangle pt<-90pt
      \pgfmathsetmacro{\labelangle}{\midangle+180}
    \fi
    \ifnum\questioncount>600
      \def\labelangle{0}
    \fi
    \def\qaLabelSize{2.745}
    \def\qaLabelLeading{3.1}
    \def\qaLabelRadius{1.04}
    \ifnum\questioncount<320
      \def\qaLabelRadius{1.15}
    \fi
    \ifnum\questioncount=250
      \def\qaText{Object properties}
      \def\qaLabelRadius{1.00}
    \fi
    \def\qaLabelColor{qaLabel}
    \edef\qaCurrentCategory{\category}
    \def\qaVirtualCategory{qaVirtual}
    \ifx\qaCurrentCategory\qaVirtualCategory
      \def\qaLabelColor{HSGcolorBlueDark}
    \fi
    \node[rotate=\labelangle,align=center,text=\qaLabelColor,
      font=\sffamily\bfseries\fontsize{\qaLabelSize}{\qaLabelLeading}\selectfont,
      text width=1.28cm,inner sep=0pt] at (\midangle:\qaLabelRadius) {\qaText};
  }
  \foreach \schemacount/\category [remember=\schemaend as \schemastart (initially 90)] in {
    250/qaStatic,
    250/qaStatic,
    250/qaStatic,
    250/qaStatic,
    225/qaDynamic,
    225/qaDynamic,
    225/qaDynamic,
    225/qaDynamic,
    225/qaDynamic,
    225/qaDynamic,
    225/qaDynamic,
    225/qaDynamic,
    450/qaDynamic,
    160/qaVirtual,
    159/qaVirtual,
    159/qaVirtual,
    159/qaVirtual,
    159/qaVirtual,
    159/qaVirtual,
    159/qaVirtual,
    159/qaVirtual,
    159/qaVirtual,
    159/qaVirtual,
    159/qaVirtual%
  } {
    \pgfmathsetmacro{\schemaend}{\schemastart-360*(\schemacount/5000)}
    \path[fill=\category!80,draw=qaWhite,line width=0.45pt]
      (\schemastart:1.635) -- (\schemastart:1.805)
      arc[start angle=\schemastart,end angle=\schemaend,radius=1.805]
      -- (\schemaend:1.635)
      arc[start angle=\schemaend,end angle=\schemastart,radius=1.635] -- cycle;
  }
  \path[use as bounding box] (-2.02,-2.68) rectangle (2.02,2.06);
  \path[overlay,decorate,decoration={text along path,text align=center,
    text={|\color{qaStatic}\sffamily\fontsize{9.0}{10}\selectfont|static}}]
    (90:2.015) arc[start angle=90,end angle=18,radius=2.015];
  \path[overlay,decorate,decoration={text along path,text align=center,
    text={|\color{qaDynamic}\sffamily\fontsize{9.0}{10}\selectfont|dynamic}}]
    (-115:2.24) arc[start angle=-115,end angle=-11,radius=2.24];
  \path[overlay,decorate,decoration={text along path,text align=center,
    text={|\color{qaVirtual}\sffamily\fontsize{9.0}{10}\selectfont|counterfactual}}]
    (216:2.015) arc[start angle=216,end angle=90,radius=2.015];
  \def\qaLegendY{-2.55}
  \foreach \x/\col/\txt in {-1.66/qaHuman/Human,-0.30/qaObject/Object,1.12/qaBoth/Both} {
    \fill[\col] (\x,\qaLegendY) ++(0,-3pt) rectangle +(6pt,6pt);
    \node[anchor=west,text=qaLegendText,
      font=\sffamily\fontsize{6.0}{7}\selectfont,inner sep=2pt]
      at (\x+0.211,\qaLegendY) {\txt};
  }
\end{tikzpicture}
\endgroup
    \end{minipage}
    \caption{
    question types 
    }
    \label{fig:benchmark-question-distribution}
  \end{subfigure}\hfill
  \begin{subfigure}[t]{0.49\linewidth}
    \vspace{0pt}
    \centering
    \begin{minipage}[t][4.8cm][t]{\linewidth}
      \vspace{0pt}
      \centering
      \begingroup
\colorlet{wcBlue}{HSGcolorBlue}
\colorlet{wcTeal}{HSGcolorMagenta}
\colorlet{wcPurple}{HSGcolorBlueMid}
\colorlet{wcOrange}{HSGcolorMagentaMid}
\colorlet{wcSlate}{HSGcolorBlueDark}
\begin{tikzpicture}[baseline=(current bounding box.north)]
  \path[use as bounding box] (0,0) rectangle (4.04,4.4);
  \node[anchor=center,rotate=0,inner sep=0pt,outer sep=0pt,
    text=wcBlue,font={\fontfamily{lmss}\selectfont\fontsize{6.80000}{7.48000}\selectfont}]
    at (2.003321,2.214197) {floor lamp};
  \node[anchor=center,rotate=90,inner sep=0pt,outer sep=0pt,
    text=wcTeal,font={\fontfamily{lmss}\selectfont\fontsize{6.29017}{6.91918}\selectfont}]
    at (2.706240,2.214197) {hinged interior door};
  \node[anchor=center,rotate=0,inner sep=0pt,outer sep=0pt,
    text=wcPurple,font={\fontfamily{lmss}\selectfont\fontsize{6.03884}{6.64273}\selectfont}]
    at (1.616715,1.933029) {flat-panel television};
  \node[anchor=center,rotate=90,inner sep=0pt,outer sep=0pt,
    text=wcOrange,font={\fontfamily{lmss}\selectfont\fontsize{5.95938}{6.55532}\selectfont}]
    at (2.003321,2.917116) {dining chair};
  \node[anchor=center,rotate=0,inner sep=0pt,outer sep=0pt,
    text=wcSlate,font={\fontfamily{lmss}\selectfont\fontsize{5.93935}{6.53328}\selectfont}]
    at (2.003321,1.687007) {coffee table};
  \node[anchor=center,rotate=0,inner sep=0pt,outer sep=0pt,
    text=wcBlue,font={\fontfamily{lmss}\selectfont\fontsize{5.71437}{6.28581}\selectfont}]
    at (1.616715,1.440985) {upholstered armchair};
  \node[anchor=center,rotate=90,inner sep=0pt,outer sep=0pt,
    text=wcTeal,font={\fontfamily{lmss}\selectfont\fontsize{5.69348}{6.26282}\selectfont}]
    at (2.249343,2.846824) {table lamp};
  \node[anchor=center,rotate=0,inner sep=0pt,outer sep=0pt,
    text=wcPurple,font={\fontfamily{lmss}\selectfont\fontsize{5.60912}{6.17004}\selectfont}]
    at (2.003321,1.089525) {padded living-room armchair};
  \node[anchor=center,rotate=0,inner sep=0pt,outer sep=0pt,
    text=wcOrange,font={\fontfamily{lmss}\selectfont\fontsize{5.58784}{6.14662}\selectfont}]
    at (2.003321,0.843504) {recessed ceiling downlight};
  \node[anchor=center,rotate=0,inner sep=0pt,outer sep=0pt,
    text=wcSlate,font={\fontfamily{lmss}\selectfont\fontsize{5.54502}{6.09952}\selectfont}]
    at (1.054379,2.460219) {recessed downlight};
  \node[anchor=center,rotate=90,inner sep=0pt,outer sep=0pt,
    text=wcBlue,font={\fontfamily{lmss}\selectfont\fontsize{5.43649}{5.98014}\selectfont}]
    at (2.952262,2.249343) {padded lounge armchair};
  \node[anchor=center,rotate=90,inner sep=0pt,outer sep=0pt,
    text=wcTeal,font={\fontfamily{lmss}\selectfont\fontsize{5.12041}{5.63245}\selectfont}]
    at (2.460219,2.530511) {bed};
  \node[anchor=center,rotate=0,inner sep=0pt,outer sep=0pt,
    text=wcPurple,font={\fontfamily{lmss}\selectfont\fontsize{5.09708}{5.60679}\selectfont}]
    at (2.003321,3.584890) {window with Venetian blinds};
  \node[anchor=center,rotate=0,inner sep=0pt,outer sep=0pt,
    text=wcOrange,font={\fontfamily{lmss}\selectfont\fontsize{5.09708}{5.60679}\selectfont}]
    at (1.300401,2.706240) {flat-panel TV};
  \node[anchor=center,rotate=0,inner sep=0pt,outer sep=0pt,
    text=wcSlate,font={\fontfamily{lmss}\selectfont\fontsize{5.02645}{5.52909}\selectfont}]
    at (2.003321,3.760620) {wall-mounted flat-screen TV};
  \node[anchor=center,rotate=0,inner sep=0pt,outer sep=0pt,
    text=wcBlue,font={\fontfamily{lmss}\selectfont\fontsize{5.00268}{5.50295}\selectfont}]
    at (1.230109,2.214197) {sofa};
  \node[anchor=center,rotate=90,inner sep=0pt,outer sep=0pt,
    text=wcTeal,font={\fontfamily{lmss}\selectfont\fontsize{4.95481}{5.45029}\selectfont}]
    at (3.198284,2.214197) {indoor potted plant};
  \node[anchor=center,rotate=90,inner sep=0pt,outer sep=0pt,
    text=wcPurple,font={\fontfamily{lmss}\selectfont\fontsize{4.93069}{5.42376}\selectfont}]
    at (3.409160,2.214197) {round coffee table};
  \node[anchor=center,rotate=0,inner sep=0pt,outer sep=0pt,
    text=wcOrange,font={\fontfamily{lmss}\selectfont\fontsize{4.88212}{5.37033}\selectfont}]
    at (1.089525,2.917116) {flat-screen television};
  \node[anchor=center,rotate=0,inner sep=0pt,outer sep=0pt,
    text=wcSlate,font={\fontfamily{lmss}\selectfont\fontsize{4.80833}{5.28916}\selectfont}]
    at (0.948941,3.127992) {rectangular coffee table};
  \node[anchor=center,rotate=0,inner sep=0pt,outer sep=0pt,
    text=wcBlue,font={\fontfamily{lmss}\selectfont\fontsize{4.73339}{5.20673}\selectfont}]
    at (2.003321,0.597482) {circular sunburst-style wall decoration};
  \node[anchor=center,rotate=90,inner sep=0pt,outer sep=0pt,
    text=wcTeal,font={\fontfamily{lmss}\selectfont\fontsize{4.68276}{5.15104}\selectfont}]
    at (3.620036,2.214197) {mixed dried or artificial flower arrangement};
  \node[anchor=center,rotate=0,inner sep=0pt,outer sep=0pt,
    text=wcPurple,font={\fontfamily{lmss}\selectfont\fontsize{4.57983}{5.03781}\selectfont}]
    at (0.948941,1.687007) {folding chair};
  \node[anchor=center,rotate=0,inner sep=0pt,outer sep=0pt,
    text=wcOrange,font={\fontfamily{lmss}\selectfont\fontsize{4.57983}{5.03781}\selectfont}]
    at (0.948941,3.338868) {ornate wooden end table};
  \node[anchor=center,rotate=90,inner sep=0pt,outer sep=0pt,
    text=wcSlate,font={\fontfamily{lmss}\selectfont\fontsize{4.57983}{5.03781}\selectfont}]
    at (3.830912,2.214197) {painted paneled interior door};
  \node[anchor=center,rotate=0,inner sep=0pt,outer sep=0pt,
    text=wcBlue,font={\fontfamily{lmss}\selectfont\fontsize{4.50109}{4.95120}\selectfont}]
    at (2.003321,3.971496) {modular cubby storage cabinet};
  \node[anchor=center,rotate=90,inner sep=0pt,outer sep=0pt,
    text=wcTeal,font={\fontfamily{lmss}\selectfont\fontsize{4.50109}{4.95120}\selectfont}]
    at (0.105438,1.651861) {small black metal-and-glass side table};
  \node[anchor=center,rotate=0,inner sep=0pt,outer sep=0pt,
    text=wcPurple,font={\fontfamily{lmss}\selectfont\fontsize{4.47453}{4.92199}\selectfont}]
    at (2.003321,0.386606) {decorative table lamp};
  \node[anchor=center,rotate=0,inner sep=0pt,outer sep=0pt,
    text=wcOrange,font={\fontfamily{lmss}\selectfont\fontsize{4.44782}{4.89260}\selectfont}]
    at (2.003321,4.182372) {refrigerator or freezer};
  \node[anchor=center,rotate=0,inner sep=0pt,outer sep=0pt,
    text=wcSlate,font={\fontfamily{lmss}\selectfont\fontsize{4.44782}{4.89260}\selectfont}]
    at (2.003321,0.175730) {sliding glass patio door};
\end{tikzpicture}
\endgroup
    \end{minipage}
    \caption{
    object classes
    }
    \label{fig:benchmark-object-distribution}
  \end{subfigure}
  \caption{
  \textbf{Human-Scene QA 5K diversity.}
  (a) Inner to outer: question types, 24 schemas, required perception.
  (b) Thirty most referenced object classes; larger words indicate more references.
  Questions span \textcolor{HSGcolorBlueLight}{static}, \textcolor{HSGcolorBlueMid}{dynamic}, and \textcolor{HSGcolorBlue}{counterfactual} reasoning; 71\% require \textcolor{HSGcolorMagentaMid}{both} \textcolor{HSGcolorMagentaLight}{human} and \textcolor{HSGcolorMagenta}{object} perception.
  }
  \label{fig:benchmark-composition}
\end{figure}

From 24 human-designed schemas selected through multiple rounds of internal review (\cref{fig:question-schemas}), we automatically instantiate questions with entities, times, and measurements from NymeriaPlus ground truth~\cite{nymeriaplus}, using deterministic rules.
These schemas span object geometry, articulated body measurements, body--object relations, temporal extrema, and geometric counterfactuals.

Schemas limit wording variation while controlling object and time sampling, and hence dataset composition.
Our preliminary experiments favored this clarity and control over wording diversity.
Deterministic instantiation controls wording and answer construction, but question quality and answerability still depend on the reference annotations.

From 30 sequences, we generated over 500,000 candidates.
Rules exclude unanswerable cases, such as pose questions without a visible person, and require a margin between correct answers and distractors.

We selected 5,000 questions with the composition described in \cref{sec:benchmark-release}.
Sequence diversity matters more than question count (\cref{sec:experiments-dataset-size}), while larger evaluations increase cost and limit accessibility (\cref{sec:experiments-usd-cost}).

\subsection{Question types and statistics}
\label{sec:benchmark-release}

Questions cover \emph{static} scene geometry, \emph{dynamic} body relations over time, and \emph{virtual} geometric edits.
Virtual questions ask about a specified edit, not a predicted future.
Questions involve objects, humans, or both; most require reasoning about both the body and scene (\cref{fig:benchmark-question-distribution}).

Questions are balanced across sequences, and every eligible object is mentioned at least once (\cref{fig:benchmark-object-distribution}).
We design answer formats to limit success through random guessing, with benchmark-wide expected chance accuracy below 10\% under the guessing protocol described in the supplementary material.

In a human review of 151 questions, seven (4.6\%) were flagged for ambiguous object descriptions.
The supplementary material provides object eligibility criteria, answerability filters, additional statistics, and question examples.

\section{Human-Scene Graph}
\label{sec:hsg}

We introduce Human-Scene Graph (HSG), a persistent geometric memory that a frozen VLM queries for human--scene reasoning.
Together, HSG and the VLM form our baseline agent for Human-Scene QA 5K.
HSG unifies persistent object geometry and time-indexed articulated bodies in a shared metric memory, supporting temporal measurements and geometric queries after specified edits.

We describe the representation, virtual human nodes, queries, compression, and perception pipeline below; further examples and implementation details are in the supplementary material.

\subsection{A persistent, articulated scene representation}
\label{sec:hsg-state}

\begin{figure*}[t]
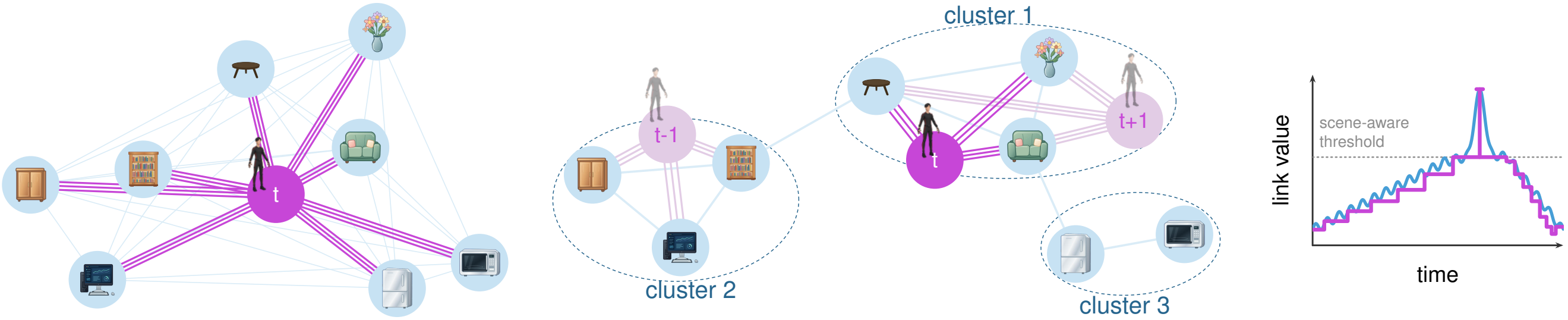

  \centering
  \newlength{\hsgPanelHeight}
  \setlength{\hsgPanelHeight}{0.20\textwidth}

  \captionsetup[subfigure]{
    labelformat=hsgpanel,
    labelsep=space,
    font=small,
    justification=centering,
    singlelinecheck=true
  }

  \newcommand{\hsgAlignedPanel}[1]{%
    \raisebox{-\depth}[\hsgPanelHeight][0pt]{%
      \resizebox*{!}{\hsgPanelHeight}{\input{#1}}%
    }%
  }

  \begin{subfigure}[t]{0.32\textwidth}
    \centering
    \vspace{0pt}
    \raisebox{-\depth}[\hsgPanelHeight][0pt]{%
      \resizebox*{!}{\hsgPanelHeight}{\input{figures/hsg-compact-dense-graph}}%
    }%
  
    \par
    \caption{\mbox{naive HSG with dense connections}}
    \label{fig:hsg-representation-a}
  \end{subfigure}\hspace{0.025\textwidth}%
  \begin{subfigure}[t]{0.44\textwidth}
    \centering
    \vspace{0pt}
    \raisebox{-\depth}[\hsgPanelHeight][0pt]{%
      \resizebox*{!}{\hsgPanelHeight}{\input{figures/hsg-sparse-graph}}%
    }%
  
    \par
    \caption{\mbox{sparse HSG with fewer \textcolor{HSGcolorMagenta}{dynamic} links}}
    \label{fig:hsg-representation-b}
  \end{subfigure}\hspace{0.025\textwidth}%
  \begin{subfigure}[t]{0.19\textwidth}
    \centering
    \vspace{0pt}
    \raisebox{-\depth}[\hsgPanelHeight][0pt]{%
      \resizebox*{!}{\hsgPanelHeight}{\begingroup%
\colorlet{hsgSignal}{HSGcolorBlue}%
\colorlet{hsgCompact}{HSGcolorMagenta}%
\colorlet{hsgThreshold}{black!45}%
\pgfmathsetlengthmacro{\hsgSignalHeight}{0.68*(\linewidth-15pt)}%
\pgfmathsetlengthmacro{\hsgSignalPadding}{(\hsgPanelHeight-\hsgSignalHeight)/2}%
\begin{tikzpicture}[baseline=(current bounding box.south)]
\begin{axis}[
  name=hsgsignalplot,
  scale only axis,
  width=\dimexpr\linewidth-15pt\relax,
  height=\hsgSignalHeight,
  xmin=0, xmax=15, ymin=0, ymax=6,
  axis lines=left,
  axis line style={black!80, line width=0.55pt, -{Stealth[length=2.5pt]}},
  ticks=none,
  xlabel={time},
  ylabel={link value},
  label style={font=\sffamily\fontsize{7}{8}\selectfont},
  xlabel style={at={(axis description cs:0.5,0)}, anchor=north, yshift=-3pt},
  ylabel style={at={(axis description cs:0,0.5)}, anchor=south, yshift=4pt},
  clip=true,
  /tikz/line cap=round,
  /tikz/line join=round,
]
\addplot[hsgThreshold, densely dotted, line width=0.45pt]
  coordinates {(0,3.1) (15,3.1)};
\node[anchor=south west, align=left, inner sep=0pt, xshift=2pt, yshift=3pt,
  text=hsgThreshold, font=\sffamily\fontsize{5}{6}\selectfont]
  at (axis cs:0,3.1) {scene-aware\\threshold};
\addplot[hsgSignal, line width=1.0pt, domain=0:15, samples=321]
  {(x < 8 ? 0.55+0.30*x :
    (x < 10 ? 2.95+0.12*(x-8) :
      (x < 11.7 ? 3.19-0.05*(x-10) : 3.105-0.79*(x-11.7))))
    + 2.3*exp(-((x-10)/0.42)^2)
    + 0.16*sin(deg(2*pi*x/0.7))*(1-exp(-((x-10)/0.7)^2))};
\addplot[hsgCompact, line width=1.2pt, const plot]
  coordinates {
    (0,0.55) (0.7,0.85) (2.1,1.2) (3.5,1.55) (5.1,1.95)
    (6.7,2.5) (8.4,3.1) (11.6,2.95) (12.1,2.5) (12.6,2.05)
    (13.1,1.55) (13.6,1.0) (14.0,0.65) (14.3,0.4) (14.55,0.65) (15,0.65)
  };
\addplot[hsgCompact, line width=1.2pt]
  coordinates {(10,3.1) (10,5.49)};
\addplot[hsgCompact, line width=1.2pt]
  coordinates {(9.8,5.49) (10.2,5.49)};
\end{axis}
\pgfresetboundingbox
\path[use as bounding box]
  ([xshift=-12pt,yshift=-\hsgSignalPadding]hsgsignalplot.south west) rectangle
  ([xshift=3pt,yshift=\hsgSignalPadding]hsgsignalplot.north east);
\end{tikzpicture}%
\endgroup%
}%
    }%
  
    \par
    \caption{\mbox{time-series compression}}
    \label{fig:hsg-representation-c}
  \end{subfigure}

  \caption{
  \textbf{HSG representation and compression.}
    Dense links (a) grow costly with duration and object count.
    Clustering and nearby joint--object links (b) reduce connectivity.
    Quantization and thresholding (c) compress distance signals while retaining the maximum within each clipped interval.
    Human--object links, shown as triple lines, dominate storage because they encode relations over time.
  }
  \label{fig:hsg-representation}
  \vspace{-1.0em}
\end{figure*}

We represent the scene as
\begin{equation}
  \mathcal{G}=\{\mathcal{O},\mathcal{H}(t),\mathcal{L},\mathcal{V}(t)\},
  \label{eq:hsg}
\end{equation}
where $\mathcal{O}$ contains static objects, $\mathcal{H}(t)$ human nodes, $\mathcal{L}$ static object--object links, and $\mathcal{V}(t)$ dynamic links.
Static links store 3D vectors encoding distance and direction; dynamic links add validity bits (\cref{fig:hsg-representation}).

\begin{figure}[tb]
  \centering
  \includegraphics[width=\linewidth]{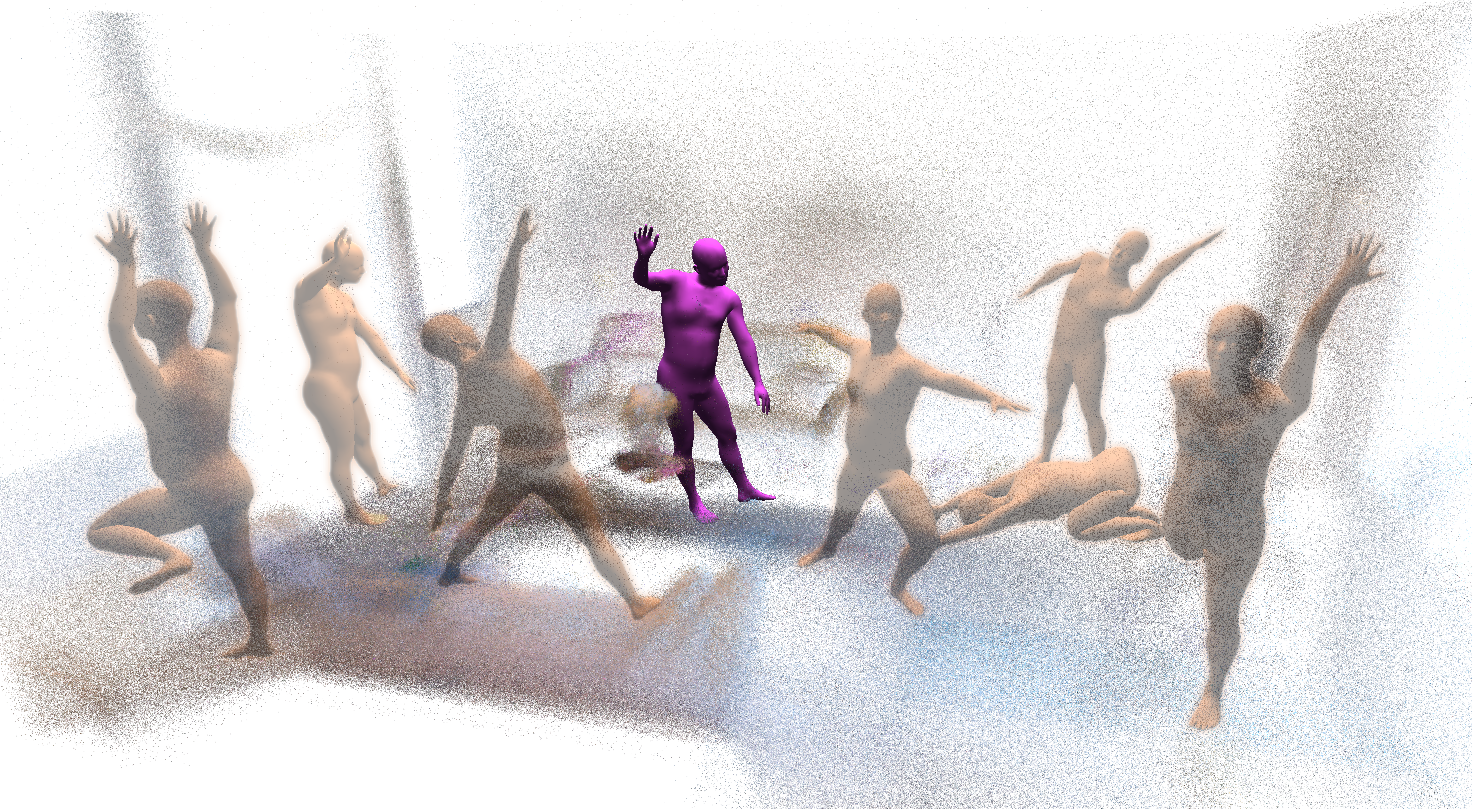}
  \caption{
  \textcolor{HSGcolorOrange}{\textbf{Virtual human nodes}} support body--scene queries after counterfactual geometric edits to the \textcolor{HSGcolorMagenta}{observed body}.
  }
  \label{fig:hsg-virtual}
\end{figure}

Static objects store visual appearance and oriented bounding boxes.
Human nodes store visual appearance, body shape, and pose as joint-to-pelvis vectors.
Dynamic links store oriented human--object distances over time and identify the joint closest to each object.

Distances are measured between surfaces:
\begin{equation}
  d(A,B)=\min_{\mathbf{a}\in\partial A,\,\mathbf{b}\in\partial B}
  \|\mathbf{a}-\mathbf{b}\|_2,
  \label{eq:joint-obb}
\end{equation}
where $\partial A$ and $\partial B$ denote the surfaces.
Even a small pose change can therefore change body--object distances.

Validity bits mark unavailable or invalid evidence, allowing the agent to abstain rather than guess.

\subsection{Virtual human nodes}
\label{sec:hsg-virtual}

Inspired by virtual graph nodes~\cite{MindEditBench}, virtual human nodes support reasoning after specified changes in location, orientation, body shape, or pose.
Location and orientation edits are illustrated in the supplementary material.

For shape edits, the VLM translates a description into target body measurements.
Small finite-difference perturbations of the current SMPL shape coefficients estimate a measurement Jacobian.
Damped Gauss--Newton updates reduce measurement errors while regularization penalizes departure from the source shape.
After each update, we regenerate and remeasure the body to guide the next step.

Standard text-to-pose models offer limited metric control and coverage beyond their training distribution.
For virtual nodes, controllable geometry is more important than anatomical realism or motion feasibility.

We combine a VLM, UniPose~\cite{UniPose}, and measurement feedback for open-vocabulary pose edits.
The VLM specifies target joint angles and normalized distances between body parts, with tolerances.
UniPose iteratively edits the pose using corrective text based on measured deviations, and we retain the best candidate.
The loop stops when the pose-defining constraints are satisfied or the iteration limit is reached (\cref{fig:hsg-virtual}).
All virtual humans are checked for collisions with known objects.

\subsection{Querying the memory}
\label{sec:hsg-query}

Rather than placing the full HSG in its context, the VLM selects deterministic query tools and their arguments.
For example, $\operatorname{max}(d,t_1,t_2)$ returns the maximum distance $d$ between timestamps $t_1$ and $t_2$.

The query tools expose task-relevant operations on the HSG and can be adapted to other tasks.
The full list is in the supplementary material.

\subsection{Scaling and compression}
\label{sec:hsg-storage}

A naive graph would link human joints to every scene object.
Dynamic-link storage grows linearly with duration, while dense object connectivity grows quadratically with object count.
We reduce storage by retaining detailed relations for nearby objects and less detail for distant objects.

\noindent
\textbf{Links.}
A scene-dependent threshold groups objects into local clusters, with dense links within clusters and one link between clusters.
Body joints connect to the pelvis root, and one link connects the human to each object.
Dense joint--object links are retained only for nearby objects and updated as the person moves (\cref{fig:hsg-representation-b}).
Approximating omitted distances by summing surface--surface link lengths introduces errors because these distances are not additive.

\noindent
\textbf{Distance clipping.}
For each contiguous interval in which a distance exceeds a scene-dependent threshold, we retain the interval boundaries, maximum distance, and timestamp of that maximum (\cref{fig:hsg-representation-c}).

\noindent
\textbf{Distance-aware nonlinear quantization} uses smaller steps at short distances and larger steps at long distances, preserving greater precision for nearby interactions.

\noindent
\textbf{Encoding.}
Lossless encoding further compacts the retained time series; we use LZMA~\cite{lzma}.

The effect of lossy compression is in \cref{sec:experiments-compression,tab:experiments-compression}.

\begin{table*}[t]
\centering
\fontsize{8.5}{9.5}\selectfont
\setlength{\tabcolsep}{3pt}
\renewcommand{\arraystretch}{1.08}
\begin{tabularx}{\textwidth}{
  @{}
  l |
  >{\hsize=1.40\hsize\linewidth=\hsize
    \raggedleft\arraybackslash}X
  l |
  >{\hsize=1.05\hsize\linewidth=\hsize
    \raggedleft\arraybackslash}X
  >{\hsize=1.50\hsize\linewidth=\hsize
    \raggedleft\arraybackslash}X
  >{\hsize=0.65\hsize\linewidth=\hsize
    \raggedleft\arraybackslash}X |
  >{\hsize=0.80\hsize\linewidth=\hsize
    \raggedleft\arraybackslash}X
  >{\hsize=0.80\hsize\linewidth=\hsize
    \raggedleft\arraybackslash}X
  >{\hsize=0.80\hsize\linewidth=\hsize
    \raggedleft\arraybackslash}X
  @{}
}
{Representation} & \mbox{Accuracy $\uparrow$ (\%)} & &
\mbox{abst. (\%)} & \mbox{answ. acc. (\%)} &
\$ & Static & Dynamic & Virtual \\
\midrule
Chance & 7.2 &  & \textcolor{black!70}{--} & \textcolor{black!70}{--} & \textcolor{black!70}{--} & \textcolor{black!70}{4.1} & \textcolor{black!70}{6.7} & \textcolor{black!70}{9.6} \\
Questions only & 0.7 &  & \textcolor{black!70}{98.4} & \textcolor{black!70}{41.3} & \textcolor{black!70}{0.9} & \textcolor{black!70}{1.6} & \textcolor{black!70}{0.4} & \textcolor{black!70}{0.5} \\
Fixed frames & 16.0 &  & \textcolor{black!70}{36.2} & \textcolor{black!70}{25.0} & \textcolor{black!70}{53.0} & \textcolor{black!70}{13.6} & \textcolor{black!70}{19.0} & \textcolor{black!70}{13.5} \\
Frame-retrieval agent & 20.2 &  & \textcolor{black!70}{25.1} & \textcolor{black!70}{26.9} & \textcolor{black!70}{37.2} & \textcolor{black!70}{14.0} & \textcolor{black!70}{25.4} & \textcolor{black!70}{17.0} \\
\rowcolor{HSGcolorTableHighlight}
{HSG agent} & {30.0} & {\fontsize{6.5}{7.5}\selectfont\textcolor{HSGcolorGreen}{(+9.8)}} & \textcolor{black!70}{35.5} & \textcolor{black!70}{46.6} & \textcolor{black!70}{16.0} & \textcolor{black!70}{16.8} & \textcolor{black!70}{41.2} & \textcolor{black!70}{23.1} \\
\end{tabularx}
\caption{
\textbf{HSG outperforms visual baselines} on Human-Scene QA 5K with GPT-5.6 Luna.
\textit{Abst.}: abstention; \textit{answ. acc.}: accuracy on answered questions; \$: total answering cost.
Abstentions count as errors.
HSG reaches 30.0\% accuracy overall and 41.2\% on dynamic questions, gaining 9.8 and 15.8 percentage points over frame retrieval.
The frame-retrieval agent abstains less often despite lower accuracy on answered questions than the HSG agent, suggesting overconfidence.
}
\label{tab:experiments-main}
\end{table*}
\begin{table*}[t]
\centering
\fontsize{8.5}{9.5}\selectfont
\setlength{\tabcolsep}{3pt}
\renewcommand{\arraystretch}{1.12}

\begin{tabularx}{\textwidth}{
  @{}
  l
  c |
  >{\hsize=1.65\hsize\linewidth=\hsize
    \raggedleft\arraybackslash}X
  l
  >{\hsize=1.05\hsize\linewidth=\hsize
    \raggedleft\arraybackslash}X
  >{\hsize=1.50\hsize\linewidth=\hsize
    \raggedleft\arraybackslash}X
  >{\hsize=0.65\hsize\linewidth=\hsize
    \raggedleft\arraybackslash}X |
  >{\hsize=0.70\hsize\linewidth=\hsize
    \raggedleft\arraybackslash}X
  >{\hsize=0.75\hsize\linewidth=\hsize
    \raggedleft\arraybackslash}X
  >{\hsize=0.70\hsize\linewidth=\hsize
    \raggedleft\arraybackslash}X
  @{}
}
Model & HSG &
\mbox{Accuracy $\uparrow$ (\%)} & &
\mbox{abst. (\%)} &
\mbox{answ. acc. (\%)} &
\$ & Static & Dynamic & Virtual \\
\midrule

\rowcolor{HSGcolorTableHighlight}
DeepSeek V4 Flash$^\dagger$ &
\textcolor{HSGcolorPositive}{\cmark} &
20.4 & &
\textcolor{black!70}{50.6} &
\textcolor{black!70}{41.3} &
\textcolor{black!70}{22.5} &
\textcolor{black!70}{9.5} &
\textcolor{black!70}{32.0} &
\textcolor{black!70}{11.7} \\

\rowcolor{HSGcolorTableHighlight}
Qwen3-235B-A22B$^\dagger$ &
\textcolor{HSGcolorPositive}{\cmark} &
23.3 & &
\textcolor{black!70}{38.5} &
\textcolor{black!70}{37.9} &
\textcolor{black!70}{26.0} &
\textcolor{black!70}{14.5} &
\textcolor{black!70}{34.7} &
\textcolor{black!70}{13.7} \\

GPT-5.6 Luna & \xmark &
20.3 & &
\textcolor{black!70}{24.4} &
\textcolor{black!70}{26.9} &
\textcolor{black!70}{7.6} &
\textcolor{black!70}{12.0} &
\textcolor{black!70}{26.0} &
\textcolor{black!70}{17.7} \\
\rowcolor{HSGcolorTableHighlight}
& \textcolor{HSGcolorPositive}{\cmark} &
28.2 &
{\fontsize{6.5}{7.5}\selectfont
 \textcolor{HSGcolorPositive}{(+7.9)}} &
\textcolor{black!70}{34.9} &
\textcolor{black!70}{43.3} &
\textcolor{black!70}{3.2} &
\textcolor{black!70}{16.5} &
\textcolor{black!70}{38.7} &
\textcolor{black!70}{21.4} \\

Gemma 4-31B-IT & \xmark &
15.6 & &
\textcolor{black!70}{42.6} &
\textcolor{black!70}{27.2} &
\textcolor{black!70}{1.3} &
\textcolor{black!70}{7.0} &
\textcolor{black!70}{22.2} &
\textcolor{black!70}{12.0} \\
\rowcolor{HSGcolorTableHighlight}
& \textcolor{HSGcolorPositive}{\cmark} &
29.1 &
{\fontsize{6.5}{7.5}\selectfont
 \textcolor{HSGcolorPositive}{(+13.5)}} &
\textcolor{black!70}{28.8} &
\textcolor{black!70}{40.9} &
\textcolor{black!70}{8.0} &
\textcolor{black!70}{15.0} &
\textcolor{black!70}{40.2} &
\textcolor{black!70}{22.9} \\

GLM 5.3 Flash & \xmark &
22.1 & &
\textcolor{black!70}{5.1} &
\textcolor{black!70}{23.3} &
\textcolor{black!70}{38.8} &
\textcolor{black!70}{16.5} &
\textcolor{black!70}{31.1} &
\textcolor{black!70}{13.7} \\
\rowcolor{HSGcolorTableHighlight}
& \textcolor{HSGcolorPositive}{\cmark} &
31.9 &
{\fontsize{6.5}{7.5}\selectfont
 \textcolor{HSGcolorPositive}{(+9.8)}} &
\textcolor{black!70}{13.6} &
\textcolor{black!70}{36.9} &
\textcolor{black!70}{17.9} &
\textcolor{black!70}{18.0} &
\textcolor{black!70}{42.9} &
\textcolor{black!70}{25.7} \\

Gemini 3.8 Flash & \xmark &
12.6 & &
\textcolor{black!70}{43.1} &
\textcolor{black!70}{22.1} &
\textcolor{black!70}{46.3} &
\textcolor{black!70}{17.0} &
\textcolor{black!70}{12.0} &
\textcolor{black!70}{10.9} \\
\rowcolor{HSGcolorTableHighlight}
& \textcolor{HSGcolorPositive}{\cmark} &
32.8 &
{\fontsize{6.5}{7.5}\selectfont
 \textcolor{HSGcolorPositive}{(+20.2)}} &
\textcolor{black!70}{28.8} &
\textcolor{black!70}{46.1} &
\textcolor{black!70}{51.6} &
\textcolor{black!70}{20.0} &
\textcolor{black!70}{44.0} &
\textcolor{black!70}{25.7} \\

\end{tabularx}

\caption{
\textbf{HSG gains across models} on Human-Scene QA 1K.
\cmark: HSG; \xmark: frame retrieval; $^\dagger$: text-only models.
\textit{Abst.}: abstention; \textit{answ. acc.}: accuracy on answered questions; \$: total answering cost.
HSG gains 7.9--20.2 percentage points across all four paired VLMs.%
}
\label{tab:experiments-1k-models}
\end{table*}

\subsection{Perception pipeline}
\label{sec:hsg-construction}

Constructing HSG requires 3D object bounding boxes and scene-aligned human poses.
We detect objects with the open-vocabulary detector OWLv2~\cite{minderer2023scaling} and lift their 2D boxes into 3D with Boxer~\cite{detone2026boxer}.
Detections from multiple cameras are merged using DINO-assisted~\cite{simeoni2025dinov3} non-maximum suppression.

We detect people with SAM3~\cite{carion2025sam3segmentconcepts} and estimate their poses with SAM-3D-Body~\cite{yang2026sam3dbody}.
Poses are aligned to the scene using SLAM-estimated camera poses and, when needed, depth estimated by Pi3X~\cite{wang2025pi}.

The HSG pipeline uses RGB videos and precomputed SLAM-estimated camera poses.
The ablation also supplies scene alignment and reference-assisted person association.
The modular design allows improved perception tools to refine HSG; \cref{sec:experiment-ablation} measures their influence.

\section{Experiments}
\label{sec:experiments}

\begin{table*}[t]
\centering
\fontsize{8.5}{9.5}\selectfont
\ifdefined\XeTeXversion
\setlength{\tabcolsep}{1.8pt}
\else
\setlength{\tabcolsep}{3.4pt}
\fi
\renewcommand{\arraystretch}{1.18}

\begin{tabularx}{\textwidth}{
  @{}
  lcccccc |
  >{\hsize=1.60\hsize\linewidth=\hsize
    \raggedleft\arraybackslash}X
  >{\hsize=1.05\hsize\linewidth=\hsize
    \raggedleft\arraybackslash}X
  >{\hsize=1.40\hsize\linewidth=\hsize
    \raggedleft\arraybackslash}X |
  >{\hsize=0.55\hsize\linewidth=\hsize
    \raggedleft\arraybackslash}X
  >{\hsize=0.75\hsize\linewidth=\hsize
    \raggedleft\arraybackslash}X
  >{\hsize=0.65\hsize\linewidth=\hsize
    \raggedleft\arraybackslash}X
  @{}
}
& 2D obj & 3D obj &
H-S a. & 2D hum &
hum pose & desc. &
\mbox{Accuracy $\uparrow$ (\%)} &
\mbox{abst. (\%)} &
\mbox{answ. acc. (\%)} &
Static & Dynamic & Virtual \\
\midrule

\rowcolor{HSGcolorTableHighlight}
HSG &
\textcolor{black!55}{\xmark} &
\textcolor{black!55}{\xmark} &
\textcolor{black!55}{\xmark} &
\textcolor{black!55}{\xmark} &
\textcolor{black!55}{\xmark} &
\textcolor{black!55}{\xmark} &
28.2 &
\textcolor{black!70}{34.9} &
\textcolor{black!70}{43.3} &
\textcolor{black!70}{16.5} &
\textcolor{black!70}{38.7} &
\textcolor{black!70}{21.4} \\

\textcolor{black}{A1} &
\textcolor{black!55}{\xmark} &
\textcolor{black!55}{\xmark} &
\textcolor{HSGcolorPositive}{\cmark} &
\textcolor{black!55}{\xmark} &
\textcolor{black!55}{\xmark} &
\textcolor{black!55}{\xmark} &
29.7 &
\textcolor{black!70}{37.8} &
\textcolor{black!70}{47.7} &
\textcolor{black!70}{16.0} &
\textcolor{black!70}{43.6} &
\textcolor{black!70}{19.7} \\

\textcolor{black}{A2} &
\textcolor{black!55}{\xmark} &
\textcolor{black!55}{\xmark} &
\textcolor{HSGcolorPositive}{\cmark} &
\textcolor{black!55}{\xmark} &
\textcolor{HSGcolorPositive}{\cmark} &
\textcolor{black!55}{\xmark} &
36.3 &
\textcolor{black!70}{33.7} &
\textcolor{black!70}{54.8} &
\textcolor{black!70}{15.5} &
\textcolor{black!70}{51.8} &
\textcolor{black!70}{28.3} \\

\textcolor{black}{A3} &
\textcolor{black!55}{\xmark} &
\textcolor{black!55}{\xmark} &
\textcolor{HSGcolorPositive}{\cmark} &
\textcolor{HSGcolorPositive}{\cmark} &
\textcolor{HSGcolorPositive}{\cmark} &
\textcolor{black!55}{\xmark} &
41.5 &
\textcolor{black!70}{26.3} &
\textcolor{black!70}{56.3} &
\textcolor{black!70}{14.5} &
\textcolor{black!70}{58.4} &
\textcolor{black!70}{35.1} \\

\textcolor{black}{A4} &
\textcolor{HSGcolorPositive}{\cmark} &
\textcolor{black!55}{\xmark} &
\textcolor{black!55}{\xmark} &
\textcolor{black!55}{\xmark} &
\textcolor{black!55}{\xmark} &
\textcolor{black!55}{\xmark} &
35.1 &
\textcolor{black!70}{25.8} &
\textcolor{black!70}{47.3} &
\textcolor{black!70}{26.0} &
\textcolor{black!70}{43.6} &
\textcolor{black!70}{29.4} \\

\textcolor{black}{A5} &
\textcolor{HSGcolorPositive}{\cmark} &
\textcolor{HSGcolorPositive}{\cmark} &
\textcolor{black!55}{\xmark} &
\textcolor{black!55}{\xmark} &
\textcolor{black!55}{\xmark} &
\textcolor{black!55}{\xmark} &
48.4 &
\textcolor{black!70}{15.4} &
\textcolor{black!70}{57.5} &
\textcolor{black!70}{52.5} &
\textcolor{black!70}{55.8} &
\textcolor{black!70}{36.6} \\

\textcolor{black}{A6} &
\textcolor{HSGcolorPositive}{\cmark} &
\textcolor{HSGcolorPositive}{\cmark} &
\textcolor{HSGcolorPositive}{\cmark} &
\textcolor{HSGcolorPositive}{\cmark} &
\textcolor{HSGcolorPositive}{\cmark} &
\textcolor{black!55}{\xmark} &
72.9 &
\textcolor{black!70}{6.9} &
\textcolor{black!70}{78.3} &
\textcolor{black!70}{53.5} &
\textcolor{black!70}{84.2} &
\textcolor{black!70}{69.4} \\

\textcolor{black}{A7} &
\textcolor{HSGcolorPositive}{\cmark} &
\textcolor{HSGcolorPositive}{\cmark} &
\textcolor{HSGcolorPositive}{\cmark} &
\textcolor{HSGcolorPositive}{\cmark} &
\textcolor{HSGcolorPositive}{\cmark} &
\textcolor{HSGcolorPositive}{\cmark} &
92.6 &
\textcolor{black!70}{1.1} &
\textcolor{black!70}{93.6} &
\textcolor{black!70}{94.0} &
\textcolor{black!70}{94.4} &
\textcolor{black!70}{89.4} \\

\end{tabularx}

\caption{
\textbf{Perception and grounding ablations} on Human-Scene QA 1K.
\cmark: ground-truth (GT) substitutions; \textit{H-S a.}: human--scene alignment; \textit{desc.}: direct object IDs.
\textit{Abst.}: abstention; \textit{answ. acc.}: accuracy on answered questions.
Replacing object perception (A5) gives a larger gain than human perception (A3).
Adding direct object IDs to GT geometry (A6 $\rightarrow$ A7) raises accuracy to 92.6\%.
}
\label{tab:experiments-ablation}
\end{table*}

We evaluate HSG against visual baselines and compare models, perception components, storage, and evaluation scale.
The experiments show that human--scene reasoning remains challenging even for recent proprietary VLMs.

\subsection{Experimental setup}
\label{sec:experiment-protocol}

The main comparison in \cref{tab:experiments-main} uses all 5,000 questions from Human-Scene QA 5K (\cref{sec:benchmark}); model comparisons and ablations (\cref{tab:experiments-1k-models,tab:experiments-ablation,tab:experiments-compression}) use 1,000-question subsets, denoted Human-Scene QA 1K.

We compare three agents and a questions-only control.
The \emph{fixed frames} baseline receives frames at 50 uniformly sampled timestamps, fewer than five per minute for these long recordings, and may miss brief events.
The \emph{frame-retrieval agent} starts with frames at five uniformly sampled timestamps and can request additional frames from any video timestamp.
The \emph{HSG agent} queries only the graph and cannot request images.

Visual agents receive paired camera frames at each timestamp.
All three agents use the same two source videos; HSG construction additionally uses precomputed SLAM-estimated camera poses (\cref{sec:hsg-construction}).
All models are frozen, without task-specific adaptation.

\subsubsection{Accuracy and abstention}

Models may abstain with ``I don't know.''
Questions are constructed to be answerable from the reference data, and abstention counts as an error.
An incorrect guess receives the same score as an abstention.
We report abstention rates and accuracy on answered questions alongside overall accuracy to characterize answer coverage and correctness.
A low abstention rate can indicate overconfidence.

\subsection{Baseline comparison and other VLMs}
\label{sec:main-comparison}

With GPT-5.6 Luna, the HSG agent reaches 30.0\% accuracy versus 20.2\% for frame retrieval (\cref{tab:experiments-main}).
Its abstention rate is similar to that of the fixed-frames baseline.
Retrieval abstains less often, but its answered-question accuracy is only slightly higher than that of the fixed-frames (26.9\% versus 25.0\%).
Retrieval's higher overall accuracy partly reflects its lower abstention rate, which suggests overconfidence.

HSG is almost twice as accurate on answered questions as the visual agents.
The largest gain over frame retrieval is on dynamic questions, from 25.4\% to 41.2\%.
The ablations identify object perception as an important limitation for static and virtual questions.
Without visual evidence, the questions-only baseline achieves 0.7\% accuracy and abstains on 98.4\% of questions, which indicates low information leakage from the questions.

\cref{tab:experiments-1k-models} compares open-source and proprietary models on Human-Scene QA 1K.
Qwen and DeepSeek are evaluated only with HSG because the evaluated variants lack vision encoders.

The gain varies, but HSG improves accuracy for every paired VLM.
Performance also varies less across these VLMs with HSG than with frame retrieval.

For GPT-5.6 Luna on the full benchmark, estimated answering costs are \$16.0 for HSG versus \$37.2 for retrieval.
The saving is model-dependent: avoiding image tokens does not always offset additional agentic turns (\cref{tab:experiments-1k-models}).

\subsection{Ablation study}
\label{sec:experiment-ablation}

\cref{tab:experiments-ablation} replaces HSG components with ground truth (GT) to separate perception and downstream reasoning limitations.

A1 replaces human--scene alignment, raising accuracy from 28.2\% to 29.7\%.
A2 additionally replaces human poses at timestamps where humans are detected.
A3 also supplies GT human detections.
Accuracy reaches 36.3\% and 41.5\%, respectively, indicating larger effects from pose and detection quality than from alignment alone.

A4 replaces OWLv2 detections with GT 2D boxes, lifted to 3D by Boxer; A5 supplies GT 3D boxes.
Replacing predicted object geometry with GT 3D boxes yields the largest gain among the separate human and object substitutions.
Recall matters because an object absent from HSG cannot be queried.
Further analysis appears in Suppl.

Combining GT human and object geometry (A6) reaches 72.9\% accuracy, a gain of 44.7 percentage points over HSG.
This exceeds the combined gains from replacing human geometry (A3: 13.3 points) and object geometry (A5: 20.2 points), highlighting their complementary roles in body--scene reasoning.
Remaining errors include incorrect tool use and grounding a description to the wrong object.
A7 additionally links objects directly by ID, removing description-based identification and raising accuracy to 92.6\%.
Auditing A7's 74 failed cases reveals inconsistencies in output formats alongside errors in tool use and geometric interpretation.

The ablations motivate improvements in both perception and object grounding, along with reliable tool use.

\subsection{Dataset size}
\label{sec:experiments-dataset-size}

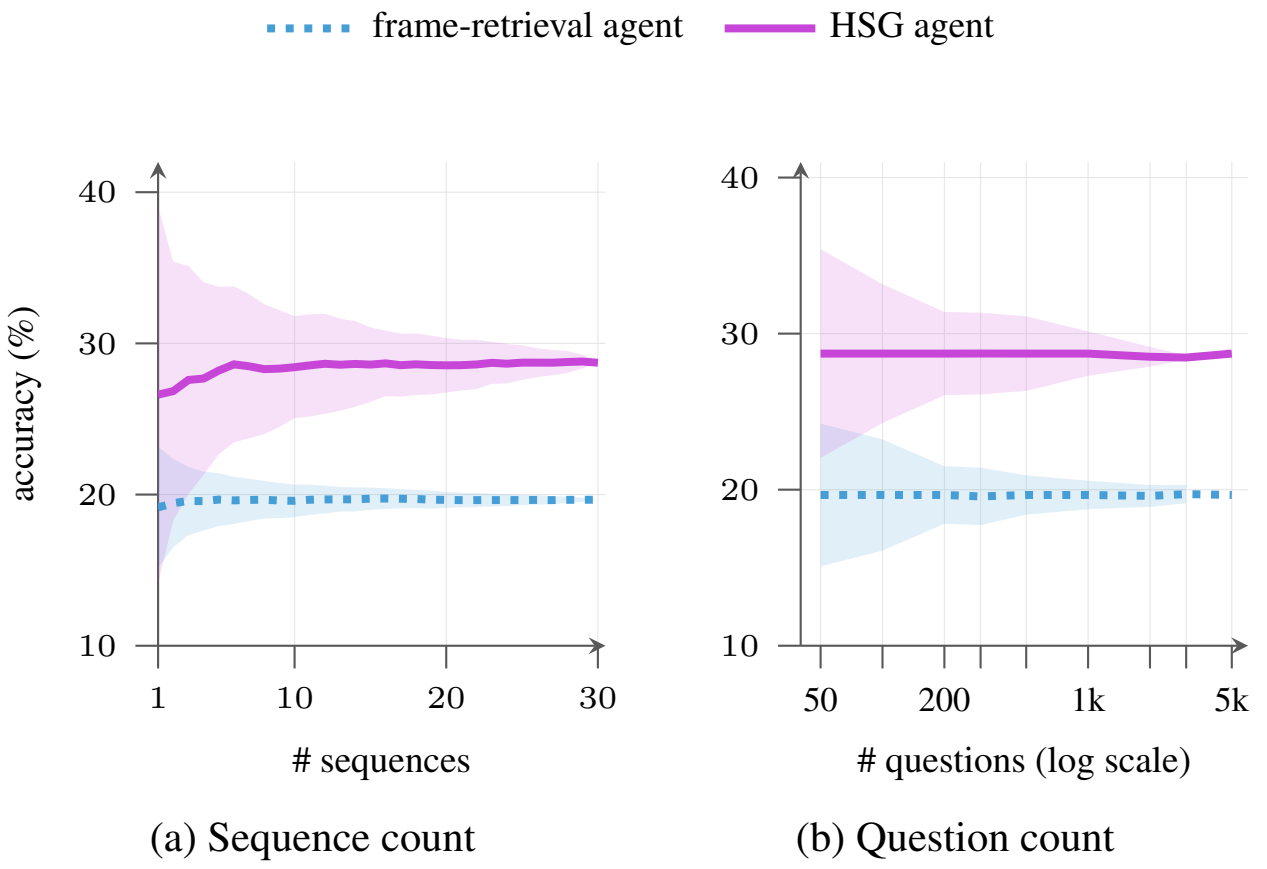
\begin{figure}[t]
\centering
\pgfplotslegendfromname{scalingSharedLegend}\par\vspace{3pt}
\begin{subfigure}[t]{0.49\linewidth}
  \centering
  \begin{tikzpicture}[baseline=(current bounding box.north)]
\begin{axis}[
  name=resultplot, scale only axis,
  width=\dimexpr\linewidth-32pt\relax, height=3.2cm,
  axis lines=left, axis line style={black!65,thin},
  tick align=outside, tick style={black!65,thin},
  tick label style={font=\fontsize{6.5}{7.5}\selectfont},
  label style={font=\fontsize{7}{8}\selectfont},
  scaled ticks=false,
  grid=major, grid style={black!10,line width=0.2pt},
  legend to name=scalingSharedLegend,
  legend columns=2,
  legend style={draw=none,font=\fontsize{7}{8}\selectfont,
    /tikz/every even column/.append style={column sep=5pt}},
  clip=true,
  xlabel style={at={(axis description cs:0.5,-0.17)},anchor=north},
  xmin=1,xmax=30.5,ymin=10,ymax=42,
  xtick={1,10,20,30},ytick={10,20,30,40},
  xlabel={\# sequences},ylabel={accuracy (\%)},
]
\addplot[draw=none,fill=HSGcolorBlue,fill opacity=0.16,forget plot] coordinates {(1.0,23.163247544425932) (2.0,22.349184758706794) (3.0,21.835884890991164) (4.0,21.515056016825202) (5.0,21.418009301402606) (6.0,21.17578343707408) (7.0,21.045357724837455) (8.0,20.903773199574527) (9.0,20.76783007164115) (10.0,20.665948722402508) (11.0,20.661250293863404) (12.0,20.595588986200152) (13.0,20.499449355742655) (14.0,20.478194520493126) (15.0,20.460742067002787) (16.0,20.42320615711571) (17.0,20.35926432954547) (18.0,20.318785489658612) (19.0,20.262835898994382) (20.0,20.1757609049683) (21.0,20.11544425377543) (22.0,20.104785821350337) (23.0,20.060237587549885) (24.0,20.01958790448267) (25.0,19.9737581112147) (26.0,19.956659636317625) (27.0,19.891217017303635) (28.0,19.86537258777846) (29.0,19.791430090583866) (30.0,19.66) (30.0,19.66) (29.0,19.51793762778388) (28.0,19.43687715766071) (27.0,19.37362547049523) (26.0,19.336866816176695) (25.0,19.2980219582194) (24.0,19.250622702845952) (23.0,19.212163093923003) (22.0,19.163659320219853) (21.0,19.149577660012177) (20.0,19.119122873541997) (19.0,19.060420002954253) (18.0,19.097423630839376) (17.0,19.08585934186222) (16.0,19.051857211278918) (15.0,18.99152879152977) (14.0,18.888062253081117) (13.0,18.872136864640623) (12.0,18.75721906450234) (11.0,18.655339320105178) (10.0,18.505680925783114) (9.0,18.44448479687071) (8.0,18.41427681204006) (7.0,18.246575652630195) (6.0,18.055659818664132) (5.0,17.916892381641134) (4.0,17.62007249379683) (3.0,17.313284714651115) (2.0,16.51673043142743) (1.0,15.136009363445073)} \closedcycle;
\addplot[draw=none,fill=HSGcolorMagenta,fill opacity=0.16,forget plot] coordinates {(1.0,39.078899396771206) (2.0,35.40253688036838) (3.0,35.12646025367393) (4.0,34.0459259785455) (5.0,33.743635144753775) (6.0,33.77301685142389) (7.0,33.254124716118106) (8.0,32.5921637847867) (9.0,32.1932645952907) (10.0,31.799211560637215) (11.0,31.92749462102365) (12.0,31.960393394680022) (13.0,31.63401012063689) (14.0,31.475469339251745) (15.0,31.06108730009218) (16.0,30.84510545484971) (17.0,30.640182443509925) (18.0,30.662205255608452) (19.0,30.50887781971476) (20.0,30.355460489558688) (21.0,30.23334081755773) (22.0,30.237270187627313) (23.0,30.108829307509595) (24.0,29.964293561058327) (25.0,29.87392223999184) (26.0,29.679070662787627) (27.0,29.56358579685693) (28.0,29.491654635360494) (29.0,29.24615651030335) (30.0,28.72) (30.0,28.72) (29.0,28.35008274640655) (28.0,28.047154630948437) (27.0,27.88000939179194) (26.0,27.772647070694315) (25.0,27.57899583379324) (24.0,27.35114136968121) (23.0,27.31847344159941) (22.0,26.977247453417068) (21.0,26.882187460013878) (20.0,26.74336007738811) (19.0,26.623783646544116) (18.0,26.569658813535636) (17.0,26.4766847613685) (16.0,26.510277467813204) (15.0,26.133709912882136) (14.0,25.806987029755973) (13.0,25.54046283686122) (12.0,25.342720837560474) (11.0,25.16490745629132) (10.0,25.04944350892087) (9.0,24.468511470013766) (8.0,24.000971839482368) (7.0,23.71823896486724) (6.0,23.456168758702553) (5.0,22.656404439639118) (4.0,21.302928582872436) (3.0,20.03658199483241) (2.0,18.28096261364262) (1.0,14.139771694780627)} \closedcycle;
\addplot[color=HSGcolorBlue,dotted,mark=none,line width=1.5pt,mark size=0.8pt] coordinates {(1,19.149628453935502) (2,19.432957595067112) (3,19.57458480282114) (4,19.567564255311016) (5,19.66745084152187) (6,19.615721627869107) (7,19.645966688733825) (8,19.659025005807294) (9,19.60615743425593) (10,19.58581482409281) (11,19.65829480698429) (12,19.676404025351246) (13,19.68579311019164) (14,19.68312838678712) (15,19.72613542926628) (16,19.737531684197315) (17,19.722561835703846) (18,19.708104560248994) (19,19.661627950974317) (20,19.64744188925515) (21,19.632510956893803) (22,19.634222570785095) (23,19.636200340736444) (24,19.63510530366431) (25,19.63589003471705) (26,19.64676322624716) (27,19.632421243899433) (28,19.651124872719585) (29,19.654683859183873) (30,19.66)};
\addlegendentry{frame-retrieval agent}
\addplot[color=HSGcolorMagenta,solid,mark=none,line width=1.5pt,mark size=0.8pt] coordinates {(1,26.609335545775917) (2,26.8417497470055) (3,27.58152112425317) (4,27.674427280708965) (5,28.200019792196446) (6,28.61459280506322) (7,28.486181840492673) (8,28.296567812134533) (9,28.330888032652233) (10,28.424327534779042) (11,28.546201038657486) (12,28.651557116120248) (13,28.587236478749055) (14,28.64122818450386) (15,28.597398606487157) (16,28.677691461331456) (17,28.558433602439212) (18,28.615932034572044) (19,28.566330733129437) (20,28.5494102834734) (21,28.557764138785803) (22,28.60725882052219) (23,28.7136513745545) (24,28.657717465369767) (25,28.72645903689254) (26,28.72585886674097) (27,28.721797594324435) (28,28.769404633154466) (29,28.79811962835495) (30,28.72)};
\addlegendentry{HSG agent}
\end{axis}
\pgfresetboundingbox
\path[use as bounding box]
  ([xshift=-29pt,yshift=-28pt]resultplot.south west) rectangle
  ([xshift=3pt,yshift=3pt]resultplot.north east);
\end{tikzpicture}
  \caption{Sequence count}
  \label{fig:dataset-scaling-sequences}
\end{subfigure}\hfill
\begin{subfigure}[t]{0.49\linewidth}
  \centering
  \begin{tikzpicture}[baseline=(current bounding box.north)]
\begin{axis}[
  name=resultplot, scale only axis,
  width=\dimexpr\linewidth-32pt\relax, height=3.2cm,
  axis lines=left, axis line style={black!65,thin},
  tick align=outside, tick style={black!65,thin},
  tick label style={font=\fontsize{6.5}{7.5}\selectfont},
  label style={font=\fontsize{7}{8}\selectfont},
  scaled ticks=false,
  grid=major, grid style={black!10,line width=0.2pt},
  clip=true,
  xlabel style={at={(axis description cs:0.5,-0.17)},anchor=north},
  xmode=log,xmin=40,xmax=6000,ymin=10,ymax=41,
  xtick={50,100,200,300,500,1000,2000,3000,5000},
  xticklabels={50,,200,,,1k,,,5k},
  ytick={10,20,30,40},
  xlabel={\# questions (log scale)},
]
\addplot[draw=none,fill=HSGcolorBlue,fill opacity=0.16,forget plot] coordinates {(50.0,24.235340137491132) (100.0,23.226339230948746) (200.0,21.50684415512878) (300.0,21.404855112830578) (500.0,20.92156868840169) (1000.0,20.575423399307663) (2000.0,20.3) (3000.0,20.305922317655458) (3000.0,19.12741101567788) (2000.0,18.900000000000002) (1000.0,18.744576600692337) (500.0,18.398431311598312) (300.0,17.73239978913021) (200.0,17.813155844871222) (100.0,16.093660769051255) (50.0,15.084659862508868)} \closedcycle;
\addplot[draw=none,fill=HSGcolorMagenta,fill opacity=0.16,forget plot] coordinates {(50.0,35.407965975458374) (100.0,33.16944390013046) (200.0,31.389581740023456) (300.0,31.342834307210637) (500.0,31.11109458895572) (1000.0,30.145482374496435) (2000.0,29.149780663774084) (3000.0,28.608088022903978) (3000.0,28.32524531042936) (2000.0,27.883552669559247) (1000.0,27.294517625503563) (500.0,26.32890541104428) (300.0,26.108146084946227) (200.0,26.050418259976542) (100.0,24.270556099869538) (50.0,22.032034024541623)} \closedcycle;
\addplot[color=HSGcolorBlue,dotted,mark=none,line width=1.5pt,mark size=0.8pt] coordinates {(50,19.66) (100,19.66) (200,19.66) (300,19.568627450980394) (500,19.66) (1000,19.66) (2000,19.6) (3000,19.71666666666667) (5000,19.66)};
\addplot[color=HSGcolorMagenta,solid,mark=none,line width=1.5pt,mark size=0.8pt] coordinates {(50,28.72) (100,28.72) (200,28.72) (300,28.725490196078432) (500,28.72) (1000,28.72) (2000,28.516666666666666) (3000,28.46666666666667) (5000,28.72)};
\end{axis}
\pgfresetboundingbox
\path[use as bounding box]
  ([xshift=-29pt,yshift=-28pt]resultplot.south west) rectangle
  ([xshift=3pt,yshift=3pt]resultplot.north east);
\end{tikzpicture}
  \caption{Question count}
  \label{fig:dataset-scaling-questions}
\end{subfigure}
\caption{
\textbf{Evaluation stability under subsampling.}
Mean accuracy $\pm 1$ standard deviation.
(a) One hundred random sequence orders.
(b) Question subsets retaining all 30 sequences.
Sequence diversity matters more than question count for stable comparisons.
}
\label{fig:dataset-scaling}
\end{figure}

We resample Human-Scene QA 5K to measure how results vary with benchmark composition.
\cref{fig:dataset-scaling-questions} subsamples the 5,000 questions while retaining all 30 sequences.
The 1,000-question subsets consistently preserve HSG's advantage over frame retrieval, while smaller subsets yield more variable accuracy estimates.

\cref{fig:dataset-scaling-sequences} reports mean accuracy and standard deviation as sequences are added in 100 random orders.
The curves span from one random sequence (left) to all 30 (right), where variation across sequence orders is zero because every order includes the same full dataset.

Evaluation on a single sequence can reverse the method ranking; the standard-deviation bands separate at about five sequences.
These results highlight the importance of sequence diversity because recordings and capture conditions vary substantially.
Further composition analysis appears in the supplementary material.

\subsection{Compression}
\label{sec:experiments-compression}

\begin{figure}[t]
\centering
\pgfplotslegendfromname{compressionSharedLegend}\par\vspace{3pt}
\begin{subfigure}[t]{0.49\linewidth}
  \centering
  \begin{tikzpicture}[baseline=(current bounding box.north)]
\begin{axis}[
  name=resultplot, scale only axis,
  width=\dimexpr\linewidth-32pt\relax, height=3.2cm,
  axis lines=left, axis line style={black!65,thin},
  tick align=outside, tick style={black!65,thin},
  tick label style={font=\fontsize{6.5}{7.5}\selectfont},
  label style={font=\fontsize{7}{8}\selectfont},
  scaled ticks=false,
  grid=major, grid style={black!10,line width=0.2pt},
  legend to name=compressionSharedLegend,
  legend columns=3,
  legend style={draw=none,font=\fontsize{7}{8}\selectfont,
    /tikz/every even column/.append style={column sep=5pt}},
  clip=true,
  xlabel style={at={(axis description cs:0.5,-0.17)},anchor=north},
  xmin=0,xmax=15.7,ymin=0,ymax=84,
  xtick={1,3,5,10,15},ytick={0,20,40,60,80},
  xlabel={sequence length [min]},ylabel={HSG size [MB]},
]
\addplot[draw=none,fill=HSGcolorBlue,fill opacity=0.11,forget plot] coordinates {(1.0,5.419205) (2.0,10.536951) (3.0,15.5998395) (5.0,25.6958995) (8.0,40.893124) (10.0,50.7479635) (15.0,77.95380899999999) (15.0,43.712513) (10.0,29.517647) (8.0,23.8405265) (5.0,14.7879165) (3.0,8.86995) (2.0,5.990600499999999) (1.0,3.1911785)} \closedcycle;
\addplot[draw=none,fill=HSGcolorMagenta,fill opacity=0.11,forget plot] coordinates {(1.0,1.6053) (2.0,2.65341) (3.0,3.7379645) (5.0,5.892154499999999) (8.0,9.2859415) (10.0,11.5346005) (15.0,17.078034) (15.0,15.163425) (10.0,10.139719999999999) (8.0,8.229994) (5.0,5.2815445) (3.0,3.264627) (2.0,2.261989) (1.0,1.2258845)} \closedcycle;
\addplot[draw=none,fill=HSGcolorGreen,fill opacity=0.11,forget plot] coordinates {(1.0,1.1975305) (2.0,1.8591484999999999) (3.0,2.6015004999999998) (5.0,4.072280999999999) (8.0,6.439458999999999) (10.0,7.7348665) (15.0,11.077675) (15.0,9.262457999999999) (10.0,6.218895) (8.0,5.0246175) (5.0,3.2658639999999997) (3.0,2.132723) (2.0,1.4932025) (1.0,0.878477)} \closedcycle;
\addplot[color=HSGcolorBlue,line width=1.5pt,mark=*,mark size=1.05pt,mark options={draw=white,line width=0.2pt}] coordinates {(1.0,4.2219549999999995) (2.0,8.28027) (3.0,12.272862) (5.0,19.94078) (8.0,31.335293) (10.0,39.018056) (15.0,58.020362)};
\addlegendentry{naive}
\addplot[color=HSGcolorMagenta,line width=1.5pt,mark=*,mark size=1.05pt,mark options={draw=white,line width=0.2pt}] coordinates {(1.0,1.368857) (2.0,2.4042209999999997) (3.0,3.4057009999999996) (5.0,5.451347) (8.0,8.454074) (10.0,10.499274999999999) (15.0,15.606662)};
\addlegendentry{sparse links}
\addplot[color=HSGcolorGreen,line width=1.5pt,mark=*,mark size=1.05pt,mark options={draw=white,line width=0.2pt}] coordinates {(1.0,1.005703) (2.0,1.654838) (3.0,2.243985) (5.0,3.497258) (8.0,5.395429) (10.0,6.664499999999999) (15.0,9.915822)};
\addlegendentry{quantization + thresholding}
\end{axis}
\pgfresetboundingbox
\path[use as bounding box]
  ([xshift=-29pt,yshift=-28pt]resultplot.south west) rectangle
  ([xshift=3pt,yshift=3pt]resultplot.north east);
\end{tikzpicture}
  \caption{Duration scaling}
  \label{fig:compression-scaling-duration}
\end{subfigure}\hfill
\begin{subfigure}[t]{0.49\linewidth}
  \centering
  \begin{tikzpicture}[baseline=(current bounding box.north)]
\begin{axis}[
  name=resultplot, scale only axis,
  width=\dimexpr\linewidth-32pt\relax, height=3.2cm,
  axis lines=left, axis line style={black!65,thin},
  tick align=outside, tick style={black!65,thin},
  tick label style={font=\fontsize{6.5}{7.5}\selectfont},
  label style={font=\fontsize{7}{8}\selectfont},
  scaled ticks=false,
  grid=major, grid style={black!10,line width=0.2pt},
  clip=true,
  xlabel style={at={(axis description cs:0.5,-0.17)},anchor=north},
  xmode=log,log basis x=2,xmin=5.5,xmax=300,ymin=0,ymax=119,
  xtick={7,14,28,56,114,227},xticklabels={7,,28,,114,227},
  ytick={0,25,50,75,100},
  xlabel={\# objects (log scale)},
]
\addplot[draw=none,fill=HSGcolorBlue,fill opacity=0.11,forget plot] coordinates {(7,24.820081) (14,27.346465) (28,32.409228999999996) (56,42.574740999999996) (114,63.801465) (227,105.81396099999999) (227,105.81396099999999) (114,63.801465) (56,42.574740999999996) (28,32.409228999999996) (14,27.346465) (7,24.820081)} \closedcycle;
\addplot[draw=none,fill=HSGcolorMagenta,fill opacity=0.11,forget plot] coordinates {(7,10.880583999999999) (14,11.094964) (28,11.324848999999999) (56,11.586527) (114,11.670485) (227,11.977767) (227,11.977767) (114,11.288022) (56,11.432039999999999) (28,11.198857) (14,10.937833999999999) (7,10.875171)} \closedcycle;
\addplot[draw=none,fill=HSGcolorGreen,fill opacity=0.11,forget plot] coordinates {(7,7.32895) (14,7.358435) (28,7.408123) (56,7.490742999999999) (114,7.6887099999999995) (227,8.386877) (227,8.386877) (114,7.658802) (56,7.479483999999999) (28,7.393758) (14,7.348072999999999) (7,7.321809)} \closedcycle;
\addplot[only marks,mark=o,mark size=1.25pt,line width=0.45pt,color=HSGcolorBlue,forget plot] coordinates {(25,27.946557) (22,26.290250999999998) (34,30.58267) (12,26.981652) (73,46.334641999999995) (7,22.71447) (43,38.378629) (77,51.841018999999996) (78,49.654908) (88,52.058403999999996) (9,22.280389) (227,105.81396099999999) (134,69.893734) (135,72.304941) (66,43.802664) (112,64.032112) (18,29.299258) (17,27.064252999999997) (53,40.075606) (61,47.944106) (38,33.748644) (117,64.30657099999999) (29,29.787924) (51,39.018056) (46,42.764511) (29,29.736036) (47,35.414088)};
\addplot[only marks,mark=o,mark size=1.25pt,line width=0.45pt,color=HSGcolorMagenta,forget plot] coordinates {(25,10.056932) (22,10.38861) (34,9.737744) (12,10.750422) (73,10.499274999999999) (7,9.987237) (43,11.1786) (77,11.581183999999999) (78,10.424821999999999) (88,11.277299) (9,9.949752) (227,11.977767) (134,11.639453999999999) (135,12.139643999999999) (66,10.209358) (112,11.808866) (18,10.495341999999999) (17,10.309294999999999) (53,10.511075) (61,12.089272) (38,10.481421) (117,11.964378) (29,9.967241999999999) (51,10.574907999999999) (46,11.488017) (29,10.070082) (47,9.301428999999999)};
\addplot[only marks,mark=o,mark size=1.25pt,line width=0.45pt,color=HSGcolorGreen,forget plot] coordinates {(25,5.733569999999999) (22,6.0328539999999995) (34,5.899687) (12,6.3869039999999995) (73,6.664499999999999) (7,6.549468999999999) (43,7.246949) (77,7.904051) (78,6.761724) (88,7.0331529999999995) (9,6.1459079999999995) (227,8.386877) (134,7.6392929999999994) (135,8.723938) (66,6.431039999999999) (112,8.057687999999999) (18,7.0977879999999995) (17,6.5281329999999995) (53,6.752553) (61,8.573134) (38,6.291881999999999) (117,7.830439999999999) (29,5.824579) (51,6.468571) (46,8.113019) (29,5.744808) (47,5.152391)};
\addplot[color=HSGcolorBlue,line width=1.5pt,mark=*,mark size=1.05pt,mark options={draw=white,line width=0.2pt}] coordinates {(7,24.820081) (14,27.346465) (28,32.409228999999996) (56,42.574740999999996) (114,63.801465) (227,105.81396099999999)};
\addplot[color=HSGcolorMagenta,line width=1.5pt,mark=*,mark size=1.05pt,mark options={draw=white,line width=0.2pt}] coordinates {(7,10.8777498) (14,11.044656999999999) (28,11.256824) (56,11.4953994) (114,11.4994014) (227,11.977767)};
\addplot[color=HSGcolorGreen,line width=1.5pt,mark=*,mark size=1.05pt,mark options={draw=white,line width=0.2pt}] coordinates {(7,7.326486599999999) (14,7.352772) (28,7.398757799999999) (56,7.485907) (114,7.6770772) (227,8.386877)};
\end{axis}
\pgfresetboundingbox
\path[use as bounding box]
  ([xshift=-29pt,yshift=-28pt]resultplot.south west) rectangle
  ([xshift=3pt,yshift=3pt]resultplot.north east);
\end{tikzpicture}
  \caption{Object scaling}
  \label{fig:compression-scaling-objects}
\end{subfigure}
\caption{
\textbf{HSG storage scaling.}
(a) Median and interquartile range across 30 sequences.
(b) Mean over random object subsets of a 10-minute sequence.
Sparse HSG grows slowly with object count; compression cuts 15-minute storage 5.9-fold.
}
\label{fig:compression-scaling}
\end{figure}
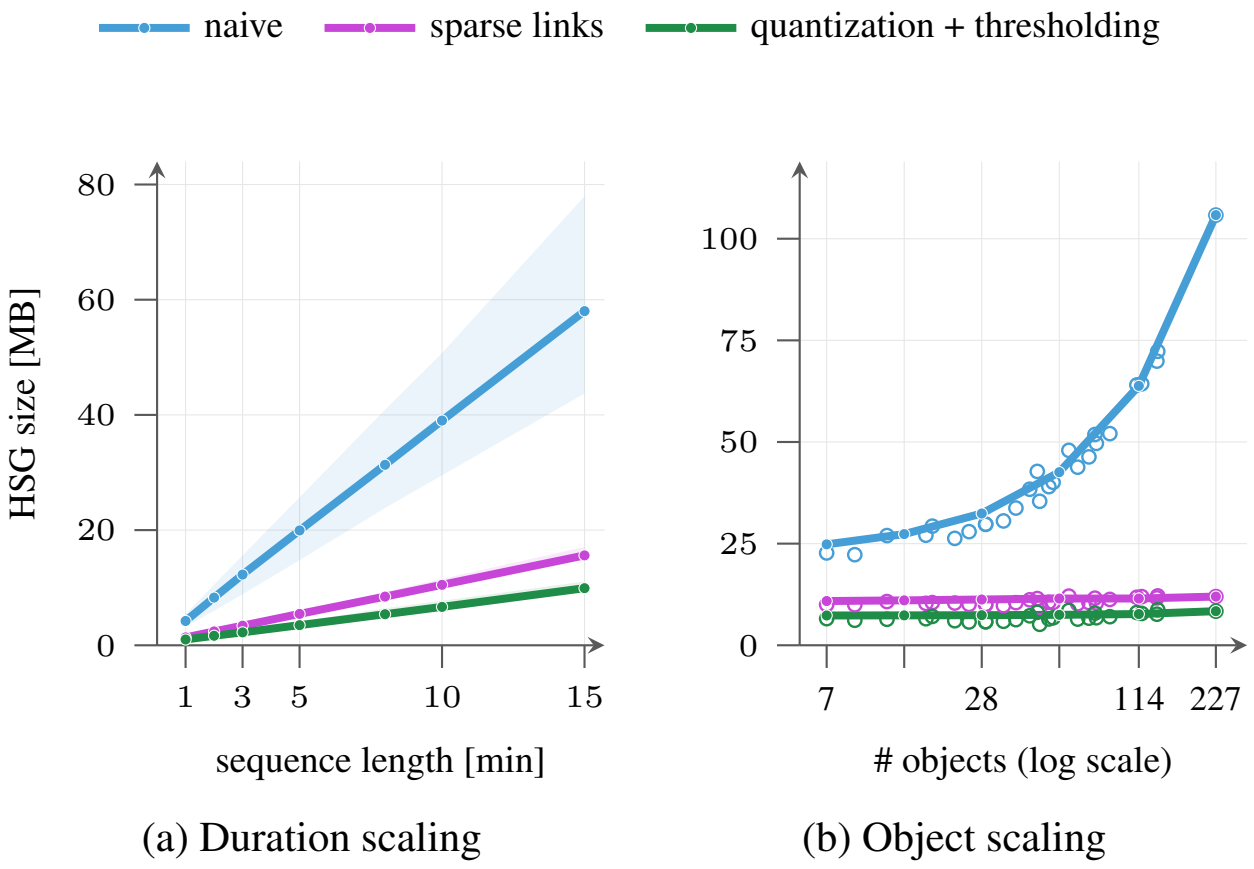

\begin{table}[t]
\centering
\small
\setlength{\tabcolsep}{4pt}
\begin{tabularx}{\linewidth}{@{}Xrrr@{}}
Compression &  {Accuracy (\%)} & p50 time & p90 time \\
\midrule
Naive & 28.4 & 1.1 ms & 3.8 ms \\
\rowcolor{HSGcolorTableHighlight}
Sparse links & 28.2 & 1.1 ms & 28.3 ms \\
Quantization + threshold. & 27.1 & 1.1 ms & 36.2 ms \\
\end{tabularx}
\caption{
\textbf{HSG compression: accuracy and tool latency} on Human-Scene QA 1K.
Median/90th-percentile tool time.
Sparse links cost 0.2 percentage points; quantization and thresholding cost another 1.1.
Median latency stays while p90 rises 9.5-fold.
}
\label{tab:experiments-compression}
\end{table}

\cref{fig:compression-scaling} measures HSG storage against sequence duration and object count.
Dense connectivity is costly in scenes with hundreds of objects.
At 15 minutes, compression reduces median storage by a factor of $5.9$ (58.0\,MB~$\rightarrow$~9.9\,MB).

Sparse links reduce accuracy from 28.4\% to 28.2\%; quantization and thresholding reduce it to 27.1\% (\cref{tab:experiments-compression}).
Compression adds decoding overhead.
Median tool latency remains at 1.1\,ms, while the 90th percentile increases from 3.8\,ms to 36.2\,ms.

\subsection{Inference cost}
\label{sec:experiments-usd-cost}

We estimate answering costs from token consumption and public prices for proprietary models and estimated hosting rates for open-source models (\cref{tab:experiments-main,tab:experiments-1k-models}).
Estimates cover question answering and exclude HSG construction.

Stable comparisons require diverse sequences and sufficiently many questions (\cref{sec:experiments-dataset-size}), but even 1,000 questions can cost hundreds of dollars with large models such as GPT Sol or GPT Astra, limiting research access.
Reporting approximate evaluation costs helps researchers assess the resources required for agentic experiments.

\section{Conclusion}
\label{sec:conclusion}

We present Human-Scene Graph, a persistent geometric memory that enables frozen VLMs to reason about articulated people in a 3D scene.
Compared with frame retrieval, HSG raises accuracy from 20.2\% to 30.0\% for GPT-5.6 Luna on Human-Scene QA 5K and from 12.6\% to 32.8\% for Gemini 3.8 Flash on Human-Scene QA 1K.
In other experiments, HSG substantially improves every VLM in our comparisons without fine-tuning or adaptation.

The proposed Human-Scene QA 5K benchmark fills a gap in evaluating human–scene reasoning by providing geometry-derived answers and deterministic scoring.

\vspace{0.5em}
\noindent
The key findings are:
\begin{enumerate}[leftmargin=*,noitemsep,topsep=2pt]
  \item \textbf{HSG improves overall and answered-question accuracy} for every paired VLM and reduces variation in overall accuracy across these models, even though perception remains a major bottleneck.

  \item \textbf{Sequence diversity matters for evaluation.}
  Our resampling experiments show that method rankings can reverse on individual recordings.
  Smaller evaluation subsets should retain broad sequence coverage.

  \item \textbf{Model rankings depend on tool use.}
  Gemini 3.8 Flash leads the HSG comparison but trails GPT-5.6 Luna with frame retrieval.
  Which model performs best therefore depends on its ability to use tools for the task.

  \item \textbf{Evaluate when to abstain.}
  Without unanswerable questions, guessing can improve accuracy because abstention always counts as an error.
  Report abstention and answered-question accuracy alongside overall accuracy.
  Adding unanswerable questions would also test whether models abstain appropriately.

  \item \textbf{Perception} tools can offer a better cost--accuracy trade-off than scaling model size.
  Smaller models with HSG can outperform larger frame-retrieval agents at lower answering cost.
  Evaluating large models at scale can be prohibitively expensive, limiting research access, so even approximate USD costs should be reported.
\end{enumerate}

\paragraph{Limitations.}
Our evaluation targets controlled metric QA on paired-view recordings.
Object bounding boxes limit surface detail; meshes could better capture the surfaces involved in human--scene contact.
Ambiguous object descriptions affect both HSG performance and question generation, making precise grounding important for the representation and benchmark alike.

\paragraph{LLM Usage Statement.}
Copilot, Codex, and Claude assisted with coding, text editing, and figure iteration.
Humans designed the experiments, conducted evaluations, and interpreted results.
All authors reviewed the paper.

{
    \small
    \bibliographystyle{ieeenat_fullname}
    \bibliography{references}
}

\ifdefined\standaloneSupplement\else\clearpage\fi
\makeatletter
\ifdefined\linenumbers
  \ifx\c@linenumber\c@pagewiselinenumber
    \edef\suppNextLine{\number\numexpr\c@linenumber+1\relax}%
  \else
    \edef\suppNextLine{\the\c@linenumber}%
  \fi
  \runninglinenumbers[\suppNextLine]
  \renewcommand{\makeLineNumberRunning}{%
    \protected@write\@auxout{}{%
      \string\expandafter\string\xdef\string\csname\space
      suppLC\the\c@linenumber\string\endcsname{\string\@LN@column}}%
    \ifcsname suppLC\the\c@linenumber\endcsname
      \ifodd\csname suppLC\the\c@linenumber\endcsname\relax
        \makeLineNumberLeft\else\makeLineNumberRight\fi
    \else
      \if@firstcolumn\makeLineNumberLeft\else\makeLineNumberRight\fi
    \fi}
\else
  \newenvironment{nolinenumbers}{}{}
\fi
\makeatother
\appendix
\setcounter{section}{0}
\setcounter{table}{0}
\setcounter{figure}{0}
\setcounter{equation}{0}
\renewcommand{\thetable}{S\arabic{table}}
\renewcommand{\thefigure}{S\arabic{figure}}
\renewcommand{\theequation}{S\arabic{equation}}
\renewcommand{\theHsection}{supp.\Alph{section}}
\renewcommand{\theHsubsection}{supp.\Alph{section}.\arabic{subsection}}
\renewcommand{\theHtable}{supp.\arabic{table}}
\renewcommand{\theHfigure}{supp.\arabic{figure}}
\renewcommand{\theHequation}{supp.\arabic{equation}}
\newcommand{\suppTableSetup}{%
  \centering
  \normalfont
  \fontsize{8.5}{10}\selectfont
  \setlength{\tabcolsep}{4pt}%
  \renewcommand{\arraystretch}{1.18}}
\newcommand{\suppSchemaSetup}{%
  \centering
  \normalfont
  \fontsize{8.3}{10}\selectfont
  \setlength{\tabcolsep}{8pt}%
  \renewcommand{\arraystretch}{1.20}}
\colorlet{suppObjectRow}{HSGcolorPastelBlue!40}
\colorlet{suppHumanRow}{HSGcolorPastelMagenta!50}
\colorlet{suppBothBase}{HSGcolorPastelBlue!50!HSGcolorPastelMagenta}
\colorlet{suppBothRow}{HSGcolorOrange!15}

\raggedbottom
\edef\suppColWidth{\the\columnwidth}
\newcommand{\suppPlaceFloats}[1]{%
  \begingroup
  \renewenvironment{figure}[1][]{\par\centering\captionsetup{type=figure}}{\par}%
  \renewenvironment{figure*}[1][]{\par\centering\captionsetup{type=figure}}{\par}%
  \renewenvironment{table}[1][]{\par\centering\captionsetup{type=table}}{\par}%
  \renewenvironment{table*}[1][]{\par\centering\captionsetup{type=table}}{\par}%
  #1\par
  \endgroup}
\newcommand{\suppTextPair}[2]{%
  \noindent\begin{minipage}[t]{\suppColWidth}\ifdefined\linenumbers\leftlinenumbers*\internallinenumbers\fi#1\end{minipage}\hfill
  \begin{minipage}[t]{\suppColWidth}\ifdefined\linenumbers\rightlinenumbers*\internallinenumbers\fi#2\end{minipage}\par}
\newsavebox{\suppPageMeasure}
\newcommand{\suppFixedPage}[2]{%
  \begin{lrbox}{\suppPageMeasure}\begin{minipage}{\textwidth}%
    \suppPlaceFloats{#2}%
  \end{minipage}\end{lrbox}%
  \typeout{SUPP LAYOUT #1 height=\the\dimexpr\ht\suppPageMeasure+\dp\suppPageMeasure\relax; limit=\the\textheight}%
  \begingroup\nolinenumbers\noindent\usebox{\suppPageMeasure}\par\endgroup}
\newcommand{\suppFloatGroup}[1]{%
  \begin{figure*}[p]%
  \begin{lrbox}{\suppPageMeasure}\begin{minipage}{\textwidth}%
    \suppPlaceFloats{#1}%
  \end{minipage}\end{lrbox}%
  \typeout{SUPP FLOAT GROUP height=\the\dimexpr\ht\suppPageMeasure+\dp\suppPageMeasure\relax; limit=\the\textheight}%
  \usebox{\suppPageMeasure}%
  \end{figure*}}
\renewcommand{\floatpagefraction}{0.6}
\renewcommand{\dblfloatpagefraction}{0.6}
\setlength{\floatsep}{10pt plus 2pt minus 2pt}
\setlength{\dblfloatsep}{10pt plus 2pt minus 2pt}
\setlength{\textfloatsep}{12pt plus 2pt minus 2pt}
\setlength{\dbltextfloatsep}{12pt plus 2pt minus 2pt}
\onecolumn
\suppFixedPage{opening}{%
\suppTextPair{%
\section*{Supplementary Material}

This supplement covers the following topics:
\begin{itemize}
    \item \textbf{\hyperref[sec:supp-qa]{Benchmark details (\labelcref*{sec:supp-qa})}}: construction, the \hyperref[sec:supp-definitions]{complete schema catalog}, \hyperref[sec:supp-scoring]{scoring}, and \hyperref[sec:supp-quality-review]{quality review}.
    \item \textbf{\hyperref[sec:supp-perception]{Perception pipeline (\labelcref*{sec:supp-perception})}}: \hyperref[sec:supp-object-detection]{3D object detection} and \hyperref[sec:supp-human-pose]{human pose estimation}.
    \item \textbf{\hyperref[sec:supp-hsg]{HSG details (\labelcref*{sec:supp-hsg})}}: \hyperref[sec:supp-virtual-humans]{virtual humans}, \hyperref[sec:supp-tools]{tools and the agentic interface}, and \hyperref[sec:supp-compression]{compression}.
    \item \textbf{\hyperref[sec:supp-evaluation]{Detailed evaluations (\labelcref*{sec:supp-evaluation})}}: \hyperref[sec:supp-schema-results]{per-schema} and \hyperref[sec:supp-sequence-results]{per-sequence results}, \hyperref[sec:supp-scaling]{scaling}, \hyperref[sec:supp-tolerance-sensitivity]{tolerance sensitivity}, and \hyperref[sec:supp-qualitative]{agentic workflow examples}.
    \item \textbf{\hyperref[sec:supp-question-examples]{Question examples (\labelcref*{sec:supp-question-examples})}}: examples from the released benchmark.
\end{itemize}

\section{Benchmark Details}
\label{sec:supp-qa}

Human-Scene QA 5K contains 5,000 questions from 30 NymeriaPlus~\cite{nymeriaplus} sequences.
We select reference entities, describe their appearance, and instantiate geometrically supported questions from 24 schemas.
Human-Scene QA 1K is a fixed subset of these questions and retains all 30 sequences.

\subsection{Reference Data and Object Selection}
\label{sec:supp-reference-data}

NymeriaPlus provides calibrated recordings, SLAM trajectories and points, static object annotations, and instrumented participant motion.
Reference articulated state comes from participant SMPL~\cite{smpl} motion.
Most objects have bounding boxes rather than reliable meshes, so object measurements use box geometry.
Human--object distances use the represented articulated body.

All objects in NymeriaPlus are static.
Human motion changes body--object relations, but the benchmark does not cover moving objects.
HSG would support moving objects like moving people, but the GT does not provide geometry to generate questions about them.

}{%
Question references must be visible, well defined, and distinguishable.
Some annotated objects are never usefully observed in the recordings.
Structural elements can also have ambiguous boundaries.
Selection trades some object coverage for reliable identification and measurement.
We filter objects in three stages: F1, F2, and final eligibility.

F1 excludes floors, walls, and pillars.
An object must have at least 300 unique qualifying timestamps in one camera.
At each timestamp, annotated visibility must be positive and the camera must be less than 3 m from the object centre.
We remove 10 s from each end of that camera's interval before applying the gate.
Observations from different cameras are not added together to reach 300.
F1 retains 1,772 of the 4,047 annotated objects.

All objects passing F1 receive a non-comparative VLM description.

F2 requires a nonempty identifying description and a specific fine class.
Generic or unidentifiable descriptions are rejected.
We also reject every object whose normalized description duplicates another in the sequence.
This leaves 1,683 objects with usable, unique references.
Description generation is detailed in \cref{sec:supp-object-descriptions}.

F2 objects are re-described comparatively.

Final eligibility requires a maximum within-sequence cosine similarity of at most 0.85 between comparative identifying descriptions.
Source-class and description-class cosine similarity must be at least 0.50.
Both tests use the OWLv2~\cite{minderer2023scaling} CLIP~\cite{clip} text encoder.
We exclude the source class ``Anything'' because class agreement cannot be checked, losing some otherwise interesting objects.
The resulting 344 eligible objects can bind questions; excluded objects can still remain as surrounding geometry.
\cref{tab:supp-cohort,fig:supp-selection} report the sequence inventory and selection counts.

}
\vspace{12pt}
\suppPlaceFloats{\begin{figure*}[!tp]\centering
\begin{tikzpicture}
\begin{axis}[scale only axis,width=\dimexpr\linewidth-40pt\relax,height=2.9cm,
  ybar stacked,bar width=9pt,axis lines=left,axis line style={black!65,thin},
  xmin=.3,xmax=30.7,ymin=0,ymax=440,ytick={0,100,200,300,400},
  ymajorgrids,grid style={black!10,line width=.2pt},tick align=outside,
  xtick={1,...,30},
  tick label style={font=\fontsize{7}{8}\selectfont},
  xticklabel style={font=\fontsize{6.5}{7.5}\selectfont},
  label style={font=\fontsize{8}{9}\selectfont},ylabel={Objects},xlabel={Sequence ID (Table~\ref{tab:supp-cohort})},
  legend columns=4,legend style={draw=none,at={(.5,1.06)},anchor=south,
    font=\fontsize{8}{9}\selectfont,/tikz/every even column/.append style={column sep=6pt}}]
\addplot[fill=HSGcolorBlueMid,draw=white,line width=.25pt] coordinates {(1,10) (2,9) (3,21) (4,7) (5,4) (6,7) (7,18) (8,12) (9,21) (10,19) (11,13) (12,37) (13,10) (14,28) (15,3) (16,2) (17,2) (18,5) (19,9) (20,11) (21,7) (22,5) (23,4) (24,9) (25,20) (26,4) (27,8) (28,7) (29,18) (30,14)};
\addlegendentry{Eligible}
\addplot[fill=HSGcolorBlueLight,draw=white,line width=.25pt] coordinates {(1,35) (2,53) (3,58) (4,19) (5,14) (6,49) (7,169) (8,36) (9,138) (10,22) (11,24) (12,144) (13,19) (14,104) (15,27) (16,17) (17,10) (18,19) (19,46) (20,31) (21,24) (22,32) (23,18) (24,35) (25,88) (26,13) (27,19) (28,14) (29,40) (30,22)};
\addlegendentry{Failed eligibility}
\addplot[fill=HSGcolorMagentaMid,draw=white,line width=.25pt] coordinates {(1,0) (2,1) (3,5) (4,1) (5,0) (6,3) (7,13) (8,4) (9,3) (10,2) (11,6) (12,11) (13,0) (14,9) (15,0) (16,0) (17,3) (18,0) (19,3) (20,1) (21,0) (22,3) (23,2) (24,5) (25,6) (26,1) (27,3) (28,0) (29,3) (30,1)};
\addlegendentry{Removed by F2}
\addplot[fill=HSGcolorMagentaLight,draw=white,line width=.25pt] coordinates {(1,38) (2,127) (3,64) (4,26) (5,69) (6,34) (7,208) (8,67) (9,122) (10,53) (11,89) (12,68) (13,61) (14,160) (15,94) (16,38) (17,272) (18,73) (19,19) (20,26) (21,44) (22,55) (23,79) (24,22) (25,36) (26,26) (27,73) (28,43) (29,98) (30,91)};
\addlegendentry{Removed by F1}
\end{axis}\end{tikzpicture}
\caption{\textbf{Per-sequence reference-object selection.}
Each bar sums to its raw object count, split into \textcolor{HSGcolorBlueMid}{eligible objects} and removals at each stage.
Across all sequences: 4,047 raw, 1,772 after F1, 1,683 after F2, and 344 eligible objects.
All 30 sequences retain at least one eligible object.
Sequence IDs and order match Table~\ref{tab:supp-cohort}.}
\label{fig:supp-selection}
\end{figure*}
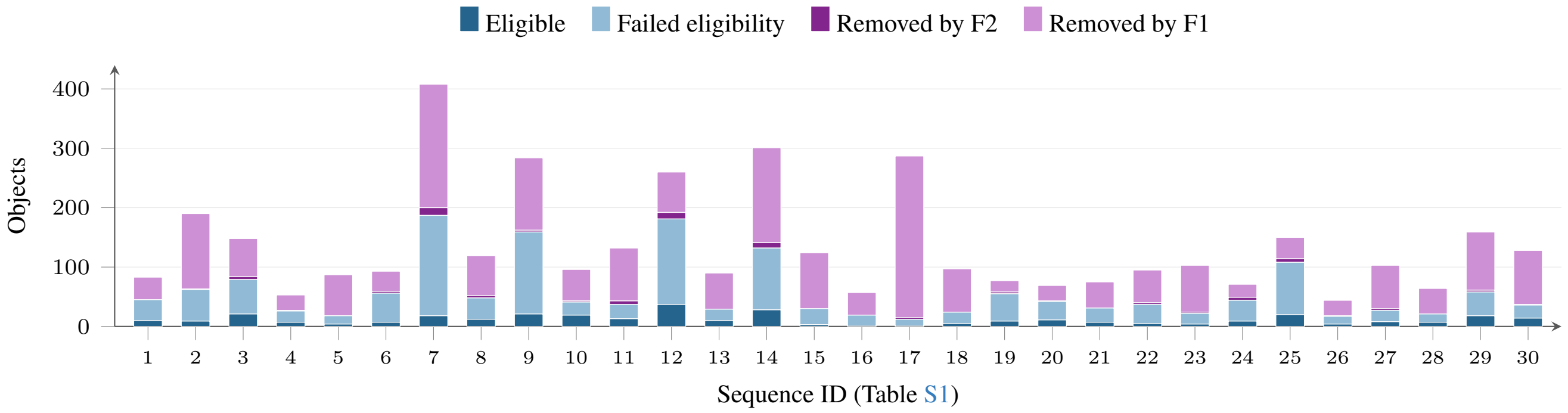}
}

\newpage
\suppFixedPage{inventory}{%
  \begin{table*}[!tp]
\ifdefined\XeTeXversion\renewcommand{\ttdefault}{lmtt}\fi
\centering\fontsize{8.3}{9.5}\selectfont
\setlength{\tabcolsep}{3pt}\renewcommand{\arraystretch}{1.03}
\begin{tabularx}{\linewidth}{@{}r l l >{\raggedright\arraybackslash}X r|rr|r|rr@{}}
 & & & & & \multicolumn{2}{c|}{Objects} & & \multicolumn{2}{c}{Questions}\\
\# & Sequence name & ID & Scenario & \shortstack{Duration\\(HH:mm:ss.s)} & Raw & Eligible & Path (m) & 5K & 1K\\
\midrule
1 & Aimee Davis & 63lfeb & dance & 16:51.3 & 83 & 10 & 234.6 & 167 & 33\\
2 & Alan Burns & zch0c7 & cooking & 18:34.7 & 190 & 9 & 215.9 & 167 & 33\\
3 & Alison Riddle & ayav9z & laundry & 19:45.9 & 148 & 21 & 224.8 & 166 & 33\\
4 & Anthony Perez & bkj751 & by my desk & 18:24.0 & 53 & 7 & 32.1 & 167 & 34\\
5 & Breanna Reese & cfg468 & game night & 21:51.3 & 87 & 4 & 160.6 & 167 & 34\\
6 & Christina Jones & iizndy & relax at home & 18:00.0 & 93 & 7 & 152.4 & 167 & 34\\
7 & Christy Ramirez & 0y2z11 & welcome to my place & 20:10.3 & 408 & 18 & 370.5 & 166 & 33\\
8 & Danielle Ortiz & hjma54 & do as i command & 18:22.3 & 119 & 12 & 312.0 & 167 & 34\\
9 & Danielle Pierce & y2zcso & where is x & 17:46.9 & 284 & 21 & 432.8 & 166 & 33\\
10 & Danielle Wu & yugj1m & party & 19:00.9 & 96 & 19 & 272.5 & 166 & 33\\
11 & David Hall & hd5lpz & do as i command & 19:13.7 & 132 & 13 & 369.9 & 167 & 33\\
12 & Dean Krause & e3myru & where is x & 20:00.2 & 260 & 37 & 524.8 & 167 & 33\\
13 & Dominique Frye & 2vfq4p & body stretch & 19:41.0 & 90 & 10 & 213.8 & 167 & 33\\
14 & Elizabeth Morgan & nfmn6i & simon says & 16:55.6 & 301 & 28 & 331.2 & 167 & 33\\
15 & Eric Martin & oeiu1g & laundry & 17:11.8 & 124 & 3 & 156.9 & 166 & 33\\
16 & Erica Sims & 53rawd & workout & 18:42.9 & 57 & 2 & 293.5 & 167 & 33\\
17 & Frank Hayden & d1pep2 & fresh air & 19:47.4 & 287 & 2 & 672.0 & 166 & 33\\
18 & Frederick Young & q30n7j & dance & 18:05.3 & 97 & 5 & 290.6 & 167 & 34\\
19 & Jerry Shaffer & 295gtc & housekeeping & 18:36.4 & 77 & 9 & 305.3 & 166 & 33\\
20 & Joanne White & 5cv2fd & relax at home & 17:51.8 & 69 & 11 & 68.8 & 167 & 34\\
21 & Joshua Thompson & as5wpi & body stretch & 18:34.2 & 75 & 7 & 221.5 & 167 & 34\\
22 & Julie Taylor & qtbv6w & by my desk & 22:22.1 & 95 & 5 & 85.1 & 166 & 33\\
23 & Justin Jackson & bw0jz0 & party & 18:03.2 & 103 & 4 & 214.1 & 167 & 33\\
24 & Kaylee Johnson & 45ge62 & cooking & 19:37.4 & 71 & 9 & 169.9 & 166 & 33\\
25 & Kyle Parker & 0t4wnw & making a mess & 17:42.5 & 150 & 20 & 279.7 & 167 & 33\\
26 & Laura Wilson & 4j7o80 & charades & 18:41.5 & 44 & 4 & 193.9 & 167 & 34\\
27 & Michael Griffin & g5u8n8 & laundry & 21:30.8 & 103 & 8 & 234.5 & 167 & 34\\
28 & Mitchell Mcdonald & mq1a2s & workout & 19:16.7 & 64 & 7 & 339.7 & 167 & 34\\
29 & Rebecca Ward & 39a7o2 & workout & 18:41.4 & 159 & 18 & 549.2 & 166 & 33\\
30 & Robert Howard & cusxmk & charades & 17:56.9 & 128 & 14 & 152.9 & 167 & 33\\
\rowcolor{HSGcolorTableHighlight}
 & \textbf{Total} & & & 9:27:20.3 & 4,047 & 344 & 8,075.7 & 5,000 & 1,000\\
\end{tabularx}
\caption{\textbf{The 30 sequences in Human-Scene QA 5K.}
Raw and eligible reference-object counts; path is the distance traveled by the ego camera.
The fixed 1K subset covers the same sequences.
Sequence numbers follow alphabetical order by participant first and last name; IDs are recording suffixes that uniquely identify sequences.
Scenario names from NymeriaPlus~\cite{nymeriaplus}.
Human-Scene QA 5K samples sequences with different scenarios, indoor and outdoor, localized and long-path and of various durations.
}
\label{tab:supp-cohort}
\vspace{2em}
\end{table*}

  \vspace{6pt}
  \input{figures/supplementary/description_example}}
\twocolumn

\subsection{Object Descriptions}
\label{sec:supp-object-descriptions}

\noindent
\textbf{Non-comparative description.}
We sample up to five full contextual views from the two cameras.
Selection favors a large projected target area and temporal diversity, and prioritizes an unseen camera when reducing the combined view set.
A red rectangle marks the target in every target view.
The prompt states: ``The red rectangle is authoritative in every image.
Describe only the object inside it, using all supplied views together.''

GPT-5.6 Luna, at temperature 1, returns an identifying phrase, a general description, a fine class, and visible attributes.
Attributes include shape, material, color, texture, and distinctive parts.
Stable scene anchors may help identify an object.
The prompt requires ``Use only visible, intrinsic, stable attributes.''
Unsupported attributes remain unknown, and insufficient evidence produces a not-sure response.

\noindent
\textbf{Comparative description.}
For objects sharing a fine class, we show up to three target views and one view per competitor, with their initial descriptions.
The prompt states: ``The red-boxed images show the target; any unmarked images show different similar objects.''
Luna refines the identifying phrase using visible differences.
We then recompute description uniqueness and final eligibility.
The first pass describes appearance; the second distinguishes competing references.

We manually inspected object descriptions for agreement with the marked target and distinction from alternatives.
The description review covers all 30 sequences.

Person descriptions use up to five diverse views of each tracked person, with full frames and marked context crops.
Views require a projected-joint fraction of at least 0.5 and coverage at least 0.2 of the best view.
Luna uses temperature 0 and describes stable visible appearance, such as clothing and equipment.
The person prompt forbids inferred real identity and transient scene-location references.
Its uncertainty rule is: ``If evidence is insufficient, return status \texttt{"not\_sure"}, confidence \texttt{"low"}, and identifying\_description null.''
We also checked the person descriptions.
\cref{fig:supp-description-example} illustrates sampled object views and the corresponding appearance description.

\subsection{Human-Pose Visibility}
\label{sec:supp-pose-visibility}

Instrumented participant motion provides the reference geometry for pose questions.
We check the joints and body signals required by each question and use calibrated pose reprojection to assess image support where required.
Our perception pipeline uses the Aria RGB recordings and visual-inertial SLAM.
Both moving cameras are worn on Aria glasses: the ego camera is worn by the person addressed in the question, and the exo camera observes that person from the other participant's glasses.

Instant candidates require valid joints or body signals used by the question.
Virtual questions also require valid source poses and a valid body state to which the edit is applied.
For virtual poses supported by the exo view, at least 30\% of positive-depth SMPL vertices must project inside the rectified exo image.
The applicable source-pose check uses the supporting view; simultaneous visibility in both cameras is not required for every factual question.

Temporal reductions use valid samples in half-open windows $[t_1,t_2)$.
Unsupported geometry remains unknown.
For window-based questions, the minimum supported fraction is 0.50.
Pose reprojection checks image support but cannot determine whether scene objects occlude the projected body, because reliable object meshes are unavailable.
Extensive body occlusion is uncommon in these recordings; no person was fully obscured in the randomly sampled human review described in \cref{sec:supp-quality-review}.
Partial occlusion remains admissible, as standard human-pose estimators can recover articulated state from partially occluded bodies.

\subsection{Threshold Selection}
\label{sec:supp-threshold-selection}

Threshold questions select candidates whose reference distance satisfies $d\leq t$.
These construction thresholds differ from numerical scoring tolerances and perception matching gates.
We propose thresholds from 0.2 to 5.0 m in 0.1 m steps.

A threshold is legal only if every candidate satisfies $|d-t|\geq\max(0.05\,\mathrm{m},0.05t)$.
We reject empty and all-correct option sets and prefer at least two correct candidates when possible.
Single-correct cases remain admissible.
We retain at most eight legal threshold regions per binding and select among them during balancing.

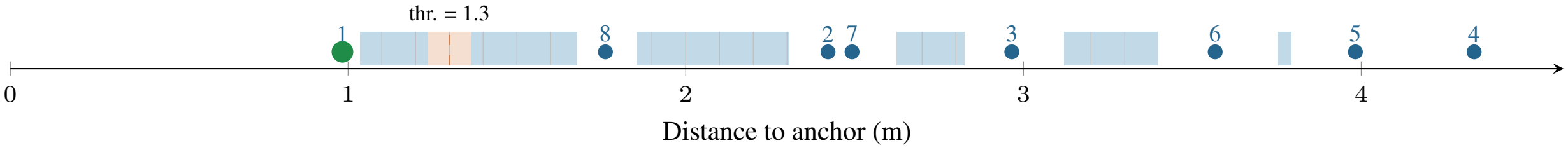
\begin{figure*}[!tp]\centering
\suppTableSetup
\begingroup\setlength{\fboxsep}{6pt}
\colorbox{HSGcolorPastelBlue!35}{\parbox{\dimexpr\linewidth-2\fboxsep\relax}{\textbf{Question.} ``Which of these objects are within 1.3 m of the dark-framed children's drawing with handwritten text and a yellow-brown giraffe-like figure?''}}\endgroup\par\vspace{6pt}
\begin{tabularx}{\linewidth}{@{}r >{\raggedright\arraybackslash}X r c@{}}
Option & Public label & Distance (m) & Within 1.3 m? \\\midrule
\rowcolor{HSGcolorTableHighlight}1 & The tall narrow framed artwork with colorful abstract markings & 0.98 & \textcolor{HSGcolorPositive}{\cmark} \\
2 & The black high-back wheeled office chair & 2.42 & \textcolor{black!45}{\xmark} \\
3 & The rectangular framed floral artwork with yellow flowers & 2.97 & \textcolor{black!45}{\xmark} \\
4 & The tall narrow dark rectangular wall panel & 4.33 & \textcolor{black!45}{\xmark} \\
5 & The light rectangular wall plaque with the message about home being a place of love and laughter & 3.98 & \textcolor{black!45}{\xmark} \\
6 & The large white top-loading washing machine with the open lid & 3.57 & \textcolor{black!45}{\xmark} \\
7 & The irregular gray wall decoration with layered folds and a small golden center & 2.49 & \textcolor{black!45}{\xmark} \\
8 & The large light-wood foosball table with green field and multiple black-handled rods & 1.76 & \textcolor{black!45}{\xmark} \\
\end{tabularx}\par\vspace{7pt}
\begin{tikzpicture}\begin{axis}[scale only axis,width=\dimexpr\linewidth-38pt\relax,height=.70cm,
axis x line=bottom,axis y line=none,xmin=0,xmax=4.6,ymin=-.05,ymax=.15,ytick=\empty,xtick={0,1,2,3,4},
tick label style={font=\fontsize{7}{8}\selectfont},label style={font=\fontsize{8}{9}\selectfont},xlabel={Distance to anchor (m)}]
\path[fill=HSGcolorBlueLight!55] (axis cs:1.035128204,-.04) rectangle (axis cs:1.678260281,.06);
\path[fill=HSGcolorBlueLight!55] (axis cs:1.854919258,-.04) rectangle (axis cs:2.306008112,.06);
\path[fill=HSGcolorBlueLight!55] (axis cs:2.623644879,-.04) rectangle (axis cs:2.824231329,.06);
\path[fill=HSGcolorBlueLight!55] (axis cs:3.121518838,-.04) rectangle (axis cs:3.397839410,.06);
\path[fill=HSGcolorBlueLight!55] (axis cs:3.755506716,-.04) rectangle (axis cs:3.793267068,.06);
\path[fill=HSGcolorOrange!25] (axis cs:1.235,-.04) rectangle (axis cs:1.365,.06);
\draw[black!25,line width=.25pt] (axis cs:1.1,-.04) -- (axis cs:1.1,.06);
\draw[black!25,line width=.25pt] (axis cs:1.2,-.04) -- (axis cs:1.2,.06);
\draw[black!25,line width=.25pt] (axis cs:1.3,-.04) -- (axis cs:1.3,.06);
\draw[black!25,line width=.25pt] (axis cs:1.4,-.04) -- (axis cs:1.4,.06);
\draw[black!25,line width=.25pt] (axis cs:1.5,-.04) -- (axis cs:1.5,.06);
\draw[black!25,line width=.25pt] (axis cs:1.6,-.04) -- (axis cs:1.6,.06);
\draw[black!25,line width=.25pt] (axis cs:1.9,-.04) -- (axis cs:1.9,.06);
\draw[black!25,line width=.25pt] (axis cs:2.0,-.04) -- (axis cs:2.0,.06);
\draw[black!25,line width=.25pt] (axis cs:2.1,-.04) -- (axis cs:2.1,.06);
\draw[black!25,line width=.25pt] (axis cs:2.2,-.04) -- (axis cs:2.2,.06);
\draw[black!25,line width=.25pt] (axis cs:2.3,-.04) -- (axis cs:2.3,.06);
\draw[black!25,line width=.25pt] (axis cs:2.7,-.04) -- (axis cs:2.7,.06);
\draw[black!25,line width=.25pt] (axis cs:2.8,-.04) -- (axis cs:2.8,.06);
\draw[black!25,line width=.25pt] (axis cs:3.2,-.04) -- (axis cs:3.2,.06);
\draw[black!25,line width=.25pt] (axis cs:3.3,-.04) -- (axis cs:3.3,.06);
\draw[HSGcolorOrange,dashed] (axis cs:1.3,-.04) -- (axis cs:1.3,.06);
\node[font=\fontsize{6.5}{7.5}\selectfont,fill=white,inner sep=1pt] at (axis cs:1.3,.115) {thr. = 1.3};
\addplot[only marks,color=HSGcolorBlueMid,mark=*,mark size=2pt,point meta=explicit symbolic,nodes near coords,
every node near coord/.append style={font=\fontsize{7}{8}\selectfont}] coordinates {(0.983372,0) [1] (2.421309,0) [2] (2.965443,0) [3] (4.334493,0) [4] (3.982930,0) [5] (3.567731,0) [6] (2.492463,0) [7] (1.762173,0) [8]};
\addplot[only marks,color=HSGcolorPositive,mark=*,mark size=3pt] coordinates {(.983371794,0)};
\end{axis}\end{tikzpicture}
\caption{\textbf{Threshold sampling process for QA generation.}
Candidate objects (1--8) are sorted by their distance to the anchor.
The \colorbox{HSGcolorBlueLight!55}{highlighted areas} show where valid thresholds could be sampled.
Note that the ``safe'' margin (\smaller$\max(0.05\,\mathrm{m},0.05t)$\small) around the objects is increasing with distance.
There is no threshold that would satisfy the required margins between objects 5 and 4.
\colorbox{black!25}{Gray lines} mark valid 0.1 m proposals within the candidate area.
\colorbox{HSGcolorOrange!25}{Selected threshold} along with its tolerance margins.
The process ensures the threshold is selected with the required tolerance in mind.
}
\label{fig:supp-frozen-gate}
\end{figure*}

In the Elizabeth Morgan example (\cref{fig:supp-frozen-gate}), $t=1.3$ m requires 0.065 m clearance from the boundary.
The nearest candidate-to-cutoff margin is 0.32 m.
Only the tall narrow framed artwork with colorful abstract markings is within the threshold, at 0.98 m.
The full released question and options appear at the end of the supplementary material (\cref{sec:supp-question-examples}).

\subsection{Question Generation and NMS}
\label{sec:supp-candidate-selection}

We combine eligible entities, the 24 schemas, time proposals, and legal thresholds.
Reference measurements reject unsupported, trivial, or insufficient-margin candidates.
Instant proposals use 20 relative-time strata and up to 256 bindings per sequence and schema.
Window lengths are 2, 4, 8, 16, 32, and 64 s, with 20 starts per length and a 10 s interior margin.
This deterministic process produces 504,850 valid candidates.

Question NMS compares candidates with the same sequence, schema, non-temporal bindings, and answer.
Where applicable, it requires window IoU at least 0.5, threshold difference at most 0.01 m, option-set Jaccard similarity at least 0.75, and oracle-evidence Jaccard similarity at least 0.5.
We form similarity components and retain one representative per component.
The ordering uses the smallest margin slack, the highest validity coverage, and then deterministic ID order.

NMS removes 197,653 candidates, leaving 307,197.
The original construction records no exact-duplicate merges.
These counts describe the candidate bank; later wording repairs operate on already selected questions.

Final selection balances schema, sequence, and option-count targets while requiring public mentions of all 344 eligible objects.
The 5K release contains 166--167 questions per sequence.
Its fixed 1K subset contains 33--34 per sequence and preserves the same family proportions.
\cref{tab:supp-candidate-selection} summarizes the selection stages.

\begin{table}[!bp]
\centering
\suppTableSetup
\begin{tabularx}{\linewidth}{@{}>{\raggedright\arraybackslash}X r@{}}
Stage & Questions \\
\midrule
Valid candidates & 504,850 \\
After question NMS & 307,197 \\
\rowcolor{HSGcolorTableHighlight}
Released 5K & 5,000 \\
Fixed 1K subset & 1,000 \\
\end{tabularx}
\caption{\textbf{Number of generated questions} when creating Human-Scene QA 5K.
Question-NMS removes 39.2\% of valid candidates.
The resulting 5,000 questions are sampled to achieve target diversity.
}
\label{tab:supp-candidate-selection}
\end{table}

\begin{figure}[!tbp]
\centering
\begin{tikzpicture}
\begin{axis}[scale only axis,width=\dimexpr\linewidth-40pt\relax,height=3.3cm,
axis lines=left,axis line style={black!65,thin},tick align=outside,
tick label style={font=\fontsize{7}{8}\selectfont},label style={font=\fontsize{8}{9}\selectfont},
ymajorgrids,grid style={black!10,line width=.2pt},ymin=0,xmin=.4,xmax=344.6,xtick=\empty,
ylabel={Mentions in \texttt{H-S QA 5K}},xlabel={344 eligible objects}]
\addplot[ybar,bar width=.45pt,bar shift=0pt,fill=HSGcolorBlue,draw=none] coordinates {(1,71) (2,46) (3,44) (4,38) (5,37) (6,40) (7,41) (8,33) (9,38) (10,20)};
\addplot[ybar,bar width=.45pt,bar shift=0pt,fill=HSGcolorMagenta,draw=none] coordinates {(11,43) (12,63) (13,44) (14,47) (15,72) (16,39) (17,21) (18,17) (19,24)};
\addplot[ybar,bar width=.45pt,bar shift=0pt,fill=HSGcolorBlue,draw=none] coordinates {(20,48) (21,38) (22,29) (23,52) (24,32) (25,28) (26,21) (27,15) (28,13) (29,10) (30,15) (31,31) (32,5) (33,8) (34,12) (35,24) (36,21) (37,26) (38,16) (39,47) (40,7)};
\addplot[ybar,bar width=.45pt,bar shift=0pt,fill=HSGcolorMagenta,draw=none] coordinates {(41,39) (42,50) (43,76) (44,47) (45,54) (46,27) (47,38)};
\addplot[ybar,bar width=.45pt,bar shift=0pt,fill=HSGcolorBlue,draw=none] coordinates {(48,61) (49,56) (50,97) (51,60)};
\addplot[ybar,bar width=.45pt,bar shift=0pt,fill=HSGcolorMagenta,draw=none] coordinates {(52,62) (53,57) (54,45) (55,40) (56,72) (57,28) (58,29)};
\addplot[ybar,bar width=.45pt,bar shift=0pt,fill=HSGcolorBlue,draw=none] coordinates {(59,40) (60,32) (61,20) (62,15) (63,19) (64,19) (65,20) (66,18) (67,40) (68,26) (69,32) (70,19) (71,16) (72,13) (73,14) (74,19) (75,24) (76,18)};
\addplot[ybar,bar width=.45pt,bar shift=0pt,fill=HSGcolorMagenta,draw=none] coordinates {(77,56) (78,49) (79,60) (80,33) (81,42) (82,34) (83,32) (84,24) (85,22) (86,29) (87,23) (88,24)};
\addplot[ybar,bar width=.45pt,bar shift=0pt,fill=HSGcolorBlue,draw=none] coordinates {(89,14) (90,12) (91,12) (92,25) (93,19) (94,18) (95,13) (96,9) (97,15) (98,12) (99,22) (100,32) (101,39) (102,32) (103,37) (104,32) (105,18) (106,19) (107,17) (108,14) (109,15)};
\addplot[ybar,bar width=.45pt,bar shift=0pt,fill=HSGcolorMagenta,draw=none] coordinates {(110,38) (111,46) (112,51) (113,35) (114,24) (115,25) (116,21) (117,35) (118,19) (119,7) (120,13) (121,14) (122,32) (123,23) (124,11) (125,17) (126,20) (127,17) (128,17)};
\addplot[ybar,bar width=.45pt,bar shift=0pt,fill=HSGcolorBlue,draw=none] coordinates {(129,12) (130,49) (131,53) (132,46) (133,57) (134,18) (135,22) (136,37) (137,39) (138,17) (139,27) (140,11) (141,16)};
\addplot[ybar,bar width=.45pt,bar shift=0pt,fill=HSGcolorMagenta,draw=none] coordinates {(142,20) (143,15) (144,12) (145,8) (146,14) (147,10) (148,7) (149,8) (150,5) (151,6) (152,22) (153,5) (154,4) (155,7) (156,7) (157,8) (158,5) (159,8) (160,19) (161,9) (162,40) (163,37) (164,21) (165,21) (166,15) (167,16) (168,15) (169,20) (170,4) (171,9) (172,6) (173,12) (174,11) (175,14) (176,4) (177,16) (178,15)};
\addplot[ybar,bar width=.45pt,bar shift=0pt,fill=HSGcolorBlue,draw=none] coordinates {(179,8) (180,49) (181,51) (182,39) (183,53) (184,50) (185,55) (186,55) (187,35) (188,42)};
\addplot[ybar,bar width=.45pt,bar shift=0pt,fill=HSGcolorMagenta,draw=none] coordinates {(189,19) (190,20) (191,16) (192,16) (193,12) (194,8) (195,6) (196,8) (197,8) (198,8) (199,8) (200,17) (201,8) (202,2) (203,24) (204,9) (205,32) (206,20) (207,33) (208,33) (209,20) (210,31) (211,14) (212,23) (213,30) (214,9) (215,8) (216,17)};
\addplot[ybar,bar width=.45pt,bar shift=0pt,fill=HSGcolorBlue,draw=none] coordinates {(217,31) (218,33) (219,74)};
\addplot[ybar,bar width=.45pt,bar shift=0pt,fill=HSGcolorMagenta,draw=none] coordinates {(220,37) (221,85)};
\addplot[ybar,bar width=.45pt,bar shift=0pt,fill=HSGcolorBlue,draw=none] coordinates {(222,68) (223,51)};
\addplot[ybar,bar width=.45pt,bar shift=0pt,fill=HSGcolorMagenta,draw=none] coordinates {(224,53) (225,62) (226,52) (227,91) (228,55)};
\addplot[ybar,bar width=.45pt,bar shift=0pt,fill=HSGcolorBlue,draw=none] coordinates {(229,57) (230,45) (231,52) (232,40) (233,59) (234,60) (235,29) (236,30) (237,20)};
\addplot[ybar,bar width=.45pt,bar shift=0pt,fill=HSGcolorMagenta,draw=none] coordinates {(238,55) (239,72) (240,23) (241,26) (242,23) (243,58) (244,29) (245,19) (246,34) (247,34) (248,26)};
\addplot[ybar,bar width=.45pt,bar shift=0pt,fill=HSGcolorBlue,draw=none] coordinates {(249,63) (250,77) (251,56) (252,66) (253,49) (254,46) (255,40)};
\addplot[ybar,bar width=.45pt,bar shift=0pt,fill=HSGcolorMagenta,draw=none] coordinates {(256,54) (257,78) (258,46) (259,45) (260,54)};
\addplot[ybar,bar width=.45pt,bar shift=0pt,fill=HSGcolorBlue,draw=none] coordinates {(261,56) (262,91) (263,62) (264,58)};
\addplot[ybar,bar width=.45pt,bar shift=0pt,fill=HSGcolorMagenta,draw=none] coordinates {(265,33) (266,56) (267,50) (268,43) (269,24) (270,47) (271,57) (272,25) (273,30)};
\addplot[ybar,bar width=.45pt,bar shift=0pt,fill=HSGcolorBlue,draw=none] coordinates {(274,13) (275,17) (276,18) (277,23) (278,14) (279,19) (280,18) (281,16) (282,17) (283,23) (284,14) (285,45) (286,49) (287,38) (288,35) (289,20) (290,17) (291,25) (292,11) (293,21)};
\addplot[ybar,bar width=.45pt,bar shift=0pt,fill=HSGcolorMagenta,draw=none] coordinates {(294,61) (295,63) (296,81) (297,59)};
\addplot[ybar,bar width=.45pt,bar shift=0pt,fill=HSGcolorBlue,draw=none] coordinates {(298,75) (299,35) (300,30) (301,63) (302,58) (303,46) (304,17) (305,35)};
\addplot[ybar,bar width=.45pt,bar shift=0pt,fill=HSGcolorMagenta,draw=none] coordinates {(306,28) (307,46) (308,53) (309,53) (310,74) (311,48) (312,40)};
\addplot[ybar,bar width=.45pt,bar shift=0pt,fill=HSGcolorBlue,draw=none] coordinates {(313,24) (314,46) (315,31) (316,55) (317,20) (318,31) (319,32) (320,28) (321,15) (322,26) (323,27) (324,13) (325,35) (326,16) (327,26) (328,24) (329,9) (330,17)};
\addplot[ybar,bar width=.45pt,bar shift=0pt,fill=HSGcolorMagenta,draw=none] coordinates {(331,28) (332,29) (333,26) (334,33) (335,53) (336,40) (337,42) (338,35) (339,27) (340,22) (341,33) (342,23) (343,22) (344,21)};
\end{axis}\end{tikzpicture}
\caption{\textbf{Object mentions} in questions or options of Human-Scene QA 5K.
All 344 eligible objects are mentioned at least once.
Colors alternate by sequence in Table~\ref{tab:supp-cohort} order.
}
\label{fig:supp-object-mentions}
\label{fig:supp-quality-distributions}
\end{figure}
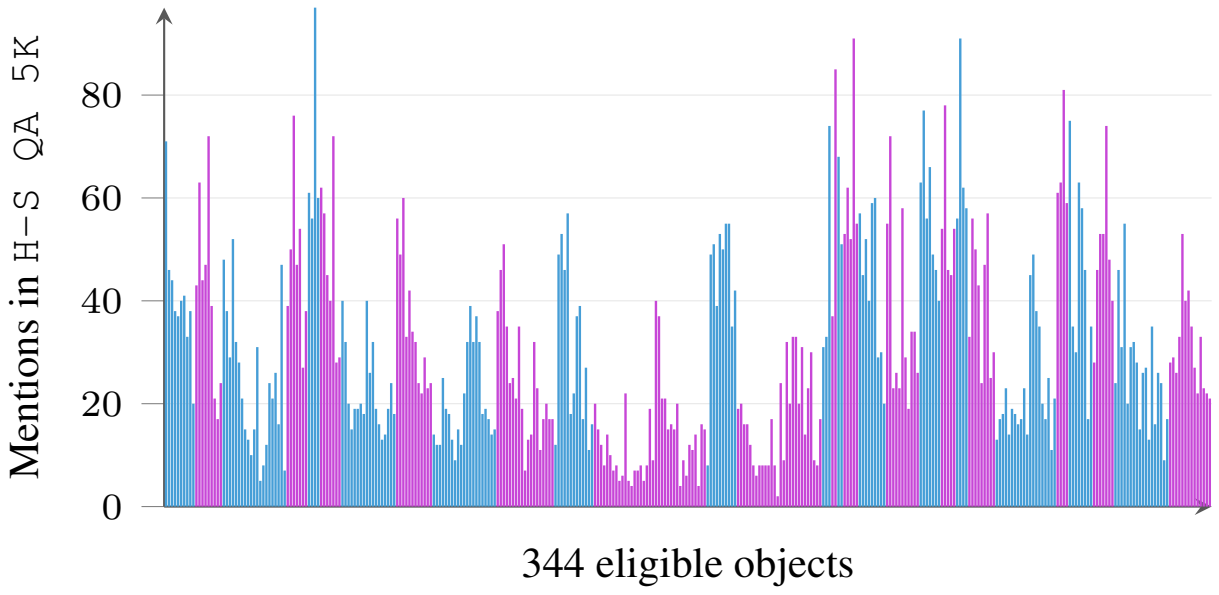

Static, dynamic, and virtual questions contribute 1,000, 2,250, and 1,750 rows in 5K, respectively.
The corresponding 1K counts are 200, 450, and 350.
The 5K response modes comprise 3,121 free-response and 1,879 option-set questions.
Option counts of 4, 5, 6, 7, and 8 occur 970, 485, 242, 121, and 61 times, respectively.
\cref{fig:supp-object-mentions,fig:supp-answer-hierarchy,fig:supp-option-counts} show object-mention, answer-type, and option-count distributions.

\subsection{Complete Schema Catalog}
\label{sec:supp-definitions}

\cref{tab:supp-catalog-static,tab:supp-catalog-dynamic,tab:supp-catalog-virtual} list all 24 schemas and their public templates.
Four schemas concern static objects, nine concern factual body state or body--object relations, and eleven concern virtual edits.
Question examples appear at the end of the supplementary material (\cref{sec:supp-question-examples}).

\subsection{Scoring and Chance Baseline}
\label{sec:supp-scoring}

We normalize permitted formats and score answers deterministically.
Categories, option sets, and ordered selections require exact matches.
Numerical answers use inclusive measurement-specific acceptance bounds.
Absolute timestamps allow an error of at most 0.5 s from a reference time; all tied extremum times are valid references.
Every required field of a structured answer must pass.
Malformed responses, missing or extra options, incorrect order, and abstentions count as errors.

Metre answers accept finite numbers or complete numeric strings with an optional trailing ``m''.
Clock answers accept recognized complete 1--12 hour forms and must match the exact normalized hour bin.
Each clock bin spans 30 degrees; exact-hour scoring does not allow an error of one clock hour.
Numerical angles use a 12-degree absolute floor with the 5\% relative allowance; circular angles use the shortest angular distance.
We reject booleans, nonfinite values, unsupported units, and extra prose.
Object height uses scene-Z box extent. %

\cref{tab:supp-tolerances} gives the absolute floors and relative allowances by measurement type.
Measurement-specific rules distinguish timestamps from durations and interval endpoints.
Interval endpoints use reference duration where specified; numeric lists require every component to pass.
Overall accuracy is correct/$N$, abstention is abstained/$N$, and answered accuracy is correct/$(N-\text{abstained})$.

The chance baseline averages exact-selection probabilities over questions.
It assumes the correct cardinality is known when guessing a set or ranking.
Free-response answers receive zero chance probability by definition, including continuous measurements. %
Chance on 5K is 7.2\% overall: 4.1\% for static, 6.7\% for dynamic, and 9.6\% for virtual questions.
This analytical convention differs from evaluating a questions-only VLM.

\subsection{Benchmark Quality and Review}
\label{sec:supp-quality-review}

Two independent reviewers assessed 151 questions from Human-Scene QA 5K.
The questions were 29 static, 66 dynamic, and 56 virtual, spanning all 24 schemas and 30 sequences.

Reviewers saw the full question and answer options and synchronized ego and exo RGB frames. %
They could step through the scene frame by frame and examine earlier and later context, including source timestamps for transferred poses.
They checked wording clarity, unique identification of referenced entities, evidence sufficiency, and specification of virtual edits and answerability.

The reviewers agreed that seven questions (4.6\%) had ambiguous or insufficiently identifying object descriptions.
Examples included similar paintings, recessed ceiling lights, and glass doors.

The description errors expose a limitation of VLM-based reference generation.
A description can fit the intended object while also fitting another visible object, even though we filter out objects with similar descriptions (\cref{sec:supp-reference-data}).
Our comparison-aware refinement considers competing objects represented in the GT annotations (\cref{sec:supp-object-descriptions}).
If a similar object is absent from those annotations, it is omitted from the comparison, so the resulting description may fail to distinguish the two.
Description uniqueness within the annotated object set therefore does not guarantee unique identification throughout the recorded scene.
Nevertheless, the question quality is comparable to or better than that of other human--scene interaction datasets.

\suppFloatGroup{%
  \begin{table*}[p]
\suppSchemaSetup
\begin{tabularx}{\linewidth}{@{}>{\raggedright\arraybackslash}p{.22\linewidth} >{\raggedright\arraybackslash}X >{\raggedright\arraybackslash}p{.19\linewidth}@{}}
Schema & Public template & Answer\\
\midrule
\rowcolor{suppObjectRow}Object dimensions & \textcolor{black}{What is the \textcolor{HSGcolorBlueMid}{\mbox{\textless{}quantity\textgreater{}}} of \textcolor{HSGcolorBlue}{\mbox{\textless{}object\textgreater{}}}?} & free-form, distance\\
\rowcolor{suppObjectRow}Object-pair distance & \textcolor{black}{How far apart are \textcolor{HSGcolorBlue}{\mbox{\textless{}object 1\textgreater{}}} and \textcolor{HSGcolorBlue}{\mbox{\textless{}object 2\textgreater{}}}?} & free-form, distance\\
\rowcolor{suppObjectRow}Pair-distance difference & \textcolor{black}{How much further apart are \textcolor{HSGcolorBlue}{\mbox{\textless{}object 1\textgreater{}}} and \textcolor{HSGcolorBlue}{\mbox{\textless{}object 2\textgreater{}}} than \textcolor{HSGcolorBlue}{\mbox{\textless{}object 2\textgreater{}}} and \textcolor{HSGcolorBlue}{\mbox{\textless{}object 3\textgreater{}}}?} & free-form, distance\\
\rowcolor{suppObjectRow}Object threshold & \textcolor{black}{Which of these objects are within \textcolor{HSGcolorBlueMid}{\mbox{\textless{}threshold\textgreater{}}} of \textcolor{HSGcolorBlue}{\mbox{\textless{}object\textgreater{}}}?} & options\\
\end{tabularx}
\caption{\textbf{Four static question schemas.}
All \colorbox{suppObjectRow}{require only object} perception.
\textcolor{HSGcolorBlue}{Blue placeholders} identify objects, \textcolor{HSGcolorBlueMid}{darker blue} marks measurements.
Answer types follow \cref{fig:supp-answer-hierarchy}.
}
\label{tab:supp-catalog-static}
\vspace{5em}
\end{table*}

  \vspace{10pt}
  \begin{table*}[p]
\suppSchemaSetup
\begin{tabularx}{\linewidth}{@{}>{\raggedright\arraybackslash}p{.22\linewidth} >{\raggedright\arraybackslash}X >{\raggedright\arraybackslash}p{.19\linewidth}@{}}
Schema & Public template & Answer\\
\midrule
\rowcolor{suppHumanRow}Body measurement & \textcolor{black}{At \textcolor{HSGcolorBlueMid}{\mbox{\textless{}timestamp\textgreater{}}}, what was the \textcolor{HSGcolorBlueMid}{\mbox{\textless{}quantity\textgreater{}}} of \textcolor{HSGcolorMagenta}{\mbox{\textless{}person\textgreater{}}}?} & free-form, body measurement\\
\rowcolor{suppBothRow}Joint-object distance & \textcolor{black}{At \textcolor{HSGcolorBlueMid}{\mbox{\textless{}timestamp\textgreater{}}}, how far was the \textcolor{HSGcolorMagenta}{\mbox{\textless{}body part\textgreater{}}} of \textcolor{HSGcolorMagenta}{\mbox{\textless{}person\textgreater{}}} from \textcolor{HSGcolorBlue}{\mbox{\textless{}object\textgreater{}}}?} & free-form, distance\\
\rowcolor{suppHumanRow}Joint-pair distance & \textcolor{black}{At \textcolor{HSGcolorBlueMid}{\mbox{\textless{}timestamp\textgreater{}}}, what was the distance between the \textcolor{HSGcolorMagenta}{\mbox{\textless{}body part 1\textgreater{}}} and the \textcolor{HSGcolorMagenta}{\mbox{\textless{}body part 2\textgreater{}}} of \textcolor{HSGcolorMagenta}{\mbox{\textless{}person\textgreater{}}}?} & free-form, distance\\
\rowcolor{suppHumanRow}Joint position or height & \textcolor{black}{At \textcolor{HSGcolorBlueMid}{\mbox{\textless{}timestamp\textgreater{}}}, how high was the \textcolor{HSGcolorMagenta}{\mbox{\textless{}body part\textgreater{}}} of \textcolor{HSGcolorMagenta}{\mbox{\textless{}person\textgreater{}}}?} & free-form, distance\\
\rowcolor{suppBothRow}Closest time to object & \textcolor{black}{When was \textcolor{HSGcolorMagenta}{\mbox{\textless{}person\textgreater{}}} closest to \textcolor{HSGcolorBlue}{\mbox{\textless{}object\textgreater{}}} \textcolor{HSGcolorBlueMid}{\mbox{\textless{}time window\textgreater{}}}?} & free-form, seconds\\
\rowcolor{suppBothRow}Person-object threshold & \textcolor{black}{At \textcolor{HSGcolorBlueMid}{\mbox{\textless{}timestamp\textgreater{}}}, which of these objects were within \textcolor{HSGcolorBlueMid}{\mbox{\textless{}threshold\textgreater{}}} of \textcolor{HSGcolorMagenta}{\mbox{\textless{}person\textgreater{}}}?} & options\\
\rowcolor{suppBothRow}Closest joint to object & \textcolor{black}{At \textcolor{HSGcolorBlueMid}{\mbox{\textless{}timestamp\textgreater{}}}, which body part of \textcolor{HSGcolorMagenta}{\mbox{\textless{}person\textgreater{}}} was closest to \textcolor{HSGcolorBlue}{\mbox{\textless{}object\textgreater{}}}?} & options\\
\rowcolor{suppBothRow}Closest object to person & \textcolor{black}{At \textcolor{HSGcolorBlueMid}{\mbox{\textless{}timestamp\textgreater{}}}, which of these objects was closest to \textcolor{HSGcolorMagenta}{\mbox{\textless{}person\textgreater{}}}?} & options\\
\rowcolor{suppBothRow}Head-relative direction & \textcolor{black}{At \textcolor{HSGcolorBlueMid}{\mbox{\textless{}timestamp\textgreater{}}}, where was \textcolor{HSGcolorBlue}{\mbox{\textless{}object\textgreater{}}} relative to the head direction of \textcolor{HSGcolorMagenta}{\mbox{\textless{}person\textgreater{}}}? Answer using the clock method.} & free-form, orientation\\
\end{tabularx}
\caption{\textbf{Nine dynamic question schemas.}
Three schemas \colorbox{suppHumanRow}{require only human} perception, others \colorbox{suppBothRow}{require both human and object} perception.
Placeholders: \textcolor{HSGcolorMagenta}{humans/body parts}, \textcolor{HSGcolorBlue}{objects}, and \textcolor{HSGcolorBlueMid}{times/measurements}.
Answer types follow \cref{fig:supp-answer-hierarchy}.
}
\label{tab:supp-catalog-dynamic}
\vspace{5em}
\end{table*}

  \vspace{10pt}
  \begin{table*}[!tp]
\suppTableSetup
\vspace{2em}
\begin{tabularx}{\linewidth}{@{}>{\raggedright\arraybackslash}p{.20\linewidth} >{\raggedright\arraybackslash}X >{\raggedright\arraybackslash}p{.26\linewidth}@{}}
Answer type & Tolerated error & Analytical chance \\
\midrule
Metre scalar & $\max(0.05\,\mathrm{m},\,5\%|y|)$ & 0 \\
Absolute timestamp & $0.5\,\mathrm{s}$; all tied extremum times accepted & 0 \\
Duration & $\max(0.5\,\mathrm{s},\,5\%|y|)$ & 0 \\
Interval & $\max(0.5\,\mathrm{s},\,5\%\Delta t)$ per endpoint & 0 \\
Angle & $\max(12^\circ,\,5\%|y|)$ & 0 for free response \\
Clock hour & 0 clock hours & 1 / 12 \\
Object option & Exact option ID & $1/n$ \\
Multiple options & Exact set & $1/\binom{n}{k}$ \\
Ordered options & Exact order & $1/P(n,k)$; full ranking: $1/n!$ \\
\end{tabularx}
\caption{\textbf{Deterministic scoring and declared chance probabilities.}
$y$: reference; $\Delta t$: reference interval duration; $n$: options; $k$: correct cardinality, assumed known by the guessing model.
Numeric bounds are inclusive and follow the measurement-specific policy; all required fields must pass.
Circular angles use wrapped error; clock answers match the exact normalized 1--12 bin.
Malformed responses and abstentions count as errors; mean chance on 5K is 7.2\%.}
\label{tab:supp-tolerances}
\end{table*}
}
\suppFloatGroup{%
  \begin{table*}[p]
\suppSchemaSetup
\begin{tabularx}{\linewidth}{@{}>{\raggedright\arraybackslash}p{.22\linewidth} >{\raggedright\arraybackslash}X >{\raggedright\arraybackslash}p{.19\linewidth}@{}}
Schema & Public template & Answer\\
\midrule
\rowcolor{suppBothRow}Virtual body-shape minimum distance & \textcolor{black}{What would be the minimum distance between the \textcolor{HSGcolorMagenta}{\mbox{\textless{}body part\textgreater{}}} of \textcolor{HSGcolorMagenta}{\mbox{\textless{}person\textgreater{}}} and \textcolor{HSGcolorBlue}{\mbox{\textless{}object\textgreater{}}} \textcolor{HSGcolorBlueMid}{\mbox{\textless{}time window\textgreater{}}} if they \textcolor{HSGcolorOrange}{\mbox{\textless{}virtual shape description\textgreater{}}} and performed the same motion?} & free-form, distance\\
\rowcolor{suppBothRow}Virtual body-shape distance & \textcolor{black}{At \textcolor{HSGcolorBlueMid}{\mbox{\textless{}timestamp\textgreater{}}}, what would be the distance between the \textcolor{HSGcolorMagenta}{\mbox{\textless{}body part\textgreater{}}} of \textcolor{HSGcolorMagenta}{\mbox{\textless{}person\textgreater{}}} and \textcolor{HSGcolorBlue}{\mbox{\textless{}object\textgreater{}}} if they \textcolor{HSGcolorOrange}{\mbox{\textless{}virtual shape description\textgreater{}}} while keeping the same pose?} & free-form, distance\\
\rowcolor{suppBothRow}Virtual-location closest object & \textcolor{black}{At \textcolor{HSGcolorBlueMid}{\mbox{\textless{}timestamp\textgreater{}}}, which of these objects would be closest to \textcolor{HSGcolorMagenta}{\mbox{\textless{}person\textgreater{}}} if they moved \textcolor{HSGcolorBlueMid}{\mbox{\textless{}quantity\textgreater{}}} away from \textcolor{HSGcolorBlue}{\mbox{\textless{}object\textgreater{}}} without changing pose or facing direction?} & options\\
\rowcolor{suppBothRow}Virtual-location distance & \textcolor{black}{At \textcolor{HSGcolorBlueMid}{\mbox{\textless{}timestamp\textgreater{}}}, what would be the distance between \textcolor{HSGcolorMagenta}{\mbox{\textless{}person\textgreater{}}} and \textcolor{HSGcolorBlue}{\mbox{\textless{}object 1\textgreater{}}} if they moved \textcolor{HSGcolorBlueMid}{\mbox{\textless{}quantity\textgreater{}}} away from \textcolor{HSGcolorBlue}{\mbox{\textless{}object 2\textgreater{}}} without changing pose or facing direction?} & free-form, distance\\
\rowcolor{suppBothRow}Virtual-location threshold & \textcolor{black}{At \textcolor{HSGcolorBlueMid}{\mbox{\textless{}timestamp\textgreater{}}}, which of these objects would be within \textcolor{HSGcolorBlueMid}{\mbox{\textless{}threshold\textgreater{}}} of \textcolor{HSGcolorMagenta}{\mbox{\textless{}person\textgreater{}}} if they moved \textcolor{HSGcolorBlueMid}{\mbox{\textless{}quantity\textgreater{}}} towards \textcolor{HSGcolorBlue}{\mbox{\textless{}object\textgreater{}}} without changing pose or facing direction?} & options\\
\rowcolor{suppBothRow}Virtual-orientation closest joint & \textcolor{black}{At \textcolor{HSGcolorBlueMid}{\mbox{\textless{}timestamp\textgreater{}}}, which body part of \textcolor{HSGcolorMagenta}{\mbox{\textless{}person\textgreater{}}} would be closest to \textcolor{HSGcolorBlue}{\mbox{\textless{}object\textgreater{}}} if they turned toward \textcolor{HSGcolorBlueMid}{\mbox{\textless{}quantity\textgreater{}}} while keeping the same pose?} & options\\
\rowcolor{suppBothRow}Virtual-orientation direction & \textcolor{black}{At \textcolor{HSGcolorBlueMid}{\mbox{\textless{}timestamp\textgreater{}}}, where would \textcolor{HSGcolorBlue}{\mbox{\textless{}object\textgreater{}}} be relative to the head direction of \textcolor{HSGcolorMagenta}{\mbox{\textless{}person\textgreater{}}} if they turned toward \textcolor{HSGcolorBlueMid}{\mbox{\textless{}quantity\textgreater{}}} while keeping the same pose? Answer using the clock method.} & free-form, orientation\\
\rowcolor{suppBothRow}Virtual-pose closest joint & \textcolor{black}{At \textcolor{HSGcolorBlueMid}{\mbox{\textless{}timestamp\textgreater{}}}, which body part of \textcolor{HSGcolorMagenta}{\mbox{\textless{}person\textgreater{}}} would be closest to \textcolor{HSGcolorBlue}{\mbox{\textless{}object\textgreater{}}} if they adopted \textcolor{HSGcolorOrange}{\mbox{\textless{}named virtual pose\textgreater{}}}?} & options\\
\rowcolor{suppBothRow}Virtual-pose closest object & \textcolor{black}{At \textcolor{HSGcolorBlueMid}{\mbox{\textless{}timestamp\textgreater{}}}, which of these objects would be closest to \textcolor{HSGcolorMagenta}{\mbox{\textless{}person\textgreater{}}} if they adopted \textcolor{HSGcolorOrange}{\mbox{\textless{}named virtual pose\textgreater{}}}?} & options\\
\rowcolor{suppBothRow}Virtual-pose direction & \textcolor{black}{At \textcolor{HSGcolorBlueMid}{\mbox{\textless{}timestamp\textgreater{}}}, where would \textcolor{HSGcolorBlue}{\mbox{\textless{}object\textgreater{}}} be relative to the head direction of \textcolor{HSGcolorMagenta}{\mbox{\textless{}person\textgreater{}}} if they adopted \textcolor{HSGcolorOrange}{\mbox{\textless{}named virtual pose\textgreater{}}}? Answer using the clock method.} & free-form, orientation\\
\rowcolor{suppBothRow}Virtual-pose distance rank & \textcolor{black}{At \textcolor{HSGcolorBlueMid}{\mbox{\textless{}timestamp\textgreater{}}}, rank these objects from closest to farthest from \textcolor{HSGcolorMagenta}{\mbox{\textless{}person\textgreater{}}} if they adopted \textcolor{HSGcolorOrange}{\mbox{\textless{}named virtual pose\textgreater{}}}.} & ranking\\
\end{tabularx}
\caption{\textbf{Eleven counterfactual question schemas.}
All rows \colorbox{suppBothRow}{require both human and object} perception.
\textcolor{HSGcolorOrange}{Orange placeholders} specify virtual edits; \textcolor{HSGcolorMagenta}{humans} remain magenta and \textcolor{HSGcolorBlue}{objects} blue.
Answer types follow \cref{fig:supp-answer-hierarchy}.
}
\label{tab:supp-catalog-virtual}
\vspace{5em}
\end{table*}

  \vspace{12pt}
  \begin{minipage}[t]{.48\linewidth}
    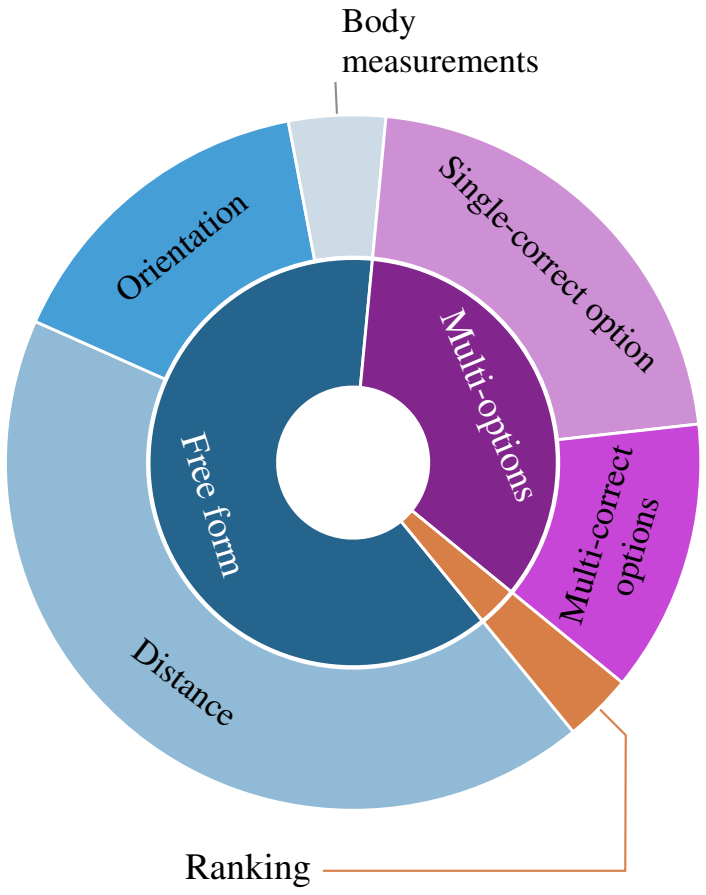
\begin{figure}[!tbp]
\centering
\begin{minipage}[c][6.0cm][c]{\linewidth}\centering
\begin{tikzpicture}[font=\fontsize{7}{8}\selectfont]
\path[fill=HSGcolorBlueMid,draw=white,line width=.55pt] (309.276000:.50) -- (309.276000:1.35) arc[start angle=309.276000,end angle=84.564000,radius=1.35] -- (84.564000:.50) arc[start angle=84.564000,end angle=309.276000,radius=.50] -- cycle;
\node[rotate=-73.080000,align=center,text=white,font=\fontsize{7}{8}\selectfont] at (196.920000:.96) {Free form};
\path[fill=HSGcolorBlueLight,draw=white,line width=.55pt] (309.276000:1.36) -- (309.276000:2.30) arc[start angle=309.276000,end angle=156.060000,radius=2.30] -- (156.060000:1.36) arc[start angle=156.060000,end angle=309.276000,radius=1.36] -- cycle;
\node[rotate=-37.332000,align=center,font=\fontsize{6.5}{7.5}\selectfont] at (232.668000:1.83) {Distance};
\path[fill=HSGcolorBlue,draw=white,line width=.55pt] (156.060000:1.36) -- (156.060000:2.30) arc[start angle=156.060000,end angle=100.764000,radius=2.30] -- (100.764000:1.36) arc[start angle=100.764000,end angle=156.060000,radius=1.36] -- cycle;
\node[rotate=38.412000,align=center,font=\fontsize{6.5}{7.5}\selectfont] at (128.412000:1.83) {Orientation};
\path[fill=HSGcolorPastelBlue,draw=white,line width=.55pt] (100.764000:1.36) -- (100.764000:2.30) arc[start angle=100.764000,end angle=84.564000,radius=2.30] -- (84.564000:1.36) arc[start angle=84.564000,end angle=100.764000,radius=1.36] -- cycle;
\draw[black!45,line width=.4pt] (92.664000:2.31) -- (92.664000:2.52);
\node[anchor=south west,align=left,font=\fontsize{6.5}{7.5}\selectfont,inner sep=1pt] at (92.664000:2.54) {Body\\measurements};
\path[fill=HSGcolorMagentaMid,draw=white,line width=.55pt] (84.564000:.50) -- (84.564000:1.35) arc[start angle=84.564000,end angle=-39.276000,radius=1.35] -- (-39.276000:.50) arc[start angle=-39.276000,end angle=84.564000,radius=.50] -- cycle;
\node[rotate=-67.356000,align=center,text=white,font=\fontsize{7}{8}\selectfont] at (22.644000:.96) {Multi-options};
\path[fill=HSGcolorMagentaLight,draw=white,line width=.55pt] (84.564000:1.36) -- (84.564000:2.30) arc[start angle=84.564000,end angle=6.372000,radius=2.30] -- (6.372000:1.36) arc[start angle=6.372000,end angle=84.564000,radius=1.36] -- cycle;
\node[rotate=-44.532000,align=center,font=\fontsize{6.5}{7.5}\selectfont] at (45.468000:1.83) {Single-correct option};
\path[fill=HSGcolorMagenta,draw=white,line width=.55pt] (6.372000:1.36) -- (6.372000:2.30) arc[start angle=6.372000,end angle=-39.276000,radius=2.30] -- (-39.276000:1.36) arc[start angle=-39.276000,end angle=6.372000,radius=1.36] -- cycle;
\node[rotate=73.548000,align=center,font=\fontsize{6.5}{7.5}\selectfont] at (-16.452000:1.83) {Multi-correct\\options};
\path[fill=HSGcolorOrange,draw=white,line width=.55pt] (-39.276000:.50) -- (-39.276000:1.35) arc[start angle=-39.276000,end angle=-50.724000,radius=1.35] -- (-50.724000:.50) arc[start angle=-50.724000,end angle=-39.276000,radius=.50] -- cycle;
\path[fill=HSGcolorOrange,draw=white,line width=.55pt] (-39.276000:1.36) -- (-39.276000:2.30) arc[start angle=-39.276000,end angle=-50.724000,radius=2.30] -- (-50.724000:1.36) arc[start angle=-50.724000,end angle=-39.276000,radius=1.36] -- cycle;
\draw[HSGcolorOrange,line width=.4pt] (-45.000000:2.31) -- (-45.000000:2.55) -- (1.80,-2.70) -- (-.20,-2.70);
\node[anchor=east,font=\fontsize{7}{8}\selectfont,inner sep=2pt] at (-.20,-2.70) {Ranking};
\end{tikzpicture}\end{minipage}
\caption{\textbf{Answer types} in Human-Scene QA 5K.
Most answers are free-form measurements to decrease the chance of guessing.
}
\label{fig:supp-answer-hierarchy}
\end{figure}
  \end{minipage}\hfill
  \begin{minipage}[t]{.48\linewidth}
    \begin{figure}[!tbp]
\centering
\begin{minipage}[c][6.0cm][c]{\linewidth}\centering
\begin{tikzpicture}\begin{axis}[scale only axis,width=\dimexpr\linewidth-38pt\relax,height=5.0cm,
axis lines=left,axis line style={black!65,thin},tick align=outside,
tick label style={font=\fontsize{7}{8}\selectfont},label style={font=\fontsize{8}{9}\selectfont},
ymajorgrids,grid style={black!10,line width=.2pt},ymin=0,
xlabel={Options per question},ylabel={Questions (\%)},ybar,bar width=10pt,xtick={4,5,6,7,8},xmin=3.4,xmax=8.6]
\addplot[fill=HSGcolorBlue,draw=white] coordinates {(4,19.400000) (5,9.700000) (6,4.840000) (7,2.420000) (8,1.220000)};
\addplot[fill=HSGcolorMagenta,draw=white] coordinates {(4,19.500000) (5,9.700000) (6,4.800000) (7,2.400000) (8,1.200000)};
\end{axis}\end{tikzpicture}\end{minipage}
\caption{\textbf{Distribution of the number of options} in \textcolor{HSGcolorMagenta}{Human-Scene QA 5K} and \textcolor{HSGcolorBlue}{Human-Scene QA 1K}.
Subsampling questions to 1K does not change the distribution.
}
\label{fig:supp-option-counts}
\end{figure}
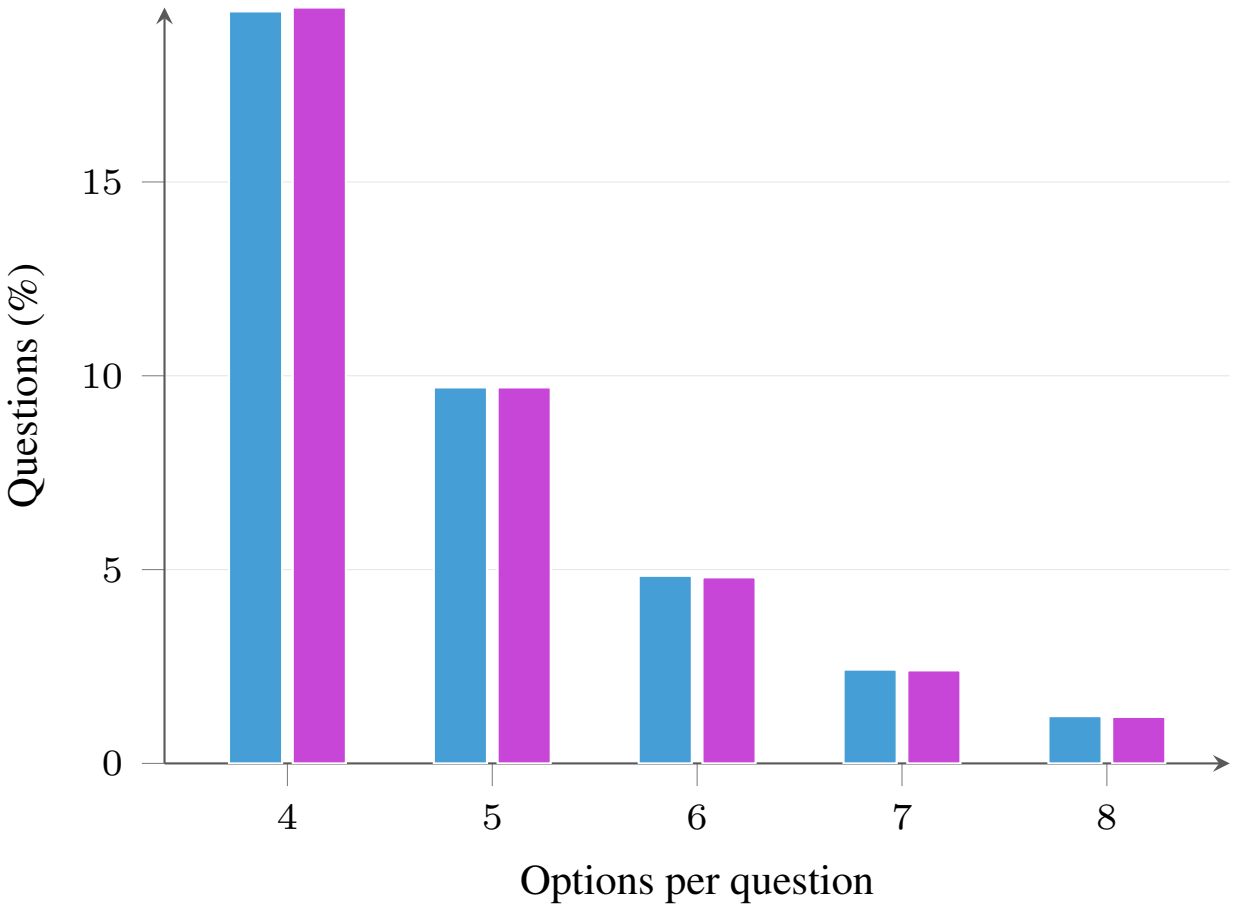
  \end{minipage}}

\section{Perception Pipeline}
\label{sec:supp-perception}

HSG construction has separate branches for static objects and articulated humans.
The inputs---synchronized videos and SLAM---are the same for both.
The resulting geometry and visual descriptions form the persistent graph.

\subsection{Overall Pipeline}
\label{sec:supp-pipeline-overview}

The pipeline takes RGB videos and SLAM outputs, standard inputs for smart glasses and robots.
The calibrated RGB streams provide the ego and exo views; SLAM provides metric camera trajectories and a sparse scene point cloud with its image observations.
Boxer~\cite{detone2026boxer} uses the semidense SLAM points and their calibrated observations to lift detections into 3D, while human perception uses the camera trajectories to align reconstructed bodies to the scene.
Both branches place their outputs in a shared metric frame.

Perception uses rectified images and runs at 5 Hz.
Smoothing and interpolation produce final articulated state at 30 Hz.
Static 3D boxes need no temporal interpolation.
The following subsections detail object consolidation and human tracking.

\subsection{3D Object Detection}
\label{sec:supp-object-detection}

OWLv2~\cite{minderer2023scaling} detects 2D objects, and Boxer estimates their 3D boxes using calibrated semidense SLAM evidence.
Temporal consolidation and DINO-assisted~\cite{simeoni2025dinov3} grouping merge repeated observations into persistent static objects.
\cref{fig:supp-object-pipeline} illustrates the three-stage object branch.

\input{figures/supplementary/object_pipeline}

We use OWLv2 base-patch16 ensemble at resolution 960 with a frozen 26-class vocabulary.
Detections require a 2D score greater than 0.25; per-class NMS suppresses overlap above 0.50 IoU.
The vocabulary covers household furniture, lighting, wall decorations, openings, plants, appliances, and electronics.
Semidense points require \texttt{dist\_std}$\leq0.05$ and \texttt{inv\_dist\_std}$\leq0.005$.

We use Boxer checkpoint \texttt{boxernet\_hw960in2x6d768-c88128f8}.
Raw 3D scores must be at least 0.30, and retained boxes receive the mean of their 2D and 3D scores.
Temporal tracks require at least eight hits.
Camera motion constrains scale, while the supplied metric SLAM frame provides consistent scale and gravity alignment.

Boxer produces many bounding boxes from each camera.
False positives are costly because HSG's size increases with the number of objects, and large object sets are challenging for a VLM to reason about.
We use DINO-assisted NMS to merge multi-view predictions and suppress false positives.

DINOv3 ViT-S16+ pools up to three $224\times224$ view crops per object.
Boxes connect when appearance cosine similarity is at least 0.75 and either yaw-box IoU is at least 0.35 or centre distance is at most 0.45 m.
We retain the highest-confidence box in each connected component.
Suppressing repeated boxes limits graph size and reduces ambiguity between referring phrases.

\subsubsection{3D Detection Performance}

We match eligible reference objects to predicted boxes one-to-one.
For each box pair, we assign the eight unordered corners and compute their RMS distance, normalized by the mean box diagonal.
Matches require normalized error at most 0.20.
The corner error is more robust than IoU to image crops caused by occlusions.

\begin{figure*}[!tp]\centering
\begin{tikzpicture}
\begin{axis}[scale only axis,width=\dimexpr\linewidth-82pt\relax,height=4.0cm,
      axis line style={black!65,thin},tick align=outside,
      tick label style={font=\fontsize{7}{8}\selectfont},
      scaled ticks=false,yticklabel style={/pgf/number format/fixed,/pgf/number format/precision=2},
      label style={font=\fontsize{8}{9}\selectfont},
      xmin=.4,xmax=30.6,xtick={1,...,30},
      legend style={draw=none,font=\fontsize{8}{9}\selectfont},clip=true,axis x line*=bottom,axis y line*=left,ymajorgrids,grid style={black!10,line width=.2pt},
ylabel={Normalized RMS},xlabel={Sequence ID (Table~\ref{tab:supp-cohort})},ymin=0,ymax=.20,ytick={0,.05,.10,.15,.20},
legend columns=2,legend style={at={(.5,1.04)},anchor=south,/tikz/every even column/.append style={column sep=14pt}}]
\addplot[ybar,area legend,legend image code/.code={\path[fill=HSGcolorBlue,draw=none] (0cm,-.1cm) rectangle (.3cm,.1cm);},bar width=8pt,fill=HSGcolorBlue,draw=none] coordinates {(1,0.04732315) (2,0.04613073) (3,0.04812177) (4,0.03899580) (5,0.04153829) (6,0.04431425) (7,0.04372065) (8,0.04051793) (9,0.04445205) (10,0.04779905) (11,0.09292811) (12,0.05891556) (13,0.04823888) (14,0.04080446) (15,0.02387342) (16,0.04027843) (17,0.09197642) (18,0.00937757) (19,0.05400209) (20,0.03649292) (21,0.04745461) (22,0.08133440) (23,0.08683024) (24,0.03191066) (25,0.03312767) (26,0.02782698) (27,0.02217650) (28,0.03043620) (29,0.03607883) (30,0.04292829)};
\addlegendentry{Median RMS}
\addlegendimage{HSGcolorMagentaMid,line width=.65pt,mark=*,mark size=1pt}
\addlegendentry{Eligible-object recall}
\end{axis}
\begin{axis}[scale only axis,width=\dimexpr\linewidth-82pt\relax,height=4.0cm,
      axis line style={black!65,thin},tick align=outside,
      tick label style={font=\fontsize{7}{8}\selectfont},
      scaled ticks=false,yticklabel style={/pgf/number format/fixed,/pgf/number format/precision=2},
      label style={font=\fontsize{8}{9}\selectfont},
      xmin=.4,xmax=30.6,xtick={1,...,30},
      legend style={draw=none,font=\fontsize{8}{9}\selectfont},clip=true,axis x line=none,axis y line*=right,ylabel={Recall (\%)},ymin=0,ymax=100,ytick={0,25,50,75,100},xtick=\empty,yticklabel style={/pgf/number format/precision=0}]
\addplot[color=HSGcolorMagentaMid,line width=.65pt,mark=*,mark size=1pt] coordinates {(1,100.00000000) (2,66.66666667) (3,66.66666667) (4,71.42857143) (5,100.00000000) (6,57.14285714) (7,16.66666667) (8,75.00000000) (9,33.33333333) (10,63.15789474) (11,69.23076923) (12,40.54054054) (13,50.00000000) (14,25.00000000) (15,33.33333333) (16,100.00000000) (17,50.00000000) (18,20.00000000) (19,88.88888889) (20,81.81818182) (21,42.85714286) (22,60.00000000) (23,100.00000000) (24,55.55555556) (25,45.00000000) (26,75.00000000) (27,87.50000000) (28,57.14285714) (29,38.88888889) (30,57.14285714)};
\end{axis}\end{tikzpicture}
\caption{\textbf{3D object detection performance} across 30 sequences.
Sequence IDs use the alphabetical order in Table~\ref{tab:supp-cohort}.\\
\textcolor{HSGcolorBlue}{Bars (left)}: per-sequence median unordered-corner RMS normalized by mean box diagonal, over accepted matches with error $\leq0.20$.\\
\textcolor{HSGcolorMagentaMid}{Line (right)}: eligible-object recall; 185/344 objects matched overall (53.8\%).
Low RMS means that once detected, the accuracy is high.
Large variance in recall is causing the most problems.
Qualitative examples in \cref{fig:supp-3d-detection-viewers}.
}
\label{fig:supp-object-perception}
\end{figure*}
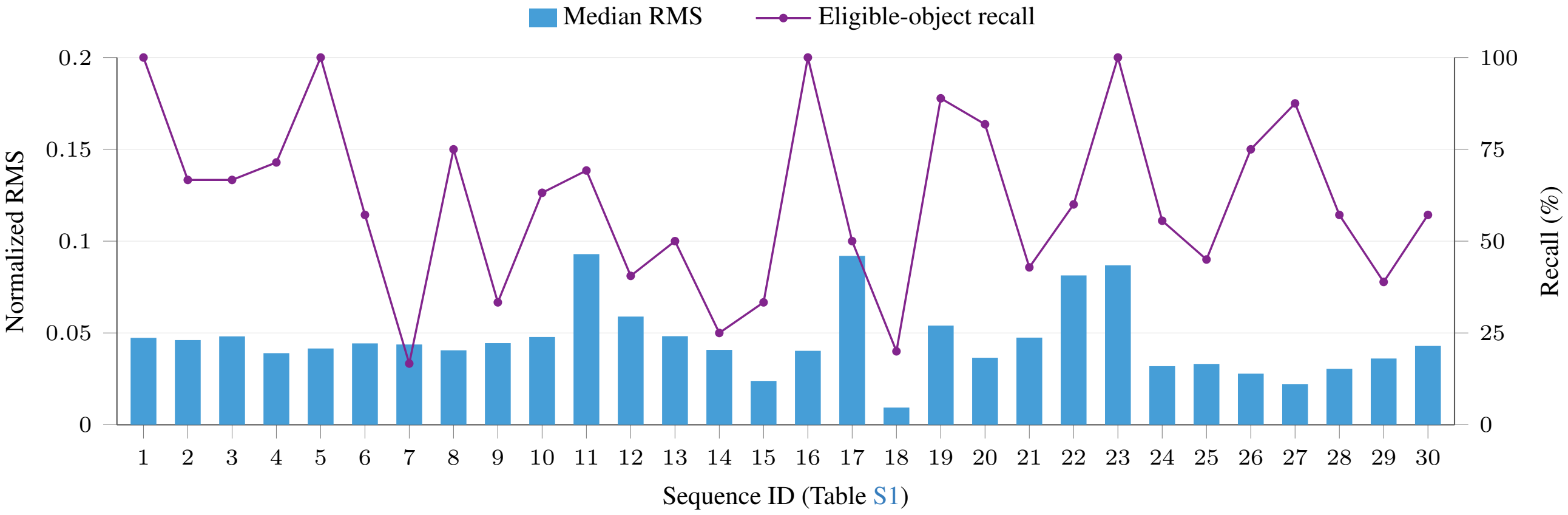

Recall is 185/344, or 53.78\% (\cref{fig:supp-object-perception}).
Per-sequence median and P90 errors use accepted matches; unmatched targets have undefined error.

\begin{figure*}[p]
\centering
\begin{minipage}[c][0.94\textheight][s]{\textwidth}
\centering
\vfill
\begin{subfigure}[t]{0.475\textwidth}
\centering
\parbox[c][0.32\textheight][c]{\linewidth}{%
\includegraphics[width=\linewidth,height=0.32\textheight,keepaspectratio]{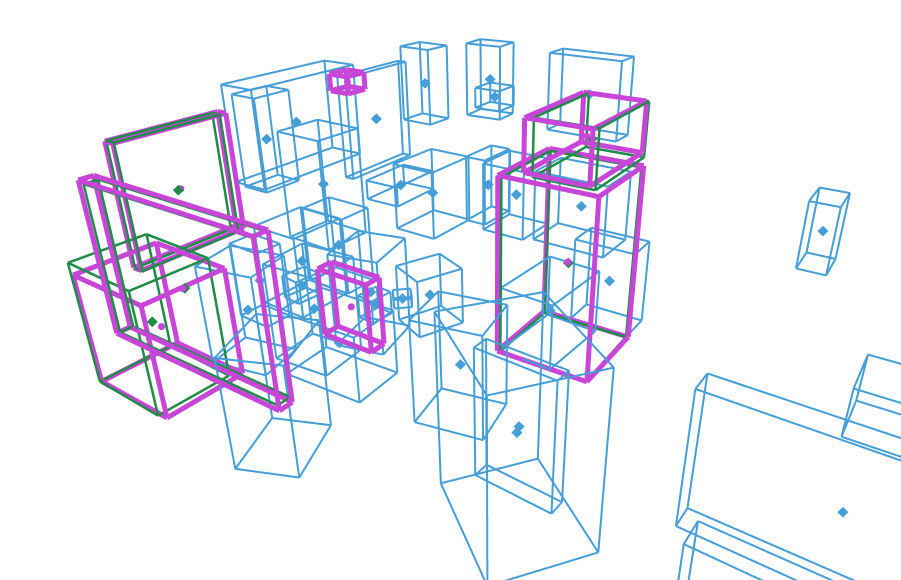}}
\caption{Anthony Perez \smaller{(bkj751)}}
\label{fig:supp-3d-detection-seq1}
\end{subfigure}\hfill
\begin{subfigure}[t]{0.475\textwidth}
\centering
\parbox[c][0.32\textheight][c]{\linewidth}{%
\includegraphics[width=\linewidth,height=0.32\textheight,keepaspectratio]{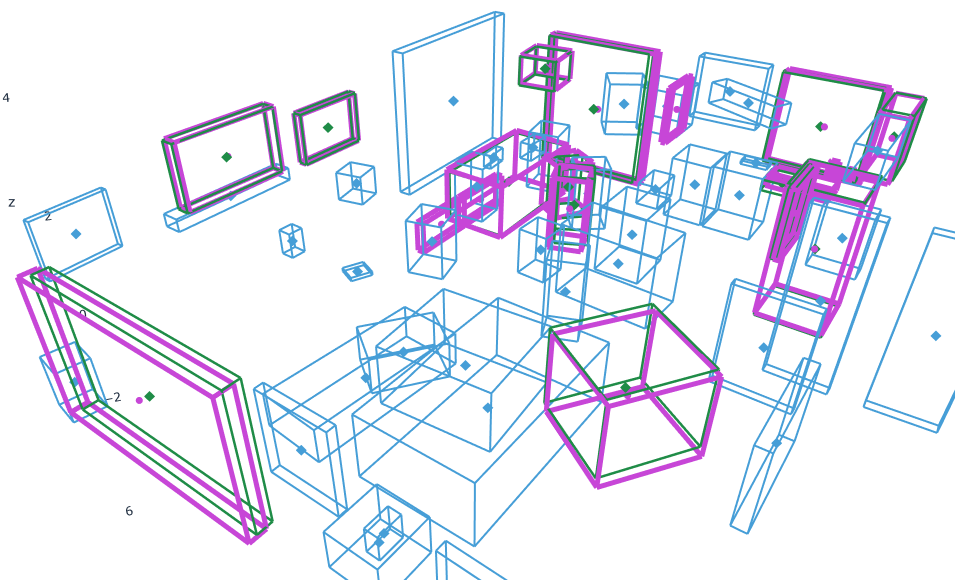}}
\caption{Alison Riddle \smaller{(ayav9z)}}
\label{fig:supp-3d-detection-seq2}
\end{subfigure}

\vfill
\begin{subfigure}[t]{0.475\textwidth}
\centering
\parbox[c][0.32\textheight][c]{\linewidth}{%
\includegraphics[width=\linewidth,height=0.32\textheight,keepaspectratio]{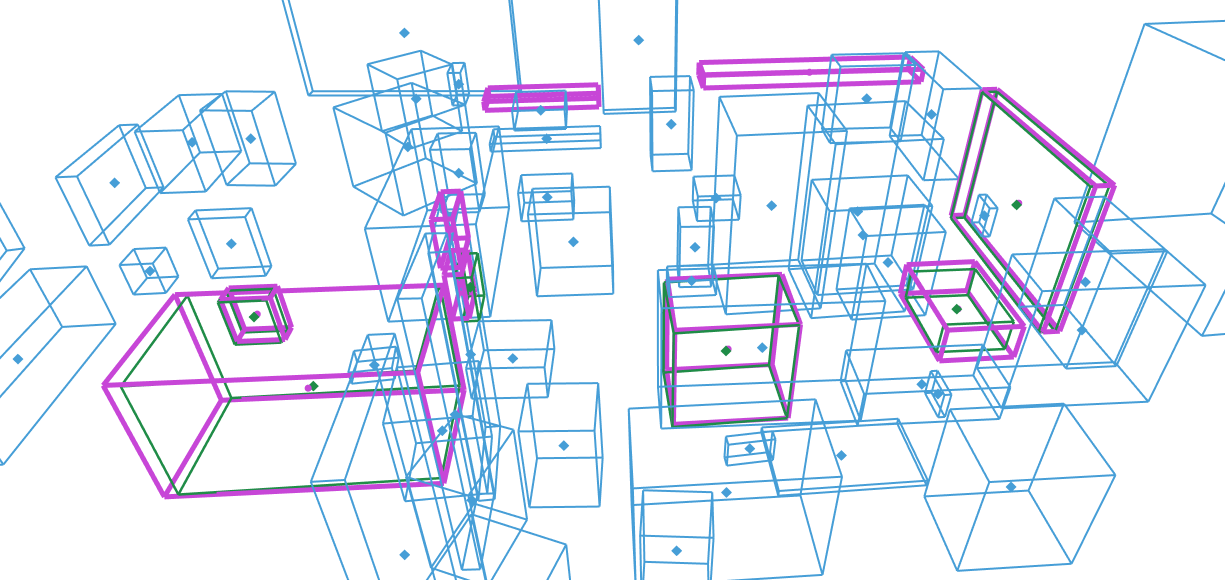}}
\caption{Alan Burns \smaller{(zch0c7)}}
\label{fig:supp-3d-detection-seq3}
\end{subfigure}\hfill
\begin{subfigure}[t]{0.475\textwidth}
\centering
\parbox[c][0.32\textheight][c]{\linewidth}{%
\includegraphics[width=\linewidth,height=0.32\textheight,keepaspectratio]{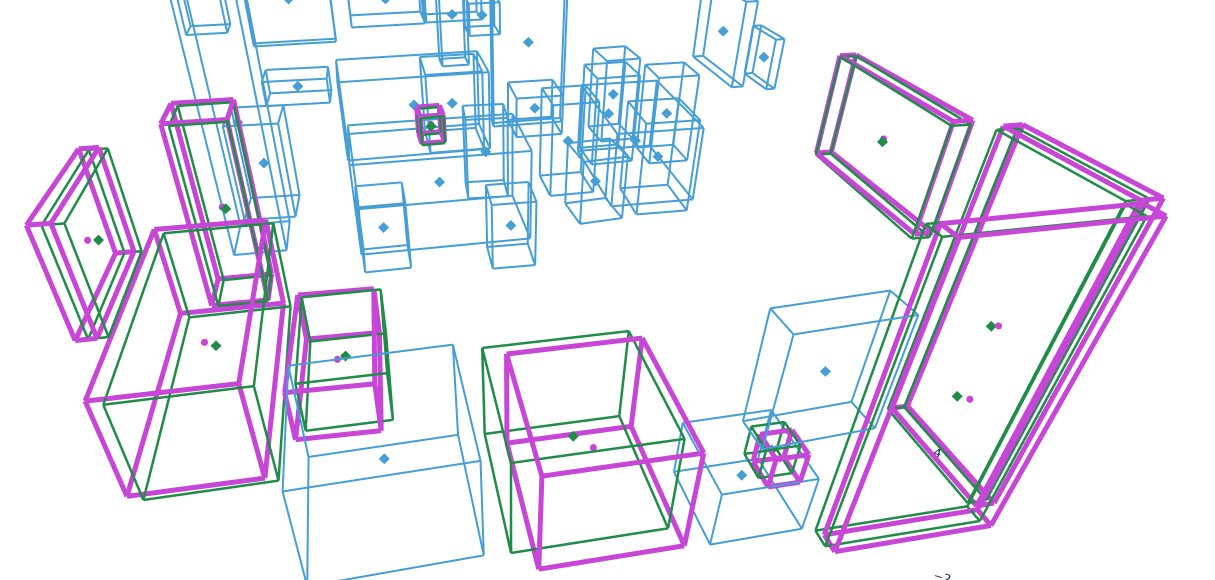}}
\caption{Aimee Davis \smaller{(63lfeb)}}
\label{fig:supp-3d-detection-seq4}
\end{subfigure}
\vfill
\caption{\textbf{Random qualitative examples of 3D detection.}
\textcolor{HSGcolorMagenta}{GT bounding boxes} (only those eligible for QA generation), \textcolor{HSGcolorGreen}{detections assigned to GT}, and other \textcolor{HSGcolorBlue}{detected bounding boxes}.
The first four sequences in alphabetical order.\\
The biggest problem is recall.
For detected objects, 3D bounding box localization accuracy is almost perfect.
}
\label{fig:supp-3d-detection-viewers}
\end{minipage}
\end{figure*}

The per-sequence comparison in \cref{fig:supp-object-perception} shows that detected objects have very good localization accuracy.
Recall is the main problem and varies substantially across sequences.
Qualitative examples are shown in \cref{fig:supp-3d-detection-viewers}.

\subsection{Human 3D Pose Estimation}
\label{sec:supp-human-pose}

We detect and reconstruct bodies, merge corresponding multi-view detections, and align them to the scene.
We then form short tracklets using time and location constraints.
We merge tracklets associated with each known camera pose into one camera-wearing track.
We merge the remaining tracklets using motion and appearance.
Smoothing and interpolation produce 30 Hz tracks.
\cref{fig:supp-human-pipeline} illustrates reconstruction and alignment.

\input{figures/supplementary/human_pipeline}

SAM3.1~\cite{carion2025sam3segmentconcepts} detects ``person'' at confidence 0.4, with at most eight people per frame.
SAM-3D-Body's~\cite{yang2026sam3dbody} DINOv3/MHR~\cite{mhr} reconstruction uses the official MHR-to-SMPL~\cite{smpl} correspondence to produce 22 query joints.

Although SAM-3D-Body's predictions are metric, we found that their human--scene (H-S) alignment is noisy.
Therefore, we align the predicted skeletons along the optical axis, preserving joint reprojection to the image.

Calibrated Aria camera-to-head geometry defines the head target.
We associate the nearest head within 0.30 m, with stable detection-ID ties, and scale about the exo camera.
Known camera poses associate detected skeletons with the people carrying the ego and exo cameras.
This method for H-S alignment uses the fact that Aria glasses are worn on the head.

For people without Aria glasses and therefore without a known head pose, we align skeletons using predicted depth.
Pi3X~\cite{wang2025pi} estimates depth and body scale without a usable head target, then aligns predicted mesh vertices with predicted depth.
Pi3X uses a 518 px input, confidence above 0.1, at least 20 correspondences, six robust-fit iterations, a 0.70 inlier quantile, and an inlier fraction of at least 0.25.

We compare these two methods in \cref{fig:supp-human-perception}.
Camera-pose alignment performs significantly better, so we use it when the person wears the glasses.

To merge multi-view predictions, we match paired views one-to-one within 3.3 body units, normalized by mean body scale.
Body scale is the median valid bone length.
Temporal endpoints must share a camera; gaps of 1--4 samples allow 2.4/3.7/4.8/6.0 body units, respectively.
Short tracklets span at least 1 s.
These strict rules ensure stable tracklets with multi-view predictions merged into the same coordinate frame.

To form full-sequence tracks, we merge tracklets of the same person into one track.
Tracklets associated with the same known camera pose merge into a single camera-wearing track, one per camera.
Camera-assisted tracking is necessary because two people may look almost identical in motion-capture suits with blurred faces.
We merge the remaining tracklets using time, location, and DINO appearance, without GT skeletons.
Overlapping duplicates require DINO similarity at least 0.90 and median distance at most 0.30 m.
Remaining joins require similarity at least 0.85, spatial distance at most 1 m, and a gap at most 960 s.
Final tracks require at least 10 s of observed support and a 10 s span.

To reduce prediction noise, we smooth predicted poses over time and then interpolate from 5 Hz to 30 Hz to obtain per-frame predictions.
Robust local quadratic smoothing mixes 0.35 original and 0.65 predicted geometry, with corrections limited to 5 cm.
Cubic Hermite interpolation fills gaps up to 3 s at 30 Hz; longer gaps and edge extrapolation remain unknown.
Camera alignment preserves validity and retains the corresponding depth-aligned estimate where a supported sample cannot be aligned through the camera.

\subsubsection{Human Pose Estimation Performance}
\begin{figure*}[!tp]\centering
\begin{tikzpicture}
\begin{axis}[scale only axis,width=\dimexpr\linewidth-82pt\relax,height=4.0cm,
      axis line style={black!65,thin},tick align=outside,
      tick label style={font=\fontsize{7}{8}\selectfont},
      scaled ticks=false,yticklabel style={/pgf/number format/fixed,/pgf/number format/precision=2},
      label style={font=\fontsize{8}{9}\selectfont},
      xmin=.4,xmax=30.6,xtick={1,...,30},
      legend style={draw=none,font=\fontsize{8}{9}\selectfont},clip=true,axis x line*=bottom,axis y line*=left,ymajorgrids,grid style={black!10,line width=.2pt},ybar=0pt,bar width=3pt,
ylabel={Pose error (mm)},xlabel={Sequence ID (Table~\ref{tab:supp-cohort})},ymin=0,ymax=400,legend columns=4,legend style={at={(.5,1.04)},anchor=south,/tikz/every even column/.append style={column sep=10pt}}]
\addplot[area legend,legend image code/.code={\path[fill=HSGcolorMagentaLight,draw=none] (0cm,-.1cm) rectangle (.3cm,.1cm);},fill=HSGcolorMagentaLight,draw=none] coordinates {(1,138.74990657) (2,156.87120647) (3,229.64078279) (4,188.84663753) (5,349.06478007) (6,149.37017100) (7,174.74905209) (8,283.96061061) (9,121.83195934) (10,334.33535893) (11,281.73733523) (12,138.29800653) (13,186.52413274) (14,221.13110916) (15,268.59854987) (16,266.14265341) (17,271.62188206) (18,150.82698390) (19,198.44244907) (20,166.00857308) (21,218.71468844) (22,183.21365542) (23,237.94534158) (24,165.60850803) (25,186.56510449) (26,317.75867270) (27,227.81980784) (28,326.48996318) (29,213.68851739) (30,147.85907464)};
\addlegendentry{MPJPE: depth alignment}
\addplot[area legend,legend image code/.code={\path[fill=HSGcolorMagentaMid,draw=none] (0cm,-.1cm) rectangle (.3cm,.1cm);},fill=HSGcolorMagentaMid,draw=none] coordinates {(1,124.55130062) (2,139.93944225) (3,186.86803798) (4,194.09970432) (5,331.99632044) (6,127.55760507) (7,127.08279546) (8,109.30203876) (9,94.17263383) (10,126.96166006) (11,105.77597964) (12,112.81970365) (13,161.42998384) (14,157.74740570) (15,163.18135193) (16,134.88192037) (17,123.90108691) (18,88.47464057) (19,183.61364351) (20,132.56932874) (21,186.13403777) (22,147.31784721) (23,124.49226017) (24,115.58283943) (25,145.56529673) (26,173.01099463) (27,161.85133152) (28,102.35206602) (29,125.70132634) (30,90.75519394)};
\addlegendentry{MPJPE: camera alignment}
\addplot[area legend,legend image code/.code={\path[fill=HSGcolorBlue,draw=none] (0cm,-.1cm) rectangle (.3cm,.1cm);},fill=HSGcolorBlue,draw=none] coordinates {(1,45.43566189) (2,49.49500951) (3,80.16946743) (4,81.68689717) (5,169.67896310) (6,44.84043773) (7,48.85051592) (8,47.27656309) (9,42.71477627) (10,48.13140268) (11,45.81751061) (12,53.57771229) (13,76.80418227) (14,52.81740501) (15,59.95420322) (16,59.86019518) (17,56.41218797) (18,44.94020522) (19,60.50699678) (20,54.76864912) (21,81.62724804) (22,95.03526674) (23,54.85274469) (24,50.11852587) (25,53.30953419) (26,54.81000645) (27,57.78030871) (28,53.91511411) (29,51.49764003) (30,43.29169048)};
\addlegendentry{PA-MPJPE}
\addlegendimage{line legend,solid,HSGcolorBlueDark,line width=.65pt,mark=*,mark size=1pt}
\addlegendentry{Pose coverage}
\end{axis}
\begin{axis}[scale only axis,width=\dimexpr\linewidth-82pt\relax,height=4.0cm,
      axis line style={black!65,thin},tick align=outside,
      tick label style={font=\fontsize{7}{8}\selectfont},
      scaled ticks=false,yticklabel style={/pgf/number format/fixed,/pgf/number format/precision=2},
      label style={font=\fontsize{8}{9}\selectfont},
      xmin=.4,xmax=30.6,xtick={1,...,30},
      legend style={draw=none,font=\fontsize{8}{9}\selectfont},clip=true,axis x line=none,axis y line*=right,ylabel={Pose coverage (\%)},ymin=0,ymax=100,ytick={0,25,50,75,100},xtick=\empty,yticklabel style={/pgf/number format/precision=0}]
\addplot[color=HSGcolorBlueDark,line width=.65pt,mark=*,mark size=1pt] coordinates {(1,98.01028145) (2,94.44031866) (3,93.95850946) (4,99.55254906) (5,87.58653529) (6,88.82430553) (7,88.11721769) (8,98.73079974) (9,94.45880395) (10,87.85505395) (11,81.77360560) (12,99.98992883) (13,100.00000000) (14,93.45361764) (15,53.21966814) (16,98.08917197) (17,48.54567800) (18,98.56376660) (19,79.26696024) (20,91.37999352) (21,99.39815822) (22,99.63363140) (23,92.38393502) (24,95.48639736) (25,96.59335616) (26,96.37092406) (27,94.16356011) (28,56.78037986) (29,94.45636498) (30,99.98517805)};
\end{axis}\end{tikzpicture}
\caption{\textbf{Human pose estimation performance} across 30 sequences.
Sequence IDs use the alphabetical order in \cref{tab:supp-cohort}.
Bars (left): MPJPE with \textcolor{HSGcolorMagentaLight}{Pi3X~\cite{wang2025pi} depth alignment} and \textcolor{HSGcolorMagentaMid}{camera alignment} used by HSG, and \textcolor{HSGcolorBlue}{PA-MPJPE}.
\textcolor{HSGcolorBlueDark}{The thin line (right)} shows pose coverage.
\textcolor{HSGcolorMagentaMid}{Camera-aligned poses} significantly reduce human-scene alignment error compared to \textcolor{HSGcolorMagentaLight}{Pi3X-aligned poses}.
\textcolor{HSGcolorBlue}{PA-MPJPE} gives a lower bound on human-scene alignment.
The remaining error is caused by wrong pose estimates by SAM-3D-Body~\cite{yang2026sam3dbody}.
}
\label{fig:supp-human-perception}
\end{figure*}
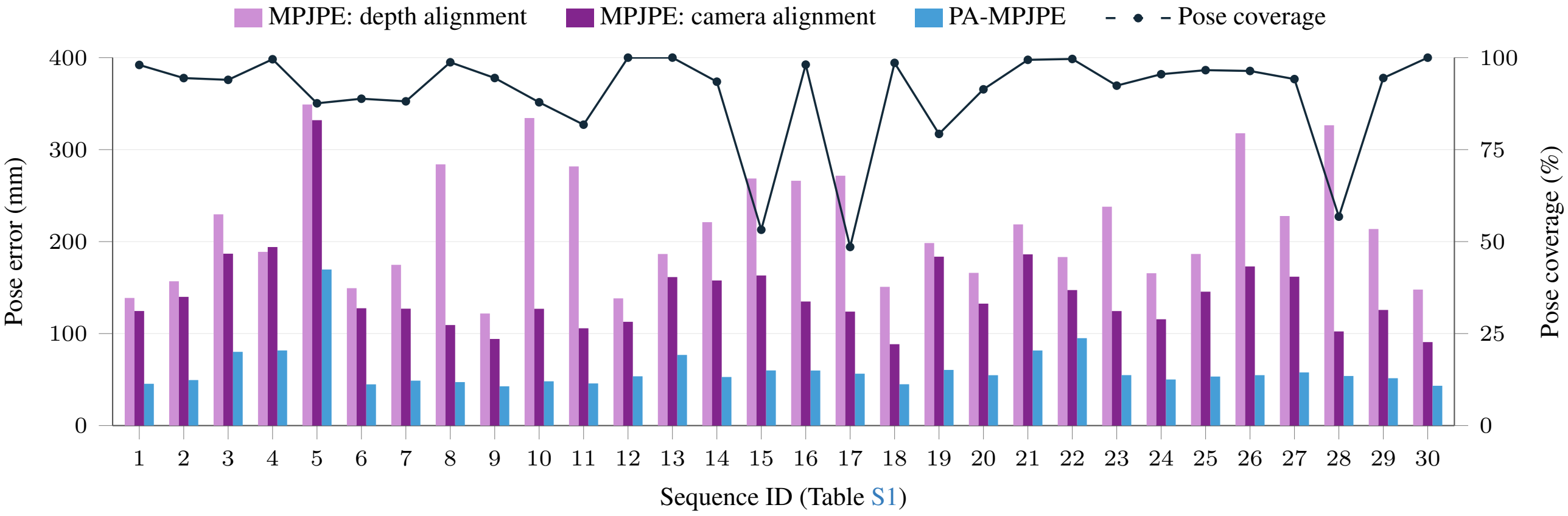

We measure HPE performance in \cref{fig:supp-human-perception}.
We compare standard pose estimation metrics (MPJPE and PA-MPJPE) using depth-aligned and camera-aligned skeletons and pose coverage.
Pose coverage is the fraction of frames with a valid pose prediction.
MPJPE is measured only on poses with valid predictions.

Camera-aligned skeletons are better aligned with the scene than depth-aligned skeletons because depth predictions are noisy.
PA-MPJPE gives a lower bound on pose error under perfect H-S alignment, as it aligns each skeleton with the ground truth in each frame.
PA-MPJPE is below 10 cm for most sequences.
The remaining error is caused by incorrect SAM-3D-Body estimates.

\subsection{Descriptions}
\label{sec:supp-perception-descriptions}

Predicted objects and tracks receive persistent visual descriptions using the multi-view process in \cref{sec:supp-object-descriptions}.
Here, marked targets are predicted objects or tracked people.
Object descriptions use Luna at temperature 1 with up to five views.
Person descriptions use the targeted-person prompt at temperature 0.

Description errors can obstruct entity grounding even with accurate geometry.
In the main paper's ablations, A6 supplies GT geometry with redescribed identities; A7 additionally gives the intended entity IDs.
A7 retains the ordinary tool menu, so the agent must still select the geometric query.
Their difference isolates the burden of resolving referring phrases before measurement.

Live open-vocabulary lookup could revisit frames when a description is ambiguous.
It would require retaining video and performing additional visual processing during QA.
HSG instead queries persistent descriptions and geometry.

\section{HSG Details}
\label{sec:supp-hsg}

HSG stores static oriented object boxes and visual descriptions, articulated humans, and their geometric links.
Human state includes pelvis-relative joints, world placement, head direction, and appearance.
Static links describe object--object geometry; dynamic links describe body--object distances, directions, and closest joints over time.
Body signals and supported episodes provide measurements and temporal summaries.
Validity marks unsupported instants and windows as unknown.
\cref{tab:supp-memory} summarizes the stored components and their query meaning.

\subsection{Virtual Human Nodes}
\label{sec:supp-virtual-humans}

A virtual human node combines a supported source body with an explicit hypothetical edit.
The agent creates the temporary state on demand and recomputes affected relations.
Location edits translate the body toward or away from an object while preserving articulation and orientation.
Orientation edits rotate facing and joint geometry about the pelvis while preserving body proportions.
Shape edits change target body measurements; pose edits change articulation while retaining the source shape and placement convention.
The source state remains available.

For shape requests, the VLM converts the description into target measurements relative to the source body.
Finite differences of SMPL~\cite{smpl} shape coefficients estimate the measurement Jacobian.
Damped Gauss--Newton updates reduce target residuals, with regularization toward the source shape.
We regenerate and remeasure the body after each update.

For pose edits, the VLM specifies joint-angle and normalized body-distance constraints.
It separates pose-defining constraints from secondary preferences and sends an edit instruction to UniPose~\cite{UniPose}.
We measure the candidate and express remaining deviations as corrective text for the next edit.
The loop retains the best candidate.

Pose specification uses VLM temperature 0.
Edited major joints allow an error of 15 degrees, torso tilt allows 10 degrees, and normalized distances allow 0.10 of the relevant body scale.
We stop when all pose-defining constraints pass or after 10 iterations.
Equal-quality candidates use the earliest step; if no candidate remains, we regenerate the pose.

We transfer the edited posture to the source body proportions and frame, preserve horizontal placement, align pelvis rotation, and adjust the $z$ coordinate to place the body on the floor.
Queries then recompute surface distances and head-relative directions.
All virtual humans undergo proximity and collision checks against known objects using the represented body and object geometry.
These geometric checks do not impose anatomical realism or motion feasibility.
\cref{fig:supp-virtual-edits} illustrates two height edits and two yoga poses.

\suppFloatGroup{%
  \begin{table*}[!tp]
\suppTableSetup
\begin{tabularx}{\linewidth}{@{}>{\raggedright\arraybackslash}p{.18\linewidth} >{\raggedright\arraybackslash}X >{\raggedright\arraybackslash}X@{}}
Component & Stored state & Meaning for queries \\
\midrule
Objects & Static oriented boxes and visual descriptions & Shape, placement, and object--object distances \\
Humans & Appearance, pelvis-relative joints, world placement, head direction & Body measurements, joint positions, and facing \\
Object links & Oriented geometric relations between static boxes & Box-surface distance and relative placement \\
Human--object links & Distances, directions, and closest joints over time & Proximity, clearance, and temporal extrema \\
Timeline / support & 30 Hz articulated state and validity & Valid instants/windows and explicit unknown gaps \\
Body signals & Articulated measurements and supported episodes & Measurement values and temporal summaries \\
Virtual humans & Temporary edited geometry and source state & Counterfactual queries after a specified change \\
\end{tabularx}
\caption{\textbf{Stored HSG components and query meaning.}
Geometry and validity follow the same measurement contracts as the questions.
}
\label{tab:supp-memory}
\end{table*}

  \vspace{4pt}
  \begin{figure*}[t]
\vspace{5em}
\centering
\captionsetup[subfigure]{font=small,skip=3pt}
\begin{subfigure}[t]{.22\linewidth}
\centering
\includegraphics[width=\linewidth,height=3.0cm,keepaspectratio]{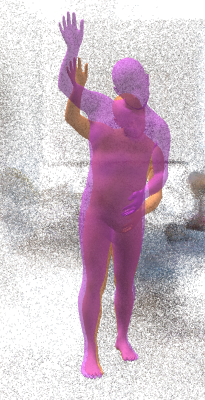}
\caption{15\,cm shorter}
\end{subfigure}\hfill
\begin{subfigure}[t]{.22\linewidth}
\centering
\includegraphics[width=\linewidth,height=3.0cm,keepaspectratio]{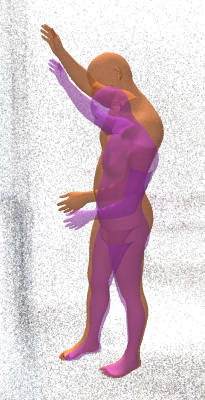}
\caption{15\,cm taller}
\end{subfigure}\hfill
\begin{subfigure}[t]{.22\linewidth}
\centering
\includegraphics[width=\linewidth,height=3.0cm,keepaspectratio]{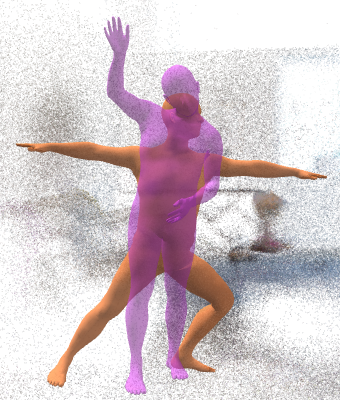}
\caption{Warrior pose (yoga)}
\end{subfigure}\hfill
\begin{subfigure}[t]{.22\linewidth}
\centering
\includegraphics[width=\linewidth,height=3.0cm,keepaspectratio]{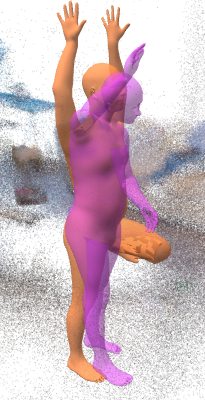}
\caption{Tree pose (yoga)}
\end{subfigure}
\caption{\textbf{Virtual body shapes and poses.}
The same \textcolor{HSGcolorMagenta}{source pose} is transformed into \textcolor{HSGcolorOrange}{a virtual body} in each panel.
Each virtual body is rotationally aligned with the source pelvis and translated along $z$ to rest on the floor.
Pelvis alignment can change head orientation, as in the warrior pose.
Changing height also changes reach.
}
\label{fig:supp-virtual-edits}
\end{figure*}

  \vspace{4pt}
  \begin{table*}[!tp]
\vspace{5em}
\ifdefined\XeTeXversion\renewcommand{\ttdefault}{lmtt}\fi
\suppTableSetup
\begin{tabularx}{\linewidth}{@{}>{\raggedright\arraybackslash}X | >{\raggedright\arraybackslash}X@{}}
Function & Function \\
\midrule
\texttt{inspect graph} & \texttt{joint object distance summary} \\
\texttt{list objects} & \texttt{joint trajectory} \\
\texttt{object visual profile} & \texttt{body measurement at time} \\
\texttt{list object visual profiles} & \texttt{body measurement extremum} \\
\texttt{person visual profile} & \texttt{head object alignment} \\
\texttt{list person visual profiles} & \texttt{proximity episodes} \\
\texttt{object geometry} & \texttt{relation episodes} \\
\texttt{object pair relation} & \texttt{create virtual object} \\
\texttt{person object at time} & \texttt{translate virtual object} \\
\texttt{person object distance summary} & \texttt{create virtual human} \\
\texttt{joint at time} & \texttt{list virtual nodes} \\
\texttt{closest joint at time} & \texttt{remove virtual node} \\
\texttt{closest joint in window} &  \\
\end{tabularx}
\caption{\textbf{Complete HSG query and editing interface: 25 tools.}
Temporal queries retain validity and explicit unknown support; virtual states persist only within the current question.
}
\label{tab:supp-tools}
\end{table*}
}

\subsection{Complete Tools and Agentic Interface}
\label{sec:supp-tools}

The agent has 25 tools for inspecting identities, measuring geometry, summarizing time, and managing virtual states (\cref{tab:supp-tools}).
Inspection tools return graph capabilities and visual profiles.
Measurement tools return positions, distances, directions, extrema, and supported episodes.
Editing tools create, list, translate, and remove temporary nodes.
They support virtual objects as well as virtual humans; the benchmark's virtual-question schemas evaluate edits to humans.

The agent receives the public question, options, and time scope, together with graph descriptions and tool results.
Reference answers and scoring bounds are hidden.
It alternates reasoning with at most 10 tool-capable turns and four calls per turn, then must answer or abstain.
HSG receives no initial RGB or image-retrieval tool.
Temporary virtual states persist only within the current question.

Luna uses medium reasoning, temperature 1, a 4,096-token completion limit, and an estimated text budget of 32,768 tokens.
Tool results are limited to 12,000 bytes; list endpoints paginate.
Invalid arguments and unavailable geometry return explicit errors or unknowns.
The final response may answer or abstain and follows the deterministic contract in \cref{sec:supp-scoring}.

\subsection{Compression Details}
\label{sec:supp-compression}

Let $S$ be the 95th percentile of pairwise object-centre distances.
Object clustering uses a threshold of $0.15S$, and detailed body--object links use a near/far cutoff $C=0.5S$.
For each interval above $C$, we store its boundaries, original maximum, and the first timestamp attaining that maximum.
Reconstruction returns $C$ elsewhere in the interval.
A query excluding the retained maximum cannot recover the original far distances.

Quantization levels start at zero and increase by $\max(0.001\,\mathrm{m},0.01q)$, where $q$ is the previous level, up to $C$.
We select the nearest level, choosing the lower level on ties.
Nearby interactions receive finer steps; clipping removes detail from far distances.
There is no global millimetre reconstruction bound.

We encode retained temporal signals in 300-frame blocks using LZMA~\cite{lzma} preset 3.
Queries decode only the required blocks.
This encoding is lossless after thresholding and quantization.

\section{Detailed Evaluations}
\label{sec:supp-evaluation}

We examine capability profiles, sequence composition, and model scaling on the fixed Human-Scene QA 1K subset, and individual-sequence accuracy on Human-Scene QA 5K.
Both sets cover all 30 sequences.

\subsection{Per-Schema and Meta-Schema Results}
\label{sec:supp-schema-results}

In \cref{fig:supp-radar-ablation}, we compare Luna frame-retrieval and HSG agents with ablations A3 (GT humans), A5 (GT objects), and A6 (GT geometry with redescribed identities) on Human-Scene QA 1K.
Overall accuracies are 20.3, 28.2, 41.5, 48.4, 72.9\%, respectively.

Unsurprisingly, ablation A3 improves human kinematics the most, while A5 improves object-centric questions.

In \cref{fig:supp-radar-models}, the model comparison pairs Luna and Gemini 3.8 Flash with retrieval and HSG.
The two HSG agents have similar performance and outperform the corresponding frame-retrieval agents.
HSG improves the most on human-related questions.

\subsection{Per-Sequence Results}
\label{sec:supp-sequence-results}

In \cref{fig:supp-sequence-permutations}, we accumulate all questions in each prefix of 100 random sequence permutations.
For lengths 1--30, we report mean pooled accuracy and standard deviation across orders.
Predictions remain fixed, so spread measures sequence composition.
At 30 sequences, all orders contain the same questions and spread is by design zero.

The Human-Scene QA 1K comparison includes Luna, Gemini, and GLM with retrieval and HSG.
HSG improves performance for all models consistently across sequences.

The detailed per-sequence analysis in \cref{fig:supp-sequence-pairs} instead compares the frame-retrieval agent with HSG on all 5,000 questions of Human-Scene QA 5K.
Although HSG's performance varies more by sequence, it rarely underperforms frame retrieval, and then only by a small margin.
High variance between sequences also reflects differences in sequence difficulty.
Since each sequence has only about 167 questions, we should not put too much weight on per-sequence performance but evaluate agents on larger datasets.
The stability experiments in the main paper also show that per-sequence question count is insufficient for stable evaluation.

Sequence diversity is especially important for stable comparisons: adding more questions from a narrow set of recordings does not replace broader sequence coverage.

\suppFloatGroup{%
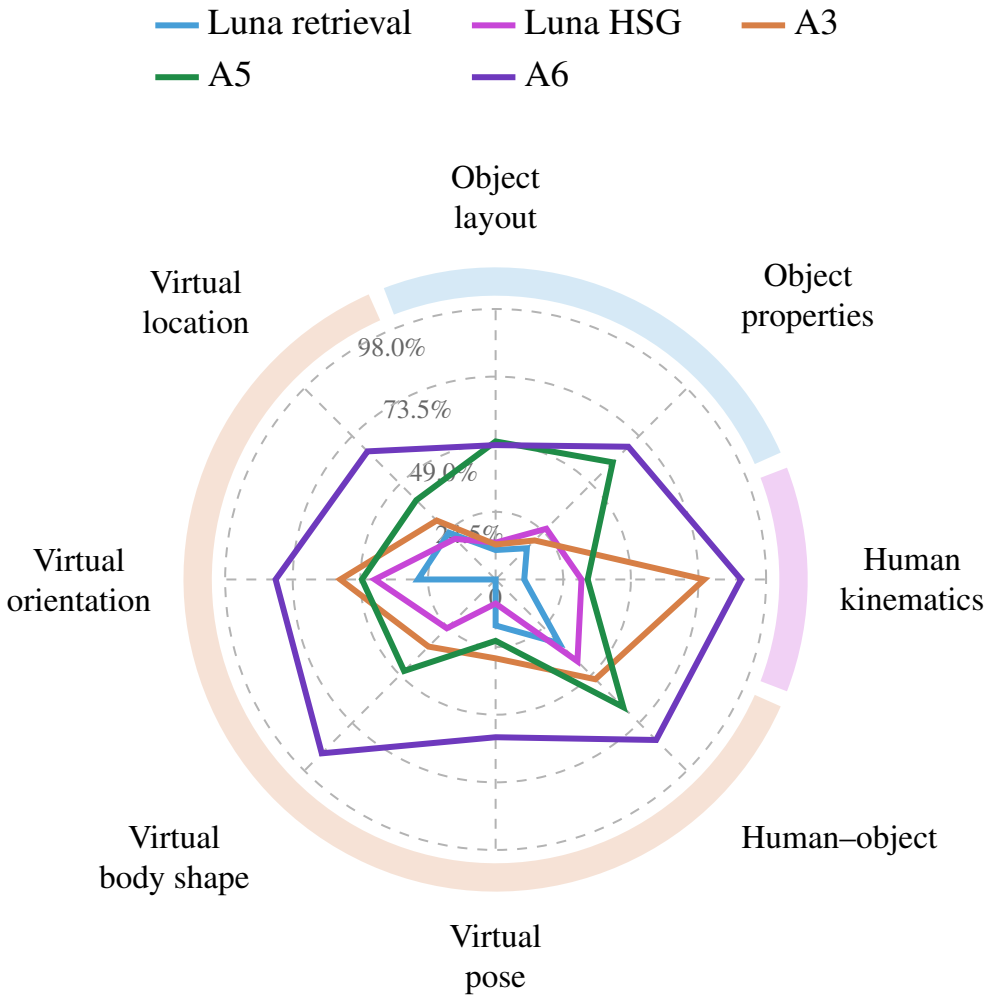
\begin{figure*}[t]\centering
\def\suppRadarPair{1}
\begin{minipage}[t]{.48\linewidth}\vspace{0pt}
\ifdefined\suppRadarPair\else\begin{figure}[!htbp]\fi\centering
\resizebox{\linewidth}{!}{\begin{tikzpicture}
\tikzset{every node/.style={font=\normalfont\fontsize{5}{6}\selectfont}}
\path[use as bounding box] (-3.35,-2.50) rectangle (3.35,2.90);
\begin{scope}[yshift=-.35cm]
\path[fill=HSGcolorBlue,fill opacity=0.22,draw=none] (111:1.65) arc[start angle=111,end angle=24,radius=1.65] -- (24:1.5) arc[start angle=24,end angle=111,radius=1.5] -- cycle;
\path[fill=HSGcolorMagenta,fill opacity=0.25,draw=none] (21:1.65) arc[start angle=21,end angle=-21,radius=1.65] -- (-21:1.5) arc[start angle=-21,end angle=21,radius=1.5] -- cycle;
\path[fill=HSGcolorOrange,fill opacity=0.22,draw=none] (-24:1.65) arc[start angle=-24,end angle=-246,radius=1.65] -- (-246:1.5) arc[start angle=-246,end angle=-24,radius=1.5] -- cycle;
\node[font=\normalfont\fontsize{4}{5}\selectfont,text=black!60,anchor=north,yshift=-.6pt,inner sep=.4pt] at (112.5:0.3575) {24.5\%};
\node[font=\normalfont\fontsize{4}{5}\selectfont,text=black!60,anchor=north,yshift=-.6pt,inner sep=.4pt] at (112.5:0.715) {49.0\%};
\node[font=\normalfont\fontsize{4}{5}\selectfont,text=black!60,anchor=north,yshift=-.6pt,inner sep=.4pt] at (112.5:1.0725) {73.5\%};
\node[font=\normalfont\fontsize{4}{5}\selectfont,text=black!60,anchor=north,yshift=-.6pt,inner sep=.4pt] at (112.5:1.43) {98.0\%};
\node[font=\normalfont\fontsize{4}{5}\selectfont,text=black!60,anchor=north,yshift=-.6pt,inner sep=.4pt] at (0,0) {0};
\draw[black!30,line width=.3pt,dash pattern=on 1.5pt off 1.5pt] (0,0) circle (0.3575);
\draw[black!30,line width=.3pt,dash pattern=on 1.5pt off 1.5pt] (0,0) circle (0.715);
\draw[black!30,line width=.3pt,dash pattern=on 1.5pt off 1.5pt] (0,0) circle (1.0725);
\draw[black!30,line width=.3pt,dash pattern=on 1.5pt off 1.5pt] (0,0) circle (1.43);
\draw[black!30,line width=.3pt,dash pattern=on 1.5pt off 1.5pt] (0,0) -- (90:1.43);
\node[align=center,anchor=south,inner sep=1pt] at (90:1.7799999999999998) {Object\\layout};
\draw[black!30,line width=.3pt,dash pattern=on 1.5pt off 1.5pt] (0,0) -- (45:1.43);
\node[align=center,anchor=south west,inner sep=1pt] at (45:1.7799999999999998) {Object\\properties};
\draw[black!30,line width=.3pt,dash pattern=on 1.5pt off 1.5pt] (0,0) -- (0:1.43);
\node[align=center,anchor=west,inner sep=1pt] at (0:1.7799999999999998) {Human\\kinematics};
\draw[black!30,line width=.3pt,dash pattern=on 1.5pt off 1.5pt] (0,0) -- (-45:1.43);
\node[align=center,anchor=north west,inner sep=1pt] at (-45:1.7799999999999998) {Human--object};
\draw[black!30,line width=.3pt,dash pattern=on 1.5pt off 1.5pt] (0,0) -- (-90:1.43);
\node[align=center,anchor=north,inner sep=1pt] at (-90:1.7799999999999998) {Virtual\\pose};
\draw[black!30,line width=.3pt,dash pattern=on 1.5pt off 1.5pt] (0,0) -- (-135:1.43);
\node[align=center,anchor=north east,inner sep=1pt] at (-135:1.7799999999999998) {Virtual\\body shape};
\draw[black!30,line width=.3pt,dash pattern=on 1.5pt off 1.5pt] (0,0) -- (-180:1.43);
\node[align=center,anchor=east,inner sep=1pt] at (-180:1.7799999999999998) {Virtual\\orientation};
\draw[black!30,line width=.3pt,dash pattern=on 1.5pt off 1.5pt] (0,0) -- (-225:1.43);
\node[align=center,anchor=south east,inner sep=1pt] at (-225:1.7799999999999998) {Virtual\\location};
\draw[color=HSGcolorBlue,line width=.9pt,solid] (90:0.15569591) -- (45:0.23354386) -- (0:0.15137102) -- (-45:0.47728209) -- (-90:0.24327485) -- (-135:0.00000000) -- (-180:0.41052632) -- (-225:0.34970760) -- cycle;
\draw[color=HSGcolorMagenta,line width=.9pt,solid] (90:0.19461988) -- (45:0.37950877) -- (0:0.45411306) -- (-45:0.61166249) -- (-90:0.12742969) -- (-135:0.36491228) -- (-180:0.63859649) -- (-225:0.30409357) -- cycle;
\draw[color=HSGcolorOrange,line width=.9pt,solid] (90:0.18488889) -- (45:0.29192982) -- (0:1.10284600) -- (-45:0.74604288) -- (-90:0.41704261) -- (-135:0.50175439) -- (-180:0.82105263) -- (-225:0.44093567) -- cycle;
\draw[color=HSGcolorGreen,line width=.9pt,solid] (90:0.72982456) -- (45:0.87578947) -- (0:0.48654971) -- (-45:0.95456419) -- (-90:0.32436647) -- (-135:0.68421053) -- (-180:0.70701754) -- (-225:0.59298246) -- cycle;
\draw[color=HSGcolorPurple,line width=.9pt,solid] (90:0.71036257) -- (45:0.99256140) -- (0:1.29746589) -- (-45:1.20015595) -- (-90:0.83408521) -- (-135:1.30000000) -- (-180:1.16315789) -- (-225:0.95789474) -- cycle;
\end{scope}
\node[anchor=south,inner sep=0pt,font=\normalfont\fontsize{5.5}{6.5}\selectfont] at (0,2.17) {
\renewcommand{\arraystretch}{1.2}\begin{tabular}{@{}l@{\hspace{.30cm}}l@{\hspace{.30cm}}l@{}}
\raisebox{.35ex}{\tikz{\draw[color=HSGcolorBlue,line width=.9pt,solid] (0,0) -- (.23,0);}}\,Luna retrieval & \raisebox{.35ex}{\tikz{\draw[color=HSGcolorMagenta,line width=.9pt,solid] (0,0) -- (.23,0);}}\,Luna HSG & \raisebox{.35ex}{\tikz{\draw[color=HSGcolorOrange,line width=.9pt,solid] (0,0) -- (.23,0);}}\,A3 \\
\raisebox{.35ex}{\tikz{\draw[color=HSGcolorGreen,line width=.9pt,solid] (0,0) -- (.23,0);}}\,A5 & \raisebox{.35ex}{\tikz{\draw[color=HSGcolorPurple,line width=.9pt,solid] (0,0) -- (.23,0);}}\,A6 &  \\
\end{tabular}};
\end{tikzpicture}}
\caption{\textbf{Performance by question family} -- \colorbox{HSGcolorBlue!22}{object-only}, \colorbox{HSGcolorMagenta!22}{human-only} and \colorbox{HSGcolorOrange!22}{both}.
\textcolor{HSGcolorOrange}{Ablation A3} (GT human perception) improves human kinematics the most.
\textcolor{HSGcolorGreen}{Ablation A5} (GT object perception) improves especially object-centric questions.
\textcolor{HSGcolorPurple}{Ablation A6} (all GT perception) improves all questions compared to the \textcolor{HSGcolorMagenta}{HSG agent}.
}
\label{fig:supp-radar-ablation}
\ifdefined\suppRadarPair\else\end{figure}\fi
\end{minipage}\hfill
\begin{minipage}[t]{.48\linewidth}\vspace{0pt}
\ifdefined\suppRadarPair\else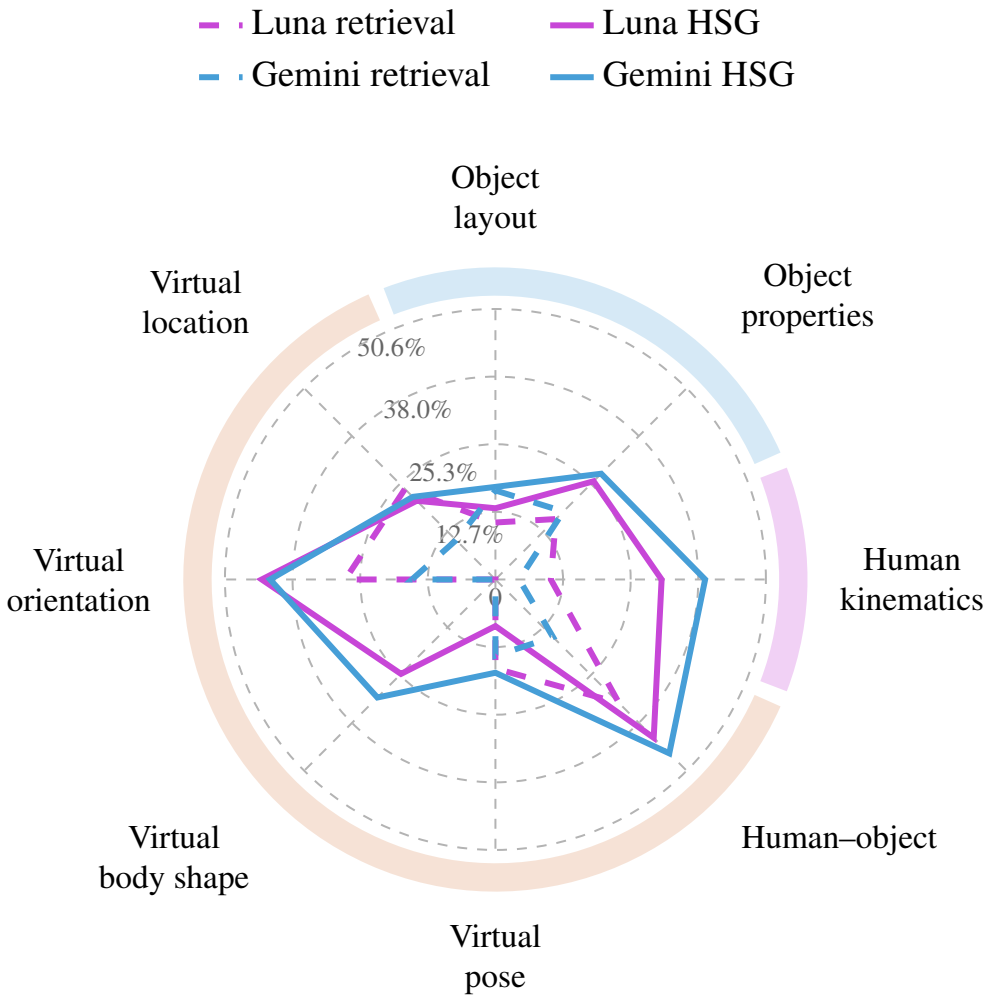
\begin{figure}[!htbp]\fi\centering
\resizebox{\linewidth}{!}{\begin{tikzpicture}
\tikzset{every node/.style={font=\normalfont\fontsize{5}{6}\selectfont}}
\path[use as bounding box] (-3.35,-2.50) rectangle (3.35,2.90);
\begin{scope}[yshift=-.35cm]
\path[fill=HSGcolorBlue,fill opacity=0.22,draw=none] (111:1.65) arc[start angle=111,end angle=24,radius=1.65] -- (24:1.5) arc[start angle=24,end angle=111,radius=1.5] -- cycle;
\path[fill=HSGcolorMagenta,fill opacity=0.25,draw=none] (21:1.65) arc[start angle=21,end angle=-21,radius=1.65] -- (-21:1.5) arc[start angle=-21,end angle=21,radius=1.5] -- cycle;
\path[fill=HSGcolorOrange,fill opacity=0.22,draw=none] (-24:1.65) arc[start angle=-24,end angle=-246,radius=1.65] -- (-246:1.5) arc[start angle=-246,end angle=-24,radius=1.5] -- cycle;
\node[font=\normalfont\fontsize{4}{5}\selectfont,text=black!60,anchor=north,yshift=-.6pt,inner sep=.4pt] at (112.5:0.3575) {12.7\%};
\node[font=\normalfont\fontsize{4}{5}\selectfont,text=black!60,anchor=north,yshift=-.6pt,inner sep=.4pt] at (112.5:0.715) {25.3\%};
\node[font=\normalfont\fontsize{4}{5}\selectfont,text=black!60,anchor=north,yshift=-.6pt,inner sep=.4pt] at (112.5:1.0725) {38.0\%};
\node[font=\normalfont\fontsize{4}{5}\selectfont,text=black!60,anchor=north,yshift=-.6pt,inner sep=.4pt] at (112.5:1.43) {50.6\%};
\node[font=\normalfont\fontsize{4}{5}\selectfont,text=black!60,anchor=north,yshift=-.6pt,inner sep=.4pt] at (0,0) {0};
\draw[black!30,line width=.3pt,dash pattern=on 1.5pt off 1.5pt] (0,0) circle (0.3575);
\draw[black!30,line width=.3pt,dash pattern=on 1.5pt off 1.5pt] (0,0) circle (0.715);
\draw[black!30,line width=.3pt,dash pattern=on 1.5pt off 1.5pt] (0,0) circle (1.0725);
\draw[black!30,line width=.3pt,dash pattern=on 1.5pt off 1.5pt] (0,0) circle (1.43);
\draw[black!30,line width=.3pt,dash pattern=on 1.5pt off 1.5pt] (0,0) -- (90:1.43);
\node[align=center,anchor=south,inner sep=1pt] at (90:1.7799999999999998) {Object\\layout};
\draw[black!30,line width=.3pt,dash pattern=on 1.5pt off 1.5pt] (0,0) -- (45:1.43);
\node[align=center,anchor=south west,inner sep=1pt] at (45:1.7799999999999998) {Object\\properties};
\draw[black!30,line width=.3pt,dash pattern=on 1.5pt off 1.5pt] (0,0) -- (0:1.43);
\node[align=center,anchor=west,inner sep=1pt] at (0:1.7799999999999998) {Human\\kinematics};
\draw[black!30,line width=.3pt,dash pattern=on 1.5pt off 1.5pt] (0,0) -- (-45:1.43);
\node[align=center,anchor=north west,inner sep=1pt] at (-45:1.7799999999999998) {Human--object};
\draw[black!30,line width=.3pt,dash pattern=on 1.5pt off 1.5pt] (0,0) -- (-90:1.43);
\node[align=center,anchor=north,inner sep=1pt] at (-90:1.7799999999999998) {Virtual\\pose};
\draw[black!30,line width=.3pt,dash pattern=on 1.5pt off 1.5pt] (0,0) -- (-135:1.43);
\node[align=center,anchor=north east,inner sep=1pt] at (-135:1.7799999999999998) {Virtual\\body shape};
\draw[black!30,line width=.3pt,dash pattern=on 1.5pt off 1.5pt] (0,0) -- (-180:1.43);
\node[align=center,anchor=east,inner sep=1pt] at (-180:1.7799999999999998) {Virtual\\orientation};
\draw[black!30,line width=.3pt,dash pattern=on 1.5pt off 1.5pt] (0,0) -- (-225:1.43);
\node[align=center,anchor=south east,inner sep=1pt] at (-225:1.7799999999999998) {Virtual\\location};
\draw[color=HSGcolorMagenta,line width=.9pt,dashed] (90:0.30124138) -- (45:0.45186207) -- (0:0.29287356) -- (-45:0.92344828) -- (-90:0.47068966) -- (-135:0.00000000) -- (-180:0.79428879) -- (-225:0.67661638) -- cycle;
\draw[color=HSGcolorMagenta,line width=.9pt,solid] (90:0.37655172) -- (45:0.73427586) -- (0:0.87862069) -- (-45:1.18344828) -- (-90:0.24655172) -- (-135:0.70603448) -- (-180:1.23556034) -- (-225:0.58836207) -- cycle;
\draw[color=HSGcolorBlue,line width=.9pt,dashed] (90:0.47068966) -- (45:0.50834483) -- (0:0.12551724) -- (-45:0.43034483) -- (-90:0.40344828) -- (-135:0.00000000) -- (-180:0.44127155) -- (-225:0.29418103) -- cycle;
\draw[color=HSGcolorBlue,line width=.9pt,solid] (90:0.48951724) -- (45:0.79075862) -- (0:1.10873563) -- (-45:1.30000000) -- (-90:0.49310345) -- (-135:0.88254310) -- (-180:1.19143319) -- (-225:0.61778017) -- cycle;
\end{scope}
\node[anchor=south,inner sep=0pt,font=\normalfont\fontsize{5.5}{6.5}\selectfont] at (0,2.17) {
\renewcommand{\arraystretch}{1.2}\begin{tabular}{@{}l@{\hspace{.30cm}}l@{}}
\raisebox{.35ex}{\tikz{\draw[color=HSGcolorMagenta,line width=.9pt,dashed] (0,0) -- (.23,0);}}\,Luna retrieval & \raisebox{.35ex}{\tikz{\draw[color=HSGcolorMagenta,line width=.9pt,solid] (0,0) -- (.23,0);}}\,Luna HSG \\
\raisebox{.35ex}{\tikz{\draw[color=HSGcolorBlue,line width=.9pt,dashed] (0,0) -- (.23,0);}}\,Gemini retrieval & \raisebox{.35ex}{\tikz{\draw[color=HSGcolorBlue,line width=.9pt,solid] (0,0) -- (.23,0);}}\,Gemini HSG \\
\end{tabular}};
\end{tikzpicture}}
\caption{\textbf{Model comparison by question family} -- \colorbox{HSGcolorBlue!22}{object-only}, \colorbox{HSGcolorMagenta!22}{human-only} and \colorbox{HSGcolorOrange!22}{both} on Human-Scene QA 1K.
The HSG agent improves over frame-retrieval especially on human-focused questions both for \textcolor{HSGcolorMagenta}{GPT-5.6 Luna} and \textcolor{HSGcolorBlue}{Gemini 3.8 Flash}.
Note that the scale is not 0\% -- 100\%.
}
\label{fig:supp-radar-models}
\ifdefined\suppRadarPair\else\end{figure}\fi
\end{minipage}
\end{figure*}
  \vspace{6pt}
  \begin{figure*}[!tp]
\centering
\vspace{5em}
\renewcommand{\thesubfigure}{\Alph{subfigure}}
\captionsetup[subfigure]{labelformat=parens,labelsep=space,
  justification=centering,singlelinecheck=true}
\begin{subfigure}[t]{.49\linewidth}\vspace{0pt}\centering
\input{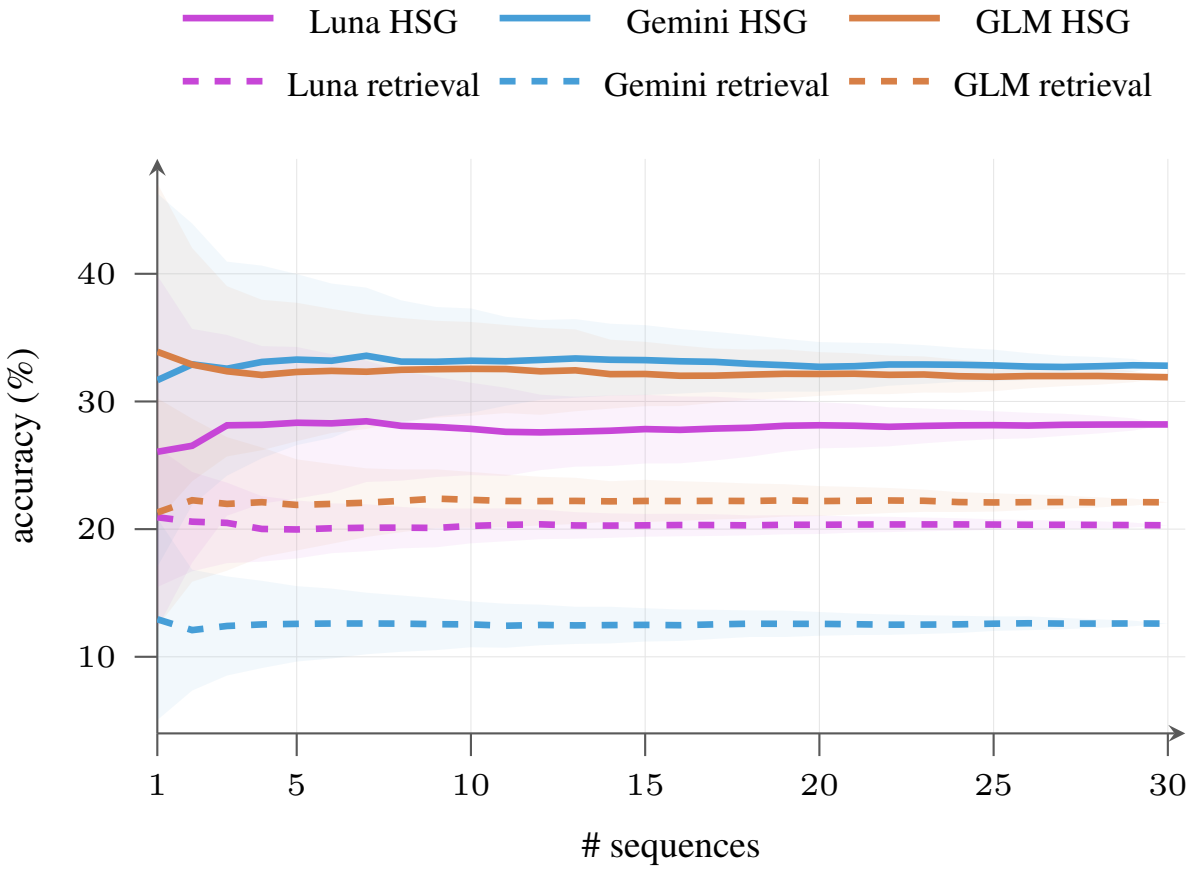}
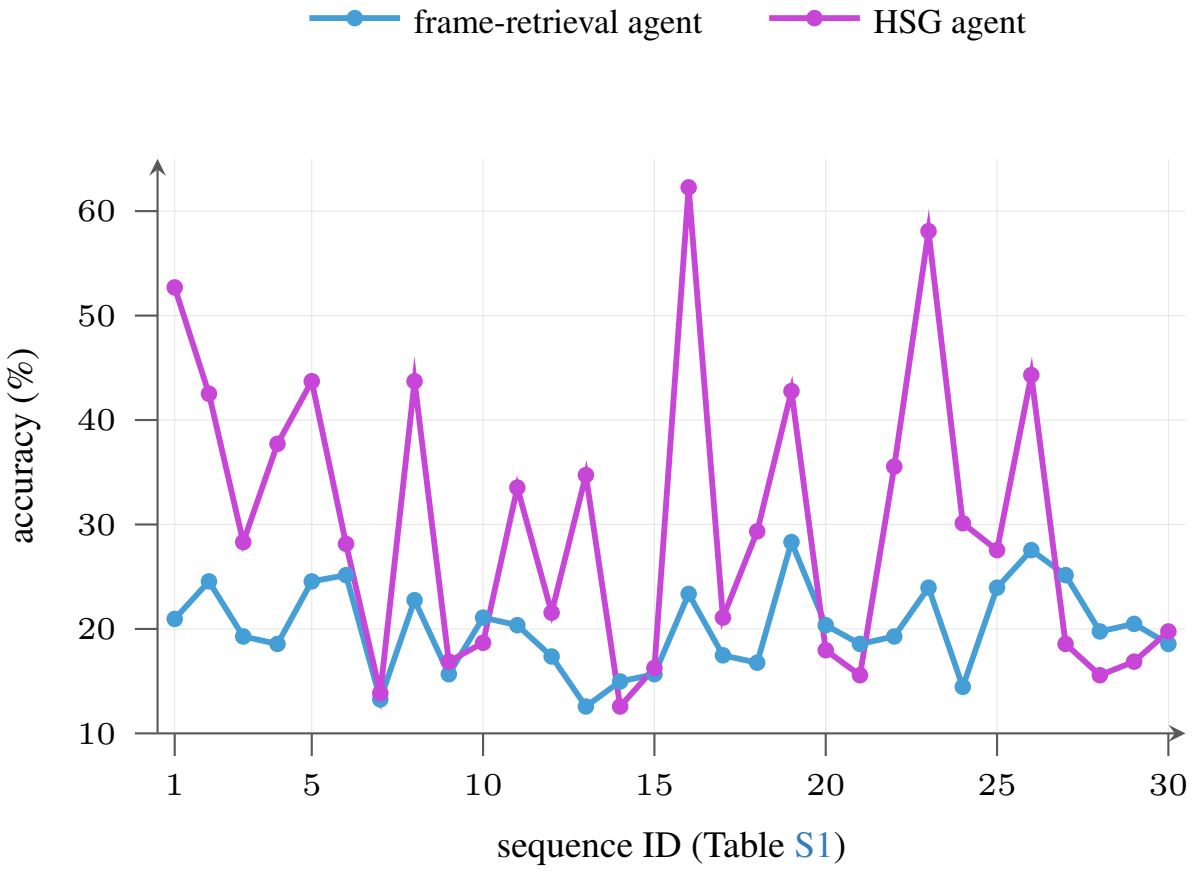
\caption{Sequence-composition stability on Human-Scene QA 1K.}
\label{fig:supp-sequence-permutations}
\end{subfigure}\hfill
\begin{subfigure}[t]{.49\linewidth}\vspace{0pt}\centering
\begin{tikzpicture}[baseline=(current bounding box.north)]
\begin{axis}[
  scale only axis, width=\dimexpr\linewidth-50pt\relax, height=3.8cm,
  axis lines=left, axis line style={black!65,thin},
  tick align=outside, tick style={black!65,thin},
  tick label style={font=\fontsize{6.5}{7.5}\selectfont},
  label style={font=\fontsize{7}{8}\selectfont},
  scaled ticks=false,
  grid=major, grid style={black!10,line width=0.2pt},
  xmin=.5,xmax=30.5,ymin=10,ymax=65,
  xtick={1,5,10,15,20,25,30},ytick={10,20,30,40,50,60},
  xlabel={sequence ID (Table~\ref{tab:supp-cohort})},ylabel={accuracy (\%)},
  legend columns=2,
  legend style={at={(.5,1.06)},anchor=south,draw=none,
    font=\fontsize{6.5}{7.5}\selectfont,
    nodes={text height=1.5ex,text depth=.25ex},
    /tikz/every even column/.append style={column sep=10pt}},
  clip=true,
]
\addplot[color=HSGcolorBlue,solid,line width=1.1pt,mark=*,mark size=1pt] coordinates {(1,20.958083832335) (2,24.550898203593) (3,19.277108433735) (4,18.562874251497) (5,24.550898203593) (6,25.149700598802) (7,13.253012048193) (8,22.754491017964) (9,15.662650602410) (10,21.084337349398) (11,20.359281437126) (12,17.365269461078) (13,12.574850299401) (14,14.970059880240) (15,15.662650602410) (16,23.353293413174) (17,17.469879518072) (18,16.766467065868) (19,28.313253012048) (20,20.359281437126) (21,18.562874251497) (22,19.277108433735) (23,23.952095808383) (24,14.457831325301) (25,23.952095808383) (26,27.544910179641) (27,25.149700598802) (28,19.760479041916) (29,20.481927710843) (30,18.562874251497)};
\addlegendentry{frame-retrieval agent}
\addplot[color=HSGcolorMagenta,solid,line width=1.1pt,mark=*,mark size=1pt] coordinates {(1,52.694610778443) (2,42.514970059880) (3,28.313253012048) (4,37.724550898204) (5,43.712574850299) (6,28.143712574850) (7,13.855421686747) (8,43.712574850299) (9,16.867469879518) (10,18.674698795181) (11,33.532934131737) (12,21.556886227545) (13,34.730538922156) (14,12.574850299401) (15,16.265060240964) (16,62.275449101796) (17,21.084337349398) (18,29.341317365269) (19,42.771084337349) (20,17.964071856287) (21,15.568862275449) (22,35.542168674699) (23,58.083832335329) (24,30.120481927711) (25,27.544910179641) (26,44.311377245509) (27,18.562874251497) (28,15.568862275449) (29,16.867469879518) (30,19.760479041916)};
\addlegendentry{HSG agent}
\addlegendimage{empty legend}\addlegendentry{}
\addlegendimage{empty legend}\addlegendentry{}
\end{axis}
\end{tikzpicture}
\caption{Luna per-sequence accuracy on Human-Scene QA 5K.}
\label{fig:supp-sequence-pairs}
\end{subfigure}
\caption{
\textbf{Per-sequence accuracy of different models.}
\textbf{(A)} Mean pooled accuracy with pale $\pm1$ population-SD bands over 100 random sequence orders on Human-Scene QA 1K.
\textbf{(B)} GPT-5.6 Luna on all 5,000 questions, sequence IDs from Table~\ref{tab:supp-cohort}.
All models benefit from using HSG compared to frame-retrieval (A).
For the HSG agent, the performance variance between sequences is high (B) because the perception quality differs a lot.
When HSG is worse, the difference is minimal, but it can be significantly better.
Inspecting individual sequences is noisy as each contains only 167 questions.
The large variance shows the importance of having more sequences in the benchmark.
}
\label{fig:supp-sequence-results}
\end{figure*}
}

\subsection{Scaling Up}
\label{sec:supp-scaling}

We evaluate scaling to larger models within the GPT and Gemini families on the same Human-Scene QA 1K questions across all 30 sequences.
\cref{tab:supp-scaling} compares frame retrieval and HSG in accuracy, abstention, answered accuracy, and answering cost.

\begin{table}[!tbp]
  \begin{nolinenumbers}
\begin{minipage}[t]{\linewidth}
\vspace{0pt}
\centering
\fontsize{8}{9.5}\selectfont
\setlength{\tabcolsep}{2pt}
\renewcommand{\arraystretch}{1.12}
\begin{tabularx}{\linewidth}{@{}>{\raggedright\arraybackslash}X c|r l r r r@{}}
Model & HSG & \multicolumn{2}{c}{Acc. $\uparrow$} & abst. & answ. acc. & \$ \\
\midrule
GPT-5.6 Luna & \textcolor{black!45}{\xmark} & 20.3 &  & \textcolor{black!70}{24.4} & \textcolor{black!70}{26.9} & \textcolor{black!70}{7.6} \\
\rowcolor{HSGcolorTableHighlight} & \textcolor{HSGcolorPositive}{\cmark} & \textbf{28.2} & {\fontsize{6.5}{7.5}\selectfont\textcolor{HSGcolorPositive}{(+7.9)}} & \textcolor{black!70}{34.9} & \textcolor{black!70}{43.3} & \textcolor{black!70}{3.2} \\
\addlinespace[3pt]
GPT-5.6 Terra & \textcolor{black!45}{\xmark} & 22.8 &  & \textcolor{black!70}{17.0} & \textcolor{black!70}{27.5} & \textcolor{black!70}{72.1} \\
\rowcolor{HSGcolorTableHighlight} & \textcolor{HSGcolorPositive}{\cmark} & \textbf{30.6} & {\fontsize{6.5}{7.5}\selectfont\textcolor{HSGcolorPositive}{(+7.8)}} & \textcolor{black!70}{28.4} & \textcolor{black!70}{42.7} & \textcolor{black!70}{29.5} \\
\addlinespace[3pt]
Gemini 3.1 Lite & \textcolor{black!45}{\xmark} & 12.6 &  & \textcolor{black!70}{43.2} & \textcolor{black!70}{22.2} & \textcolor{black!70}{7.2} \\
\rowcolor{HSGcolorTableHighlight} & \textcolor{HSGcolorPositive}{\cmark} & \textbf{26.1} & {\fontsize{6.5}{7.5}\selectfont\textcolor{HSGcolorPositive}{(+13.5)}} & \textcolor{black!70}{23.9} & \textcolor{black!70}{34.3} & \textcolor{black!70}{9.3} \\
\addlinespace[3pt]
Gemini 3.1 Pro & \textcolor{black!45}{\xmark} & 9.3 &  & \textcolor{black!70}{49.8} & \textcolor{black!70}{18.5} & \textcolor{black!70}{98.6} \\
\rowcolor{HSGcolorTableHighlight} & \textcolor{HSGcolorPositive}{\cmark} & \textbf{31.4} & {\fontsize{6.5}{7.5}\selectfont\textcolor{HSGcolorPositive}{(+22.1)}} & \textcolor{black!70}{29.6} & \textcolor{black!70}{44.6} & \textcolor{black!70}{85.4} \\
\addlinespace[3pt]
Gemini 3.8 Flash & \textcolor{black!45}{\xmark} & 12.6 &  & \textcolor{black!70}{43.1} & \textcolor{black!70}{22.1} & \textcolor{black!70}{46.3} \\
\rowcolor{HSGcolorTableHighlight} & \textcolor{HSGcolorPositive}{\cmark} & \textbf{32.8} & {\fontsize{6.5}{7.5}\selectfont\textcolor{HSGcolorPositive}{(+20.2)}} & \textcolor{black!70}{28.8} & \textcolor{black!70}{46.1} & \textcolor{black!70}{51.6} \\
\end{tabularx}
\captionof{table}{\textbf{Scaling model size} on Human-Scene QA.
\cmark: HSG; \xmark: frame retrieval.
\$: answering cost.
Luna with HSG is 5.4 points better than raw Terra while being more than 95\% cheaper.
The same pattern holds for Gemini.
Answering all 5K questions of Human-Scene QA 5K would cost \~500 USD with Gemini Pro and even more with Astra.
}
\label{tab:supp-scaling}
\end{minipage}
\end{nolinenumbers}

\end{table}

Moving from Luna to Terra and from Gemini Lite to Pro brings moderate accuracy improvements with HSG at a much higher answering cost.
On this workload, these gains do not justify the additional expense.
A cheaper model with HSG also outperforms frame retrieval with a larger model from the same family: Luna with HSG exceeds Terra with retrieval, and Gemini Lite with HSG exceeds Pro with retrieval.
Improving the evidence representation therefore offers a better return than increasing model size alone.

Evaluation costs rise sharply for the largest models, limiting research access even at the scale of Human-Scene QA 1K.
At public API prices, projecting Luna's token workload to GPT-5.6 Sol gives about \$160 for frame retrieval and \$70 for HSG on Human-Scene QA 1K.
On Human-Scene QA 5K, frame retrieval with GPT-6 Astra could cost about \$2,000 for a single experiment, even with cache discounts.
These answering-only projections assume unchanged token consumption and cache behavior.
They illustrate the high cost of medium-scale quantitative evaluations of the largest models; scaling our evaluation to these models is not economically feasible.

\subsection{Perception Without an HSG}
\label{sec:supp-no-links}

We compare HSG with a no-links, coordinates-only agent that uses stored 3D measurements precomputed by the same perception pipeline.
Both interfaces use the same perception outputs, descriptions, validity, and virtual pose/shape decoder, so the accuracy comparison isolates how the agent queries and uses that evidence.
The agent retrieves object boxes, named joint 3D coordinates, and head 3D directions, but has no relationship-measurement or temporal-summary tools.
It must derive these relationships from coordinates.
Both agents use Luna with medium reasoning, a 4,096-token completion limit, 10 tool-capable turns, and four calls per turn.
Coordinate responses contain at most 132 joint--time pairs per call; further queries allow finer temporal sampling.

On Human-Scene QA 1K, no-links achieves 25.4\% accuracy, compared with 28.2\% for HSG and 20.3\% for frame retrieval (\cref{tab:supp-no-links}).
The no-links representation loses 2.8 percentage points and offers no additional capability over precomputed HSG, despite retaining the same underlying evidence.

\begin{table}[!tbp]
\suppTableSetup
\fontsize{8}{9.5}\selectfont
\setlength{\tabcolsep}{2pt}
\begin{tabularx}{\linewidth}{@{}>{\raggedright\arraybackslash}X r r r r@{}}
Method & Acc. & Abst. & Answ. acc. & Avg. storage/seq. \\
\midrule
Frame retrieval & 20.3 & 24.4 & 26.9 & 32.4\,GB \\
No-links & 25.4 & 36.9 & 40.3 & 17.2\,MB \\
\rowcolor{HSGcolorTableHighlight}
HSG & \textbf{28.2} & 34.9 & \textbf{43.3} & 17.2\,MB \\
\end{tabularx}
\caption{
\textbf{Influence of HSG representation.}
GPT-5.6 Luna on Human-Scene QA 1K.
The no-links representation supplies precomputed 3D measurements directly to the VLM.
Compared with HSG, it uses the same perception pipeline but omits links and memory queries, losing almost 3 percentage points.
}
\label{tab:supp-no-links}
\end{table}

\subsection{Tolerance Sensitivity}
\label{sec:supp-tolerance-sensitivity}

To analyze robustness to tolerance, we rescore the same saved GPT-5.6 Luna predictions for frame retrieval, HSG, and A6 ablation on Human-Scene QA 1K at numerical tolerances from 1\% to 20\% (\cref{tab:supp-tolerance-sensitivity}).
Absolute floors scale with the relative allowance.
Clock answers remain exact through 5\%; at 10--15\% we tolerate one clock hour of circular error, and at 20\% two hours.
Option selections and ordering retain exact scoring, and abstentions remain errors.

This experiment tests whether the comparison is robust to the scoring tolerance.
We chose the 5\% relative allowance, with measurement-specific absolute floors, as a reasonable target precision.
The benchmark also supports other tolerances to reflect different precision requirements.

HSG outperforms frame retrieval at all six tested tolerances.
Its advantage is broadly similar from 5--20\%, ranging from 7.9 to 12.0 percentage points, and narrows at 1--3\%.
The consistent ranking shows that HSG's advantage is robust to the tolerance choice across the tested precision requirements.

A6 reaches 72.9\% accuracy at 5\% tolerance and improves only to 76.4\% at 20\%, a further 3.5 percentage points.
This is expected: GT geometry supplies accurate measurements, so further relaxation of numerical precision offers little benefit once ordinary numerical discrepancies are accepted.
Semantic grounding, tool-use, and reasoning errors persist under looser numerical tolerances.

\begin{table}[!tbp]
\suppTableSetup
\begin{tabularx}{\linewidth}{@{}>{\raggedright\arraybackslash}X r r r@{}}
Tolerance & Frame retrieval & HSG & A6 \\
\midrule
1 cm / 1\% & 18.5 & 20.1 & 51.7 \\
3 cm / 3\% & 19.6 & 25.0 & 64.3 \\
\rowcolor{HSGcolorTableHighlight}
5 cm / 5\% & \textbf{20.3} & \textbf{28.2} & \textbf{72.9} \\
10 cm / 10\% & 26.2 & 36.1 & 74.9 \\
15 cm / 15\% & 27.0 & 39.0 & 75.2 \\
20 cm / 20\% & 31.0 & 41.3 & 76.4 \\
\end{tabularx}
\caption{\textbf{Accuracy (\%) versus scoring tolerance.}
GPT-5.6 Luna on Human-Scene QA 1K.
Tolerances for other measures, including angles and timestamps, scale with the distance tolerance.
Clock error allowances are 0, 1, and 2 h at 1--5\%, 10--15\%, and 20\%, respectively.}
\label{tab:supp-tolerance-sensitivity}
\end{table}

\subsection{Number of Cameras}
\label{sec:supp-camera-count}
\label{sec:supp-camera-count-additional}

Outside this ablation, both HSG and the frame-retrieval agent use information from the same two Aria glasses cameras.
To measure each camera's contribution, we compare full HSG with exo-only and ego-only HSGs on Human-Scene QA 1K using GPT-5.6 Luna.
Single-camera graphs use that camera's object and body evidence, with fresh object grouping and descriptions.
All answers use the scoring rules in \cref{sec:supp-scoring}, as in the full-HSG control.
\cref{tab:supp-camera-count} reports overall accuracy and the human-only and object-only subsets.

\begin{table}[!tbp]
\suppTableSetup
\renewcommand{\arraystretch}{1.30}
\begin{tabularx}{\linewidth}{@{}>{\raggedright\arraybackslash}X c c r r r@{}}
Representation & Ego & Exo & Acc. & \shortstack[r]{Human-only\\acc.} & \shortstack[r]{Object-only\\acc.} \\
\midrule
Frame retrieval & \textcolor{HSGcolorPositive}{\cmark} & \textcolor{HSGcolorPositive}{\cmark} & 20.3 & 10.4 & 12.0 \\
\rowcolor{HSGcolorTableHighlight}
\textbf{HSG} & \textcolor{HSGcolorPositive}{\cmark} & \textcolor{HSGcolorPositive}{\cmark} & \textbf{28.2} & 31.1 & \textbf{16.5} \\
HSG & \textcolor{black!55}{\xmark} & \textcolor{HSGcolorPositive}{\cmark} & 24.3 & \textbf{34.8} & 11.0 \\
HSG & \textcolor{HSGcolorPositive}{\cmark} & \textcolor{black!55}{\xmark} & 5.7 & 0.0 & 14.0 \\
\end{tabularx}
\caption{
\textbf{Camera contributions to HSG accuracy (\%).}
Ego and exo are the two moving Aria cameras defined in \cref{sec:supp-pose-visibility}.
The highlighted row is full HSG.
The exo camera has the best human pose accuracy but lower object coverage due to less movement.
The ego camera largely lacks usable human pose because SAM-3D-Body~\cite{yang2026sam3dbody} struggles with the ego view, but it has slightly better object coverage than the exo camera.
HSG naturally merges multiple views for the best performance.
}
\label{tab:supp-camera-count}
\end{table}

Both single-camera HSGs perform worse overall than full HSG.
Ego-only reconstruction largely lacks usable poses of the target person: only 8.5\% of frames have valid bodies, and human-only accuracy is 0\%.
SAM-3D-Body~\cite{yang2026sam3dbody} struggles with this egocentric setting; recovering the target person's pose from the ego view would require a specialized egocentric pose estimator.
Ego-only also misses objects supplied by the exo view, reducing object-only accuracy from 16.5\% to 14.0\%.

Exo-only has better human-only accuracy than full HSG (34.8\% versus 31.1\%).
On the same frames, MPJPE decreases from 142.1 to 128.7 mm, while PA-MPJPE changes only from 60.8 to 59.7 mm.
This suggests that the benefit primarily comes from better human--scene alignment rather than articulated pose, with poor egocentric pose estimates likely degrading full-HSG fusion.
However, exo-only loses more object coverage: it retains evidence for 69.5\% of full-HSG object groups, versus 78.9\% for ego-only.
Although both Aria cameras move, the exo view covers less of the scene than the ego view as the target person moves around it.
Reduced object coverage explains the 3.9 percentage-point overall drop despite better human pose.

This experiment identifies complementary contributions of the two cameras: the exo view supplies most usable human pose, while the ego view adds scene coverage.
Specialized egocentric pose estimation could improve fusion, but is outside our scope.
HSG naturally combines evidence from multiple cameras; environments with several robots or people wearing glasses could provide still broader coverage and better performance.

\subsection{Qualitative Examples}
\label{sec:supp-qualitative}

\cref{fig:supp-agent-temporal,fig:supp-agent-shape} show two Luna traces using HSG.
The displayed traces contain six, and five successful tool calls, respectively, with redundant calls omitted for clarity.
Arguments and replies are shortened for readability.
The supporting RGB frames are provided only for reader inspection; the HSG agent queried descriptions and geometry without images.

\clearpage
\flushbottom
\begingroup
\captionsetup{skip=4pt}
\newcommand{\suppAgentPerson}[1]{\textcolor{HSGcolorMagentaMid}{#1}}
\newcommand{\suppAgentObject}[1]{\textcolor{HSGcolorBlueMid}{#1}}
\newcommand{\suppAgentTime}[1]{\textcolor{HSGcolorBlueMid}{#1}}
\newcommand{\suppAgentEdit}[1]{\textcolor{HSGcolorOrange!80!black}{#1}}
\newcommand{\suppAgentCode}[1]{{\fontsize{9}{11}\selectfont\ttfamily\detokenize{#1}}}
\newcommand{\suppAgentArg}[1]{\mathtt{#1}}
\newcommand{\suppAgentHeader}[2]{%
  {\fontsize{8.5}{10}\selectfont\bfseries\color{HSGcolorBlueMid}HSG AGENT\enspace /\enspace EXAMPLE #1}\hfill
  {\fontsize{8.5}{10}\selectfont\color{black!60}#2}\par\vspace{6pt}}
\newcommand{\suppAgentQuestion}[1]{%
  \noindent\begin{tikzpicture}
    \node[draw=HSGcolorBlueLight!55,fill=HSGcolorTableHighlight,
      rounded corners=4pt,line width=.6pt,inner sep=8pt,outer sep=0pt] {%
      \begin{minipage}{\dimexpr\linewidth-18pt\relax}
        \raggedright\setlength{\parindent}{0pt}%
        {\fontsize{8}{9.5}\selectfont\bfseries\color{HSGcolorBlueMid}QUESTION}\par\vspace{3pt}%
        {\fontsize{10.5}{13}\selectfont #1\par}%
      \end{minipage}};
  \end{tikzpicture}\par\vspace{6pt}}
\newcommand{\suppAgentCall}[5]{%
  \noindent\begin{tikzpicture}
    \node[draw=HSGcolorBlueLight!45,fill=HSGcolorPastelBlue!22,
      rounded corners=3pt,line width=.45pt,inner sep=3pt,outer sep=0pt] {%
      \begin{minipage}{\dimexpr\linewidth-8pt\relax}
        \raggedright\setlength{\parindent}{0pt}%
        {\fontsize{9.5}{11.5}\selectfont\color{HSGcolorBlueMid}\textbf{#1}\enspace\textsf{#3}\,$\left(#4\right)$}\hfill
        {\fontsize{7}{9}\selectfont\color{black!55}T#2}\par\vspace{2pt}%
        {\fontsize{9.5}{11.5}\selectfont\textcolor{HSGcolorMagentaMid}{$\hookrightarrow$}\enspace #5\par}%
      \end{minipage}};
  \end{tikzpicture}\par\vspace{3pt}}
\newcommand{\suppAgentConversation}{%
  {\fontsize{8.5}{10}\selectfont\bfseries\color{HSGcolorBlueMid}AGENTIC TOOL CALLING}\hfill
  {\fontsize{8}{10}\selectfont\color{black!60}T: turn; $\hookrightarrow$: HSG reply.}\par\vspace{5pt}}
\newcommand{\suppAgentAnswer}[3]{%
  \par\vspace{4pt}\noindent\begin{tikzpicture}
    \node[draw=HSGcolorGreen!50,fill=HSGcolorGreen!5,
      rounded corners=4pt,line width=.6pt,inner sep=5pt,outer sep=0pt] {%
      \begin{minipage}{\dimexpr\linewidth-12pt\relax}
        \raggedright\setlength{\parindent}{0pt}%
        {\fontsize{8}{10}\selectfont\bfseries\color{HSGcolorBlueMid}AGENT ANSWER:}\enspace
        {\fontsize{12}{14}\selectfont\bfseries\boldmath\color{HSGcolorBlueDark}#1}\hfill
        {\fontsize{8}{10}\selectfont\bfseries\color{HSGcolorGreen}\cmark\ Correct}\par\vspace{3pt}%
        {\fontsize{9.5}{11.5}\selectfont #2\par}\vspace{2pt}%
        {\fontsize{8.5}{10}\selectfont\color{black!65}#3\par}%
      \end{minipage}};
  \end{tikzpicture}\par}
\newcommand{\suppAgentEvidence}{%
  \vspace{5pt}{\color{HSGcolorBlueLight}\hrule height .6pt}\vspace{4pt}%
  {\fontsize{8.5}{10}\selectfont\bfseries\color{HSGcolorBlueMid}SUPPORTING FRAMES\enspace /\enspace FOR READER INSPECTION}\par\vspace{3pt}%
  {\fontsize{8.5}{10.5}\selectfont\color{black!65}RGB frames below were not supplied to the HSG agent.}\par\vspace{6pt}}
\newcommand{\suppAgentFrame}[3]{%
  \begin{minipage}[t]{.323\linewidth}
    \centering\includegraphics[width=\linewidth]{figures/supplementary/agentic_examples/#1}\par\vspace{3pt}%
    {\fontsize{8.5}{10}\selectfont\bfseries\color{HSGcolorBlueDark}#2\par}%
    {\fontsize{8}{9.5}\selectfont\color{black!60}#3\par}%
  \end{minipage}}

\begin{figure*}[p]
\setlength{\parindent}{0pt}
\suppAgentHeader{1}{Danielle Wu\enspace /\enspace 6 calls, 4 turns}
\suppAgentQuestion{When was \suppAgentPerson{the standing person wearing a black outfit with red accents and gray shoes} closest to \suppAgentObject{the pale rectangular framed abstract print mounted on the wall} \suppAgentTime{between 344.4 s and 408.4 s}?}
\suppAgentConversation
\suppAgentCall{1}{1}{inspect graph}{}{45 represented objects; person 0; a timestamped timeline with half-open windows.}
\suppAgentCall{2}{2}{list object profiles}{\suppAgentArg{available}=\suppAgentArg{true},\ \suppAgentArg{limit}=256}{\textbf{Object 8}: beige picture, thin brown frame, faint abstract markings; beside the dining area and doorway.}
\suppAgentCall{3}{2}{list person profiles}{\suppAgentArg{available}=\suppAgentArg{true},\ \suppAgentArg{limit}=4}{\textbf{Person 0}: slim man in a black tracksuit with red stripes and glasses.}
\suppAgentCall{4}{3}{object visual profile}{\suppAgentArg{object}=8}{Confirms the pale beige artwork, faint abstract markings, and brown wood-toned border.}
\suppAgentCall{5}{3}{person-object distance summary}{\suppAgentArg{person}=0,\ \suppAgentArg{object}=8,\ t\in[344.4,408.4)\,\mathrm{s}}{\textbf{Minimum 0.125811 m at frame 12251}; 1,747 valid samples in the requested window.}
\suppAgentCall{6}{4}{person-object at time}{\suppAgentArg{person}=0,\ \suppAgentArg{object}=8,\ t=408.37\,\mathrm{s}}{Frame 12251; timestamp \textbf{408.37 s}; distance \textbf{0.125811 m}.}
\suppAgentAnswer{$408.37\,\mathrm{s}$}{The person--object distance to the pale framed abstract print (object 8) reaches its minimum in the requested interval at graph timestamp 408.37 s.}{Released reference: 408.3 s; accepted error $\leq0.5$ s. Difference from the unrounded reference: 0.03 s.}
\suppAgentEvidence
\noindent\suppAgentFrame{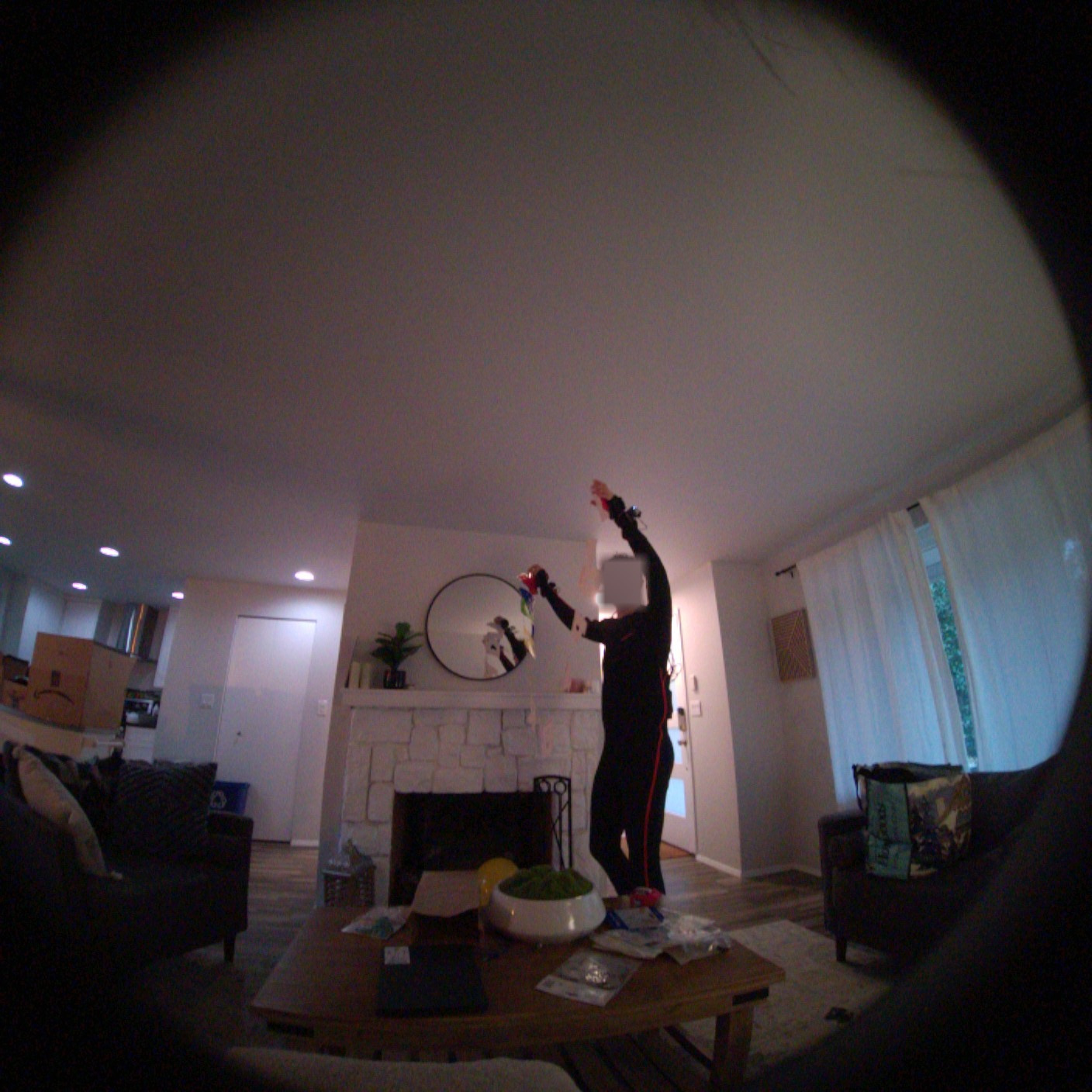}{Exo\enspace /\enspace 344.4 s}{Start of the search window.}\hfill
\suppAgentFrame{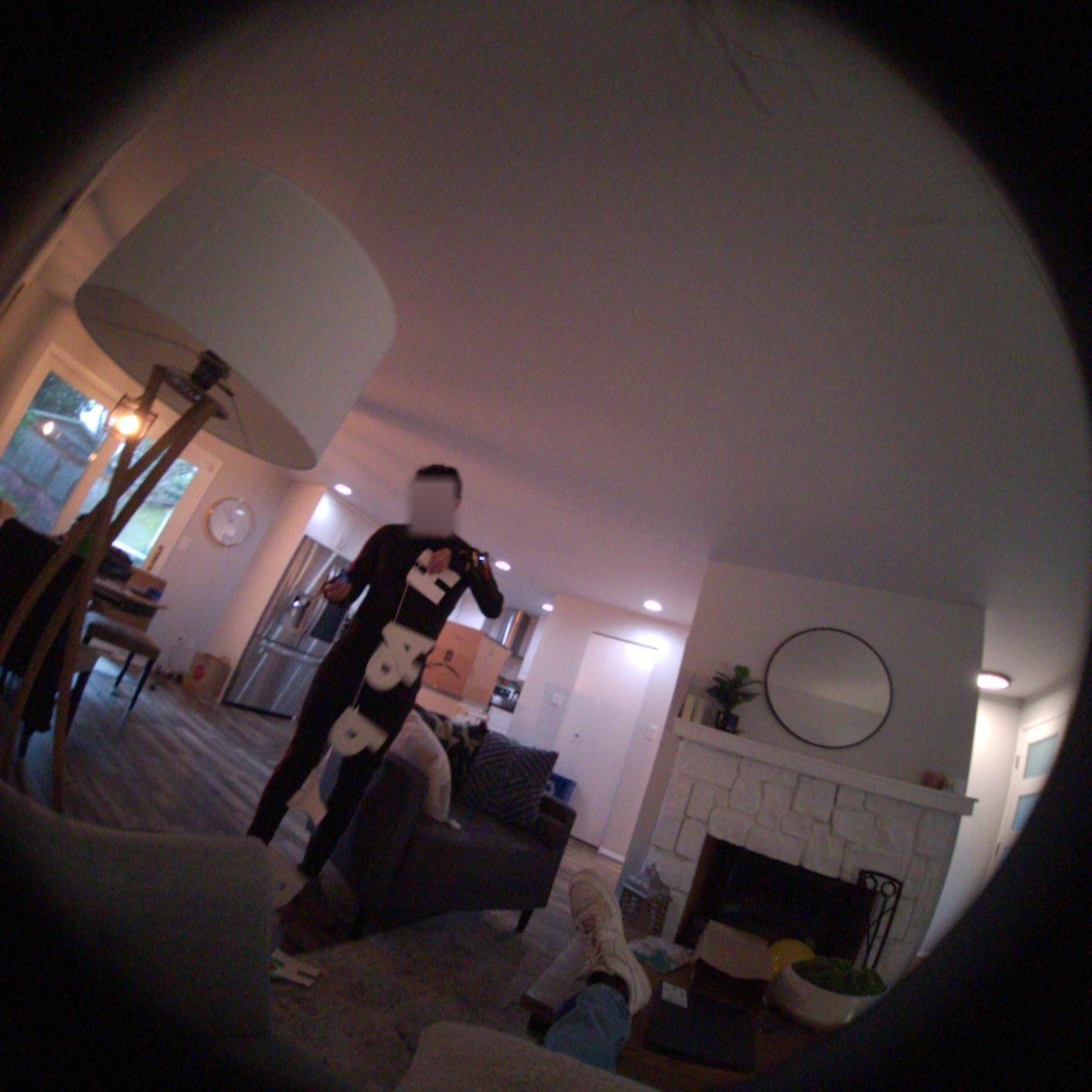}{Exo\enspace /\enspace 376.4 s}{Context within the same window.}\hfill
\suppAgentFrame{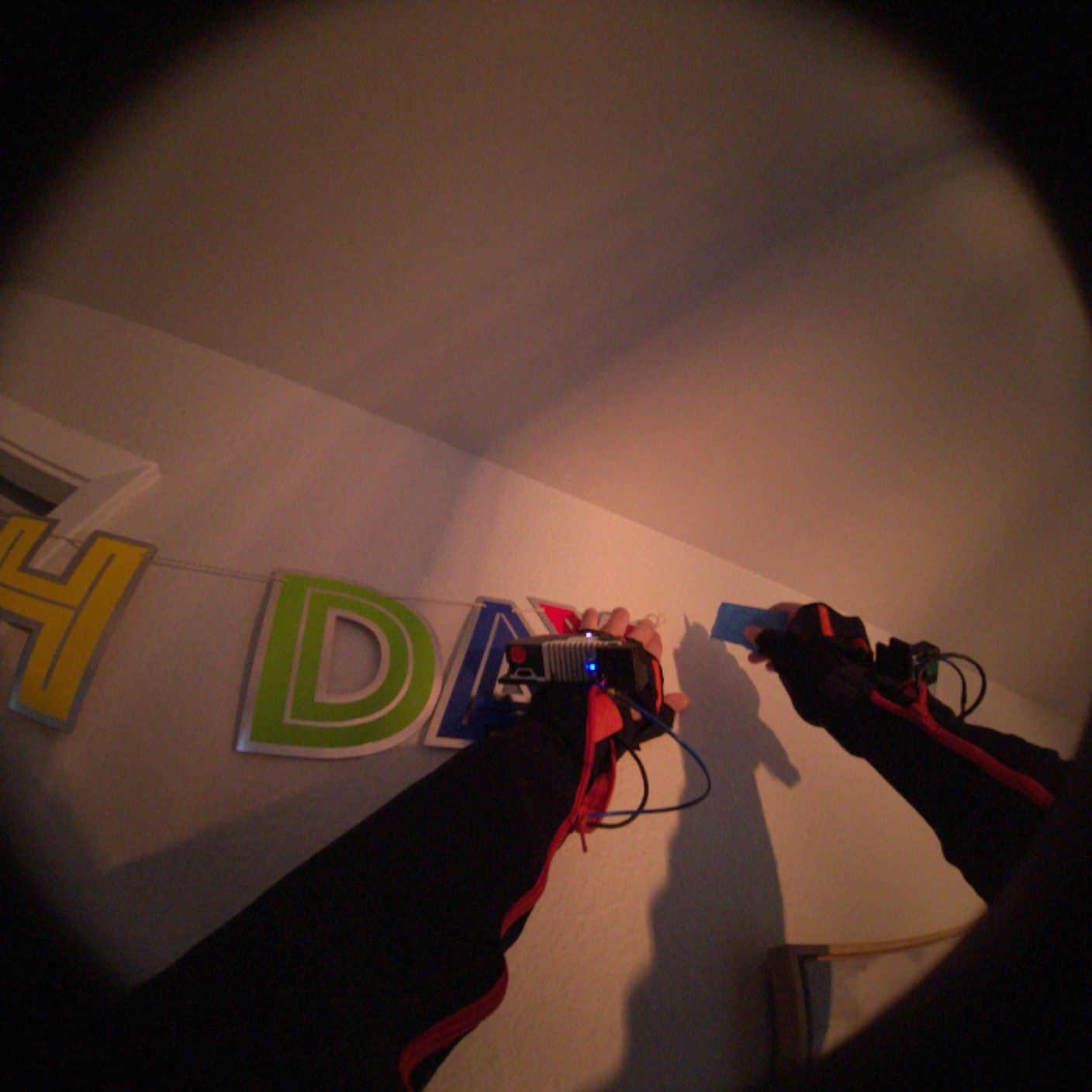}{Ego\enspace /\enspace 408.37 s}{Timestamp returned by HSG.}
\caption{\textbf{Example of temporal reasoning.}
}
\label{fig:supp-agent-temporal}
\end{figure*}
\clearpage

\begin{figure*}[p]
\setlength{\parindent}{0pt}
\suppAgentHeader{2}{Anthony Perez\enspace /\enspace 5 calls, 5 turns}
\suppAgentQuestion{What would be the minimum distance between the \suppAgentTime{left foot} of \suppAgentPerson{the person wearing a black athletic tracksuit with red/orange stripes, seated at the dining table and interacting with a laptop} and \suppAgentObject{the tall silver-gray refrigerator beside the dining area} \suppAgentTime{between 441.1 s and 457.1 s} if they \suppAgentEdit{were 10 cm taller with the same body proportions} and performed the same motion?}
\suppAgentConversation
\suppAgentCall{1}{1}{inspect graph}{}{41 represented objects; person 0; joint trajectories and virtual body-shape edits available.}
\suppAgentCall{2}{2}{list person profiles}{\suppAgentArg{available}=\suppAgentArg{true},\ \suppAgentArg{limit}=4}{\textbf{Person 0}: seated adult in a black tracksuit with red piping.}
\suppAgentCall{3}{3}{list object profiles}{\suppAgentArg{available}=\suppAgentArg{true},\ \suppAgentArg{limit}=256}{\textbf{Object 2}: tall metallic silver refrigerator; French doors, external dispenser, two freezer drawers.}
\suppAgentCall{4}{4}{create virtual human}{\suppAgentArg{mode}=\text{body shape},\ \suppAgentArg{parent}=0,\ \suppAgentArg{shape}=\text{$\langle$shape description$\rangle$}}{Creates \textbf{\suppAgentCode{v01}}: the same person, 10 cm taller; scope is the full graph timeline.}
\suppAgentCall{5}{5}{joint-object distance summary}{\suppAgentArg{person}=\suppAgentArg{v01},\ \suppAgentArg{joint}=\text{left foot},\ \suppAgentArg{object}=2,\ t\in[441.1,457.1)\,\mathrm{s}}{\textbf{Minimum 1.443077 m at 448.07 s}; all 480 samples in the requested window are valid.}
\suppAgentAnswer{$1.4431\,\mathrm{m}$}{For the 10 cm taller, same-proportions virtual person, the minimum left-foot-to-refrigerator distance in $[441.1,457.1)$ s is 1.443077 m.}{Released reference: 1.4 m; accepted error $\leq0.07$ m.}
\suppAgentEvidence
\noindent\suppAgentFrame{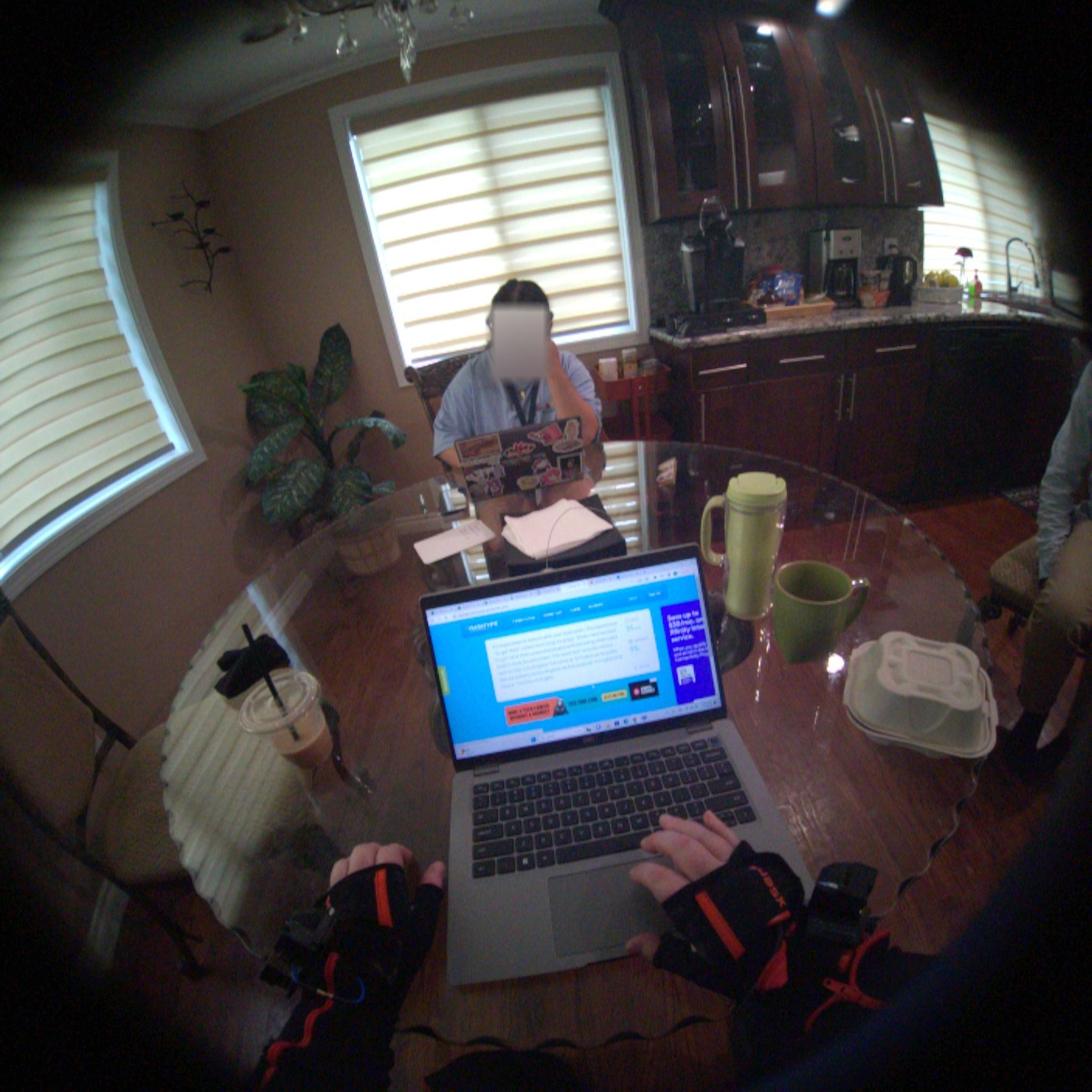}{Ego\enspace /\enspace 448.07 s}{Recorded scene at the minimum.}\hfill
\suppAgentFrame{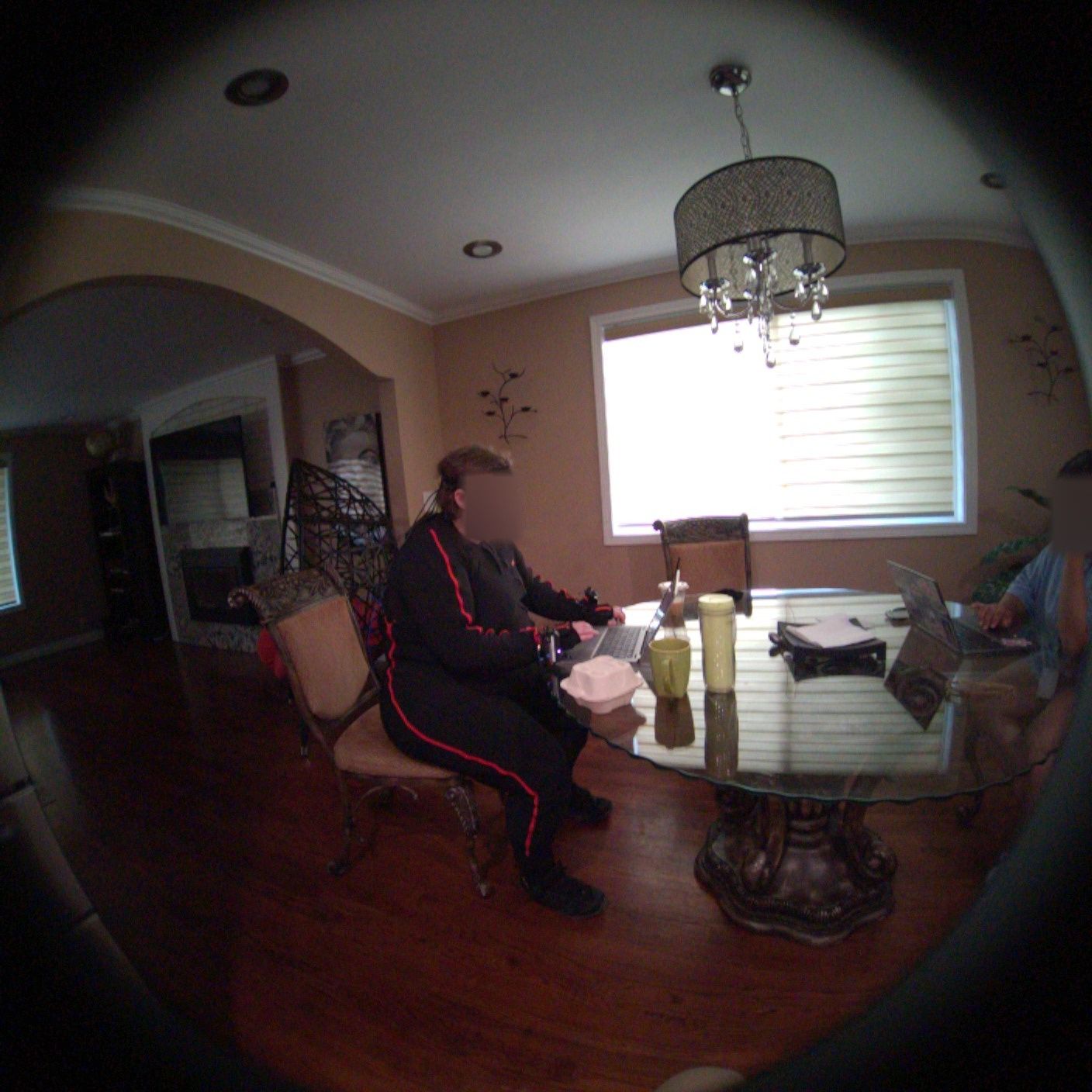}{Exo\enspace /\enspace 448.07 s}{Recorded person and room context.}\hfill
\suppAgentFrame{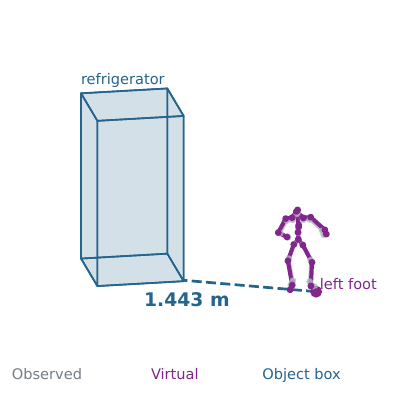}{Virtual state\enspace /\enspace 448.07 s}{Saved geometry; not an RGB frame.}
\caption{\textbf{Example question on counterfactual motion reasoning.}
}
\label{fig:supp-agent-shape}
\end{figure*}
\clearpage

\endgroup

\clearpage
\section{Question Examples}
\label{sec:supp-question-examples}
Each card reproduces one released question and its reference answer, with the scoring tolerance.
Options retain their exact wording and presentation order.

\begingroup
\raggedbottom
\setlength{\parskip}{0pt}
\newcounter{suppQuestionExample}
\newsavebox{\suppExampleLeftBox}
\newsavebox{\suppExampleRightBox}
\newlength{\suppExampleOptionWidth}
\newlength{\suppExampleRowHeight}

\NewDocumentEnvironment{suppQuestionExample}{m m m +b}{%
  \par\addvspace{7pt}\noindent
  \stepcounter{suppQuestionExample}%
  \begin{tikzpicture}
    \node[draw=HSGcolorBlueLight!55,fill=HSGcolorTableHighlight,
      rounded corners=4pt,line width=.6pt,inner xsep=7pt,inner ysep=6pt,
      outer sep=0pt] {%
      \begin{minipage}{\dimexpr\linewidth-16pt\relax}
        \normalfont\fontsize{9.5}{11.5}\selectfont\raggedright
        \setlength{\parindent}{0pt}\setlength{\parskip}{0pt}%
        {\fontsize{7.5}{9}\selectfont\color{HSGcolorBlueMid}\bfseries
          QUESTION EXAMPLE \arabic{suppQuestionExample}}\hfill
        {\fontsize{8}{9}\selectfont\color{black!60}#2}\par
        \vspace{2pt}{\bfseries #1}\nobreak\hspace{3pt}%
        {\fontsize{7.5}{9}\selectfont\color{black!60}(#3)}\par\vspace{4pt}
        #4%
      \end{minipage}};
  \end{tikzpicture}\par\addvspace{3pt}%
}{}
\newcommand{\suppExamplePerson}[1]{\textcolor{HSGcolorMagentaMid}{#1}}
\newcommand{\suppExampleObject}[1]{\textcolor{HSGcolorBlueMid}{#1}}
\newcommand{\suppExampleValue}[1]{\textcolor{HSGcolorBlueMid}{#1}}
\newcommand{\suppExampleEdit}[1]{\textcolor{HSGcolorOrange!80!black}{#1}}
\newcommand{\suppExampleQuestion}[1]{``#1''\par\vspace{5pt}}

\newcommand{\suppExampleOptionRow}[6]{%
  \setlength{\suppExampleOptionWidth}{\dimexpr(\linewidth-4pt)/2-8pt\relax}%
  \sbox{\suppExampleLeftBox}{%
    \begin{minipage}{\suppExampleOptionWidth}
      \normalfont\fontsize{8.5}{10.2}\selectfont\raggedright
      \hangindent=12pt\hangafter=1\textbf{#2.}\ #3\strut
    \end{minipage}}%
  \sbox{\suppExampleRightBox}{%
    \begin{minipage}{\suppExampleOptionWidth}
      \normalfont\fontsize{8.5}{10.2}\selectfont\raggedright
      \hangindent=12pt\hangafter=1\textbf{#5.}\ #6\strut
    \end{minipage}}%
  \setlength{\suppExampleRowHeight}{\dimexpr\ht\suppExampleLeftBox+\dp\suppExampleLeftBox\relax}%
  \ifdim\suppExampleRowHeight<\dimexpr\ht\suppExampleRightBox+\dp\suppExampleRightBox\relax
    \setlength{\suppExampleRowHeight}{\dimexpr\ht\suppExampleRightBox+\dp\suppExampleRightBox\relax}%
  \fi
  \addtolength{\suppExampleRowHeight}{8pt}%
  \noindent\begin{tikzpicture}[inner sep=4pt,outer sep=0pt,
    rounded corners=1.5pt,anchor=north west,minimum height=\suppExampleRowHeight]
    \node[fill=#1] (left) at (0,0) {\usebox{\suppExampleLeftBox}};
    \ifstrempty{#5}{}{%
      \node[fill=#4] at ([xshift=4pt]left.north east) {\usebox{\suppExampleRightBox}};}
  \end{tikzpicture}\par\vspace{3pt}%
}
\NewDocumentCommand{\suppExampleAnswer}{m m O{}}{%
  \vspace{2pt}{\color{HSGcolorBlueLight!55}\hrule height .3pt}\vspace{4pt}%
  {\centering\color{HSGcolorBlueDark}\textbf{#1: }{\bfseries\boldmath #2}%
    \ifstrempty{#3}{}{\nobreak\hspace{3pt}%
      {\normalfont\fontsize{8.5}{10}\selectfont\color{black!65}$\pm\,#3$}}\par}}
\newcommand{\suppExampleAcceptance}[1]{%
  {\centering\fontsize{8.5}{10}\selectfont\color{black!65}#1\par}}
\newcommand{\suppExampleNote}[1]{%
  \vspace{4pt}{\fontsize{8.5}{10}\selectfont\color{black!65}#1\par}}

\begin{suppQuestionExample}{Object-pair distance}{Free response}{Static}
\suppExampleQuestion{How far apart are \suppExampleObject{the large dark high-backed armchair with broad padded arms} and \suppExampleObject{the large black-framed multi-panel sliding glass patio door}?}
\suppExampleAnswer{Correct answer}{$2.9\,\mathrm{m}$}[0.145\,\mathrm{m}]
\end{suppQuestionExample}

\begin{suppQuestionExample}{Object dimensions}{Free response}{Static}
\suppExampleQuestion{What is the height of \suppExampleObject{the dark rectangular wall plaque with the white rainbows-and-stars message}?}
\suppExampleAnswer{Correct answer}{$0.1\,\mathrm{m}$}[0.05\,\mathrm{m}]
\end{suppQuestionExample}

\begin{suppQuestionExample}{Body measurement}{Free response}{Dynamic}
\suppExampleQuestion{At \suppExampleValue{352.13 s}, what was the angle at the right knee (in degrees) of \suppExamplePerson{the person wearing dark blue pants and black gloves with red accents}?}
\suppExampleAnswer{Correct answer}{$86.8^\circ$}[12^\circ]
\end{suppQuestionExample}

\begin{suppQuestionExample}{Closest joint}{Single choice}{Dynamic}
\suppExampleQuestion{At \suppExampleValue{361.17 s}, which body part of \suppExamplePerson{the person with curly reddish hair and an obscured face wearing a black outfit with red stripes} was closest to \suppExampleObject{the seated adult in the dark long-sleeved top at the dining table}?}
{\fontsize{8}{9.5}\selectfont\color{black!60}Options (numbered in presentation order)}\par\vspace{3pt}
\suppExampleOptionRow{HSGcolorPastelBlue!70}{1}{left foot}{HSGcolorPastelBlue!70}{2}{left ankle}
\suppExampleOptionRow{HSGcolorPastelBlue!70}{3}{left knee}{HSGcolorGreen!16}{4}{right elbow}
\suppExampleAnswer{Correct option}{4}
\suppExampleAcceptance{Green marks the correct choice.}
\end{suppQuestionExample}

\newpage %

\begin{suppQuestionExample}{Pair-distance difference}{Free response}{Static}
\suppExampleQuestion{How much closer are \suppExampleObject{the round gold-toned mirror with a scalloped ornamental frame} and \suppExampleObject{the glowing amber woven pendant lamp hanging above the dining table} than \suppExampleObject{the large black upholstered sofa} and \suppExampleObject{the warm glowing woven basket pendant lamp hanging from the kitchen ceiling}?}
\suppExampleAnswer{Correct answer}{$3.9\,\mathrm{m}$}[0.195\,\mathrm{m}]
\end{suppQuestionExample}

\begin{suppQuestionExample}{Direction after turning}{Free response}{Virtual}
\suppExampleQuestion{At \suppExampleValue{105.23 s}, where would \suppExampleObject{the large upright brown cardboard box} be relative to the head direction of \suppExamplePerson{the standing person wearing a black outfit with red accents and gray shoes} if they \suppExampleEdit{turned toward their 10 o'clock direction while keeping the same pose}?
Answer using the clock method.}
\suppExampleAnswer{Correct answer}{12 o'clock}
\end{suppQuestionExample}

\begin{suppQuestionExample}{Closest object after a pose edit}{Single choice}{Virtual}
\suppExampleQuestion{At \suppExampleValue{658 s}, which of these objects would be closest to \suppExamplePerson{the person wearing a black outfit with red piping and black-and-white sneakers} if they \suppExampleEdit{adopted the pose observed at \suppExampleValue{628.93 s}}?}
{\fontsize{8}{9.5}\selectfont\color{black!60}Options (numbered in presentation order)}\par\vspace{3pt}
\suppExampleOptionRow{HSGcolorPastelBlue!70}{1}{The black circular wall clock with concentric rings}{HSGcolorPastelBlue!70}{2}{The glowing recessed ceiling light}
\suppExampleOptionRow{HSGcolorPastelBlue!70}{3}{The large dark-brown and gold ornate rectangular frame mounted on the wall}{HSGcolorGreen!16}{4}{The bright round recessed ceiling downlight in the living room}
\suppExampleOptionRow{HSGcolorPastelBlue!70}{5}{The dark conical wall sconce mounted high on the living-room wall}{HSGcolorPastelBlue!70}{6}{The tall closed white paneled door with a small brass-colored knob}
\suppExampleAnswer{Correct option}{4}
\suppExampleAcceptance{Green marks the correct choice.}
\end{suppQuestionExample}

\newpage %

\begin{suppQuestionExample}{Object threshold}{Select all that apply}{Static}
\suppExampleQuestion{Which of these objects are within \suppExampleValue{1.3 m} of \suppExampleObject{the dark-framed children's drawing with handwritten text and a yellow-brown giraffe-like figure}?}
{\fontsize{8}{9.5}\selectfont\color{black!60}Options (numbered in presentation order)}\par\vspace{3pt}
\suppExampleOptionRow{HSGcolorGreen!16}{1}{The tall narrow framed artwork with colorful abstract markings}{HSGcolorPastelBlue!70}{2}{The black high-back wheeled office chair}
\suppExampleOptionRow{HSGcolorPastelBlue!70}{3}{The rectangular framed floral artwork with yellow flowers}{HSGcolorPastelBlue!70}{4}{The tall narrow dark rectangular wall panel}
\suppExampleOptionRow{HSGcolorPastelBlue!70}{5}{The light rectangular wall plaque with the message about home being a place of love and laughter}{HSGcolorPastelBlue!70}{6}{The large white top-loading washing machine with the open lid}
\suppExampleOptionRow{HSGcolorPastelBlue!70}{7}{The irregular gray wall decoration with layered folds and a small golden center}{HSGcolorPastelBlue!70}{8}{The large light-wood foosball table with green field and multiple black-handled rods}
\suppExampleAnswer{Correct option}{1}
\suppExampleAcceptance{Green marks the correct set.}
\end{suppQuestionExample}

\begin{suppQuestionExample}{Joint-pair distance}{Free response}{Dynamic}
\suppExampleQuestion{At \suppExampleValue{112.4 s}, what was the distance between the right hip and the mid-back of \suppExamplePerson{the adult person wearing a black outfit with orange piping and visible equipment straps}?}
\suppExampleAnswer{Correct answer}{$0.3\,\mathrm{m}$}[0.05\,\mathrm{m}]
\end{suppQuestionExample}

\begin{suppQuestionExample}{Closest time}{Free response}{Dynamic}
\suppExampleQuestion{When was \suppExamplePerson{the person wearing a black outfit with red trim and a head-mounted device} closest to \suppExampleObject{the warm glowing woven basket pendant lamp hanging from the kitchen ceiling} between \suppExampleValue{155.03 s} and \suppExampleValue{187.03 s}?}
\suppExampleAnswer{Correct answer}{$162.7\,\mathrm{s}$}[0.5\,\mathrm{s}]
\end{suppQuestionExample}

\newpage %

\begin{suppQuestionExample}{Joint--object distance}{Free response}{Dynamic}
\suppExampleQuestion{At \suppExampleValue{797.57 s}, how far was the upper back of \suppExamplePerson{the person wearing a black athletic outfit with red stripes and blue athletic shoes} from \suppExampleObject{the tall illuminated floor lamp with a beige pleated shade beside the cabinet}?}
\suppExampleAnswer{Correct answer}{$4.3\,\mathrm{m}$}[0.215\,\mathrm{m}]
\end{suppQuestionExample}

\begin{suppQuestionExample}{Body--object threshold}{Select all that apply}{Dynamic}
\suppExampleQuestion{At \suppExampleValue{461.8 s}, which of these objects were within \suppExampleValue{2.8 m} of \suppExamplePerson{the individual with long brown hair wearing a black outfit with red accents and visible motion-capture equipment, a black cap, and glasses}?}
{\fontsize{8}{9.5}\selectfont\color{black!60}Options (numbered in presentation order)}\par\vspace{3pt}
\suppExampleOptionRow{HSGcolorPastelBlue!70}{1}{The partially open off-white paneled closet door beside the bed}{HSGcolorPastelBlue!70}{2}{The long white console cabinet against the wall}
\suppExampleOptionRow{HSGcolorPastelBlue!70}{3}{The small black-framed abstract artwork with orange and pink shapes}{HSGcolorGreen!16}{4}{The rectangular dark-framed wall mirror above the dresser}
\suppExampleAnswer{Correct option}{4}
\suppExampleAcceptance{Green marks the correct set.}
\end{suppQuestionExample}

\begin{suppQuestionExample}{Closest joint after turning}{Single choice}{Virtual}
\suppExampleQuestion{At \suppExampleValue{484.8 s}, which body part of \suppExamplePerson{the person wearing a black full-body motion-capture suit with red stripes, attached cables, and dark footwear} would be closest to \suppExampleObject{the tall white built-in shelving unit beside the television} if they \suppExampleEdit{turned toward their 2 o'clock direction while keeping the same pose}?}
{\fontsize{8}{9.5}\selectfont\color{black!60}Options (numbered in presentation order)}\par\vspace{3pt}
\suppExampleOptionRow{HSGcolorGreen!16}{1}{right wrist}{HSGcolorPastelBlue!70}{2}{right elbow}
\suppExampleOptionRow{HSGcolorPastelBlue!70}{3}{left wrist}{HSGcolorPastelBlue!70}{4}{right shoulder}
\suppExampleAnswer{Correct option}{1}
\suppExampleAcceptance{Green marks the correct choice.}
\end{suppQuestionExample}

\newpage %

\begin{suppQuestionExample}{Joint height}{Free response}{Dynamic}
\suppExampleQuestion{At \suppExampleValue{337.93 s}, how high was the pelvis of \suppExamplePerson{the person wearing a black outfit with red trim and a head-mounted device}?}
\suppExampleAnswer{Correct answer}{$1\,\mathrm{m}$}[0.05\,\mathrm{m}]
\end{suppQuestionExample}

\begin{suppQuestionExample}{Closest object after translation}{Single choice}{Virtual}
\suppExampleQuestion{At \suppExampleValue{128.1 s}, which of these objects would be closest to \suppExamplePerson{the standing person wearing a black outfit with red accents and gray shoes} if they \suppExampleEdit{moved \suppExampleValue{0.35 m} away from \suppExampleObject{the black flat-screen television with a colorful display on the wooden media cabinet} without changing pose or facing direction}?}
{\fontsize{8}{9.5}\selectfont\color{black!60}Options (numbered in presentation order)}\par\vspace{3pt}
\suppExampleOptionRow{HSGcolorPastelBlue!70}{1}{The tall narrow gray-blue wall mirror}{HSGcolorGreen!16}{2}{The long sheer white curtain at the living-room window}
\suppExampleOptionRow{HSGcolorPastelBlue!70}{3}{The dark square wall artwork with a pale radial burst design}{HSGcolorPastelBlue!70}{4}{The tall cream-shaded floor lamp beside the sofa}
\suppExampleAnswer{Correct option}{2}
\suppExampleAcceptance{Green marks the correct choice.}
\end{suppQuestionExample}

\begin{suppQuestionExample}{Closest joint after a pose edit}{Single choice}{Virtual}
\suppExampleQuestion{At \suppExampleValue{480 s}, which body part of \suppExamplePerson{the person with an obscured face and dark hair wearing a black full-body suit with red accents and hand/arm tracking equipment} would be closest to \suppExampleObject{the dark gray upholstered armchair} if they \suppExampleEdit{adopted the pose observed at \suppExampleValue{756.7 s}}?}
{\fontsize{8}{9.5}\selectfont\color{black!60}Options (numbered in presentation order)}\par\vspace{3pt}
\suppExampleOptionRow{HSGcolorGreen!16}{1}{right wrist}{HSGcolorPastelBlue!70}{2}{right elbow}
\suppExampleOptionRow{HSGcolorPastelBlue!70}{3}{right shoulder}{HSGcolorPastelBlue!70}{4}{right knee}
\suppExampleOptionRow{HSGcolorPastelBlue!70}{5}{left wrist}{HSGcolorPastelBlue!70}{}{}
\suppExampleAnswer{Correct option}{1}
\suppExampleAcceptance{Green marks the correct choice.}
\end{suppQuestionExample}

\newpage %

\begin{suppQuestionExample}{Head-relative direction}{Free response}{Dynamic}
\suppExampleQuestion{At \suppExampleValue{172.23 s}, where was \suppExampleObject{the tall black floor lamp with an off-white drum shade beside the sofa} relative to the head direction of \suppExamplePerson{the person wearing dark blue pants and black gloves with red accents}?
Answer using the clock method.}
\suppExampleAnswer{Correct answer}{7 o'clock}
\end{suppQuestionExample}

\begin{suppQuestionExample}{Closest object}{Single choice}{Dynamic}
\suppExampleQuestion{At \suppExampleValue{87.37 s}, which of these objects was closest to \suppExamplePerson{the person wearing a black outfit with red trim, black shoes, and visible motion-tracking equipment}?}
{\fontsize{8}{9.5}\selectfont\color{black!60}Options (numbered in presentation order)}\par\vspace{3pt}
\suppExampleOptionRow{HSGcolorPastelBlue!70}{1}{The tall artificial palm in a light-colored pot beside the sofa}{HSGcolorGreen!16}{2}{The large black flat-screen television mounted on the wall}
\suppExampleOptionRow{HSGcolorPastelBlue!70}{3}{The large dark-framed glass patio door}{HSGcolorPastelBlue!70}{4}{The tall black dome-shade floor lamp beside the sofa}
\suppExampleOptionRow{HSGcolorPastelBlue!70}{5}{The low light-wood coffee table with a white inset panel and angled legs}{HSGcolorPastelBlue!70}{6}{The dark blue upholstered chair beside the coffee table}
\suppExampleAnswer{Correct option}{2}
\suppExampleAcceptance{Green marks the correct choice.}
\end{suppQuestionExample}

\begin{suppQuestionExample}{Distance after translation}{Free response}{Virtual}
\suppExampleQuestion{At \suppExampleValue{309.87 s}, what would be the distance between \suppExamplePerson{the person wearing a black full-body motion-capture suit with red accents and attached cables, along with light-colored shoes} and \suppExampleObject{the light-gray folding high chair with a perforated backrest, front tray, and tubular metal frame} if they \suppExampleEdit{moved \suppExampleValue{0.38 m} towards \suppExampleObject{the large rectangular table covered in a light blue-gray checkered cloth beside the kitchen island} without changing pose or facing direction}?}
\suppExampleAnswer{Correct answer}{$1.8\,\mathrm{m}$}[0.09\,\mathrm{m}]
\end{suppQuestionExample}

\newpage %

\begin{suppQuestionExample}{Threshold after translation}{Select all that apply}{Virtual}
\suppExampleQuestion{At \suppExampleValue{522.9 s}, which of these objects would be within \suppExampleValue{0.7 m} of \suppExamplePerson{the person wearing a black full-body motion-capture suit with red stripes, attached cables, and dark footwear} if they \suppExampleEdit{moved \suppExampleValue{1.34 m} towards \suppExampleObject{the tall white built-in shelving unit beside the television} without changing pose or facing direction}?}
{\fontsize{8}{9.5}\selectfont\color{black!60}Options (numbered in presentation order)}\par\vspace{3pt}
\suppExampleOptionRow{HSGcolorGreen!16}{1}{The tall white built-in shelving unit beside the television}{HSGcolorGreen!16}{2}{The small gray-potted plant with dense upright spiky green leaves}
\suppExampleOptionRow{HSGcolorPastelBlue!70}{3}{The closed white recessed-panel door beside the fireplace wall}{HSGcolorGreen!16}{4}{The framed cream-and-dark botanical leaf print beside the television}
\suppExampleAnswer{Correct options}{1, 2, 4}
\suppExampleAcceptance{Green marks the correct set.}
\end{suppQuestionExample}

\begin{suppQuestionExample}{Window minimum after a shape edit}{Free response}{Virtual}
\suppExampleQuestion{What would be the minimum distance between the right shoulder of \suppExamplePerson{the person wearing a black motion-capture suit with red/orange cables and white shoes} and \suppExampleObject{the large dark rectangular coffee table with a textured inset top} between \suppExampleValue{477.4 s} and \suppExampleValue{479.4 s} if they \suppExampleEdit{were \suppExampleValue{2 cm} taller with the same body proportions and performed the same motion}?}
\suppExampleAnswer{Correct answer}{$0.5\,\mathrm{m}$}[0.05\,\mathrm{m}]
\end{suppQuestionExample}

\begin{suppQuestionExample}{Direction after a pose edit}{Free response}{Virtual}
\suppExampleQuestion{At \suppExampleValue{550 s}, where would \suppExampleObject{the narrow white-topped console table with a glass lower shelf beside the fireplace} be relative to the head direction of \suppExamplePerson{the person wearing a black motion-capture suit with visible cables/sensors and pink clogs} if they \suppExampleEdit{adopted the pose of sitting by a table and writing}?
Answer using the clock method.}
\suppExampleAnswer{Correct answer}{1 o'clock}
\end{suppQuestionExample}

\newpage %

\begin{suppQuestionExample}{Distance after a shape edit}{Free response}{Virtual}
\suppExampleQuestion{At \suppExampleValue{158.13 s}, what would be the distance between the left elbow of \suppExamplePerson{the person wearing a black full-body motion-capture suit with red accents and attached cables, along with light-colored shoes} and \suppExampleObject{the large rectangular table covered in a light blue-gray checkered cloth beside the kitchen island} if they \suppExampleEdit{were \suppExampleValue{2 cm} shorter with the same body proportions while keeping the same pose}?}
\suppExampleAnswer{Correct answer}{$1.3\,\mathrm{m}$}[0.065\,\mathrm{m}]
\end{suppQuestionExample}

\begin{suppQuestionExample}{Ranking after a pose edit}{Ranking}{Virtual}
\suppExampleQuestion{At \suppExampleValue{717 s}, rank these objects from closest to farthest from \suppExamplePerson{the person wearing a black full-body motion-capture suit with red stripes, attached cables, and dark footwear} if they \suppExampleEdit{adopted the pose observed at \suppExampleValue{903.8 s}}.}
{\fontsize{8}{9.5}\selectfont\color{black!60}Options (numbered in presentation order)}\par\vspace{3pt}
\suppExampleOptionRow{HSGcolorPastelBlue!70}{1}{The black tall chair with a square padded backrest near the kitchen island}{HSGcolorPastelBlue!70}{2}{The small tan framed sign with dark lettering and botanical decoration}
\suppExampleOptionRow{HSGcolorPastelBlue!70}{3}{The small gray-potted plant with dense upright spiky green leaves}{HSGcolorPastelBlue!70}{4}{The closed white recessed-panel door beside the fireplace wall}
\suppExampleOptionRow{HSGcolorPastelBlue!70}{5}{The large black flat-screen television mounted above the fireplace}{HSGcolorPastelBlue!70}{6}{The tall white built-in shelving unit beside the television}
\suppExampleOptionRow{HSGcolorPastelBlue!70}{7}{The framed cream-and-dark botanical leaf print beside the television}{HSGcolorPastelBlue!70}{}{}
\suppExampleAnswer{Correct order}{$6 \rightarrow 3 \rightarrow 5 \rightarrow 7 \rightarrow 2 \rightarrow 4 \rightarrow 1$}
\end{suppQuestionExample}

\endgroup

\clearpage
\clearpage

\end{document}